\documentclass[a4paper,fleqn]{cas-sc}

\usepackage[numbers]{natbib}

\usepackage[utf8]{inputenc}
\usepackage{amsmath, amssymb, amsthm} 
\theoremstyle{remark}
\newtheorem{remark}{Remark}
\newtheorem{theorem}{Theorem}
\newtheorem{lemma}[theorem]{Lemma}
\theoremstyle{definition}

\usepackage{bm}
\usepackage{booktabs}
\usepackage{array}
\usepackage{longtable}
\usepackage{float}
\usepackage{placeins}
\usepackage{algorithm}
\usepackage{algpseudocode}
\usepackage{multirow}
\usepackage{subcaption}
\usepackage{xcolor}
\usepackage{psfrag}

\usepackage[inkscapelatex=false]{svg}
\usepackage{pgfplots}
\pgfplotsset{compat=1.18}
\DeclareMathOperator{\col}{col}

\DeclareMathOperator{\tr}{tr}

\DeclareMathOperator*{\argmin}{arg\,min}

\newcommand{\R}{\mathbb{R}}
\newcommand{\E}{\mathbb{E}}
\newcommand{\norm}[1]{\left\lVert#1\right\rVert}
\newcommand{\Fnorm}[1]{\norm{#1}_{\mathrm{F}}}

\newcommand{\T}{\bm{\Theta}}            
\newcommand{\G}{\bm{G}}                 
\newcommand{\w}{\bm{w}}                 
\newcommand{\bvec}{\bm{b}}              
\newcommand{\uvec}{\bm{u}}              
\newcommand{\x}{\bm{x}}                 
\newcommand{\UG}{\bm{U}_{\G}}           

\newcommand{\U}{\bm{U}}
\newcommand{\fvec}{\bm{f}}
\newcommand{\vvec}{\bm{v}}
\newcommand{\epsvec}{\bm{\varepsilon}}
\newcommand{\Xvec}{\bm{X}}                 

\newcommand{\Smat}{\bm{S}}              
\newcommand{\Stil}{\widetilde{\bm{S}}}  
\newcommand{\Rmat}{\bm{R}}              
\newcommand{\Imat}{\bm{I}}              
\newcommand{\Phimat}{\bm{\Phi}}         
\newcommand{\Psimat}{\bm{\Psi}}         
\newcommand{\Ymat}{\bm{Y}}              
\newcommand{\Vmat}{\bm{V}}              
\newcommand{\Lammat}{\bm{\Lambda}}      
\newcommand{\lamvec}{\bm{\lambda}}      

\newcommand{\Zres}{\mathcal{Z}}         
\newcommand{\Wsub}{\mathcal{W}}         
\newcommand{\net}{\mathcal{C}}          
\newcommand{\Lgrid}{\mathcal{L}}        

\newcommand{\opt}{\mathrm{opt}}
\newcommand{\wopt}{\w_{\opt}}
\newcommand{\wtil}{\tilde{\w}_{\opt}}
\newcommand{\Nlib}{N_{\mathrm{lib}}}
\newcommand{\Kmem}{K_{\mathrm{mem}}}
\newcommand{\nvar}{n_{\mathrm{var}}}
\newcommand{\wtrue}{\w_{\mathrm{tr}}}
\newcommand{\etrue}{\mathcal{E}_{\mathrm{tr}}}
\newcommand{\kmodes}{k_{\mathrm{mod}}}
\newcommand{\Kgrid}{\mathcal{K}_{\mathrm{g}}}
\newcommand{\Tstart}{T_{\mathrm{st}}}

\begin{document}
\let\WriteBookmarks\relax
\def\floatpagepagefraction{1}
\def\textpagefraction{.001}

\shorttitle{A Randomized Sketching Framework for Weak-Form PDE Identification from Streaming Data}
\shortauthors{K. Lee and A. Doostan}

\title[mode=title]{A Randomized Sketching Framework for Weak-Form PDE Identification from Streaming Data}

\author[1]{Kyuwon Lee}

\author[1]{Alireza Doostan}
\cormark[1]
\ead{alireza.doostan@colorado.edu}

\affiliation[1]{organization={Smead Aerospace Engineering Sciences, University of Colorado Boulder},
                addressline={429 UCB, 3775 Discovery Drive},
                city={Boulder},
                state={Colorado},
                postcode={80303},
                country={United States}}

\cortext[1]{Corresponding author}

\begin{abstract}
Offline weak-form sparse identification of nonlinear dynamics (WSINDy) processes the full dataset in batch. We develop a streaming WSINDy formulation to identify partial differential equations (PDEs) from high-resolution data under memory constraints. Separable space--time test functions enable streaming assembly of the overdetermined linear system by separating spatial integration of incoming snapshots from deferred temporal integration. A snapshot records the field over the spatial grid at one sampling time. Each snapshot yields a block of $K_x$ rows, one per spatial query point. The block contains a target vector for the selected state component and a library matrix with one column per candidate PDE term. We use randomized sketching to reduce storage. A single fixed Gaussian sketch, shared by all snapshots, reduces each block from $K_x$ to $k$ rows. It combines only rows from the same sampling time. We integrate the retained blocks over the full observation interval. Sparse regression estimates PDE coefficients without reconstructing the original snapshots. For fixed $k$, storage per sketched block is independent of spatial resolution. The empirically selected $k$ is the only additional tuning parameter. We derive a sufficient condition on $k$ under which the relative difference between the solutions to the sketched and unsketched full-library least squares sub-problems associated with the sparse regression is bounded with high probability. Empirical tests on four benchmark PDEs show accuracy comparable to offline WSINDy with reduced memory requirements. The method provides more reliable recovery of the correct terms than an online variant of WSINDy under comparable, limited memory budgets.
\end{abstract}


\maketitle


\section{Introduction}
\label{sec:intro}

Discovering the mathematical rules governing complex systems is a central goal across science and engineering. When the governing equation has a prescribed form, its unknown parameters or unobserved states can be estimated from data. Model parameters can be estimated by minimizing discrepancies between model predictions and observations~\cite{ljung1999system}. Variational data assimilation~\cite{ledimet1986variational} and physics-informed neural networks~\cite{raissi2019physics} also use a prescribed equation structure. For many systems, however, this form is only partially known or entirely unknown. Neural operators~\cite{li2021FNO, lu2021DeepONet} and neural ODEs~\cite{chen2018neural} can learn predictive models from data without a prescribed symbolic equation. Their standard formulations represent the learned relations through neural networks and do not directly identify an explicit symbolic governing equation.

Symbolic regression searches for explicit mathematical expressions directly from data. One approach uses evolutionary algorithms to refine candidate expressions and retain those that better match the data~\cite{schmidt2009distilling}. Its search space grows combinatorially with expression complexity. Sparse Identification of Nonlinear Dynamics (SINDy) \cite{brunton2016discovering} circumvents this search with a finite-dimensional sparse regression over a library of candidate terms. Its spatiotemporal extension recovers governing PDEs from measurement data \cite{rudy2017data}.

For PDE identification, standard SINDy numerically differentiates noisy state data to form the temporal target vector and the spatial-derivative library terms. This can amplify noise and consequently impair equation recovery. Earlier work used weak formulations to identify PDEs from noisy data~\cite{gurevich2019robust,reinbold2020using}. The WSINDy framework of Messenger and Bortz~\cite{messenger2021weak} also uses a weak formulation, shifting all derivatives onto smooth test functions through integration by parts. On a uniform sampling grid, translated test functions allow the weak-form integrals to be evaluated efficiently by FFT-based convolution. This assembles the target and library from sampled state values and candidate functions without numerically differentiating the data. Other approaches improve noise robustness through optimization-based denoising~\cite{wentz2023DSINDy} or bootstrap ensembles of sparse models~\cite{fasel2022ESINDy}. This combination of noise robustness and efficient convolution-based assembly motivates our streaming WSINDy formulation.

Yet standard WSINDy requires the entire dataset for offline batch processing. In many applications, observations of dynamical systems arrive sequentially from sensors or high-fidelity simulations. Retaining a long history of high-resolution snapshots can exceed the available memory. This motivates processing each snapshot as it arrives and discarding it after extracting the information needed for identification.

Recursive Least Squares (RLS) \cite{ljung1999system} and sequential filters such as the extended Kalman filter (EKF) and the unscented Kalman filter (UKF) \cite{jazwinski1970stochastic, julier1997new} update state or parameter estimates as new data arrive. EKF-SINDy \cite{rosafalco2024ekf} first identifies a SINDy model offline and then uses an EKF to track states and parameters. This initial discovery stage can still require substantial memory when applied to high-resolution fields. Classical RLS does not by itself enforce sparsity. The Online WSINDy framework of Messenger et al.~\cite{messenger2022online} enforces sparsity online while retaining a sliding window of snapshots. It refines the coefficients by proximal gradient descent. These updates enable Online WSINDy to track time-varying coefficients, as demonstrated for a two-dimensional wave equation with an abruptly changing wave speed. Each snapshot occupies more memory as spatial resolution increases. Under a fixed memory budget, fewer snapshots can therefore be retained in the window.

An alternative approach compresses the high-dimensional stream by projecting each snapshot onto a small set of data-driven spatial modes using streaming proper orthogonal decomposition (POD). Russo et al.~\cite{russo2025streaming} aim to reconstruct the observed field from this compressed representation, a task that does not require recovering the governing PDE in physical coordinates. They identify a system of ordinary differential equations (ODEs) governing the amplitudes of the dominant spatial modes. They accumulate weak-form integrals of the modal amplitudes as snapshots arrive and defer the regression solve for the ODE coefficients. To reconstruct the field at a given sampling time, they integrate the ODEs from stored initial data and form a linear combination of the spatial modes weighted by the resulting amplitudes. The method we propose in this paper also defers the regression solve. To identify the governing PDE in physical coordinates, we integrate the selected state component and the candidate PDE terms in space at each sampling time and store the results for later temporal integration.

Randomized sketching provides a way to reduce the size of linear least squares systems~\cite{woodruff2014sketching,drineas2011faster,pilanci2015randomized}. For least squares problems, a suitable sketch approximately preserves the geometry relevant to fitting the coefficients while reducing the number of rows. Simpson et al.~\cite{simpson2024sketch} retain sketched historical data to regularize the in situ training of neural compressors. This use of compressed history motivates our approach.

This paper makes two contributions. First, we develop a streaming WSINDy formulation. Separable space--time test functions enable sequential processing of incoming snapshots. Each snapshot contains the observed field values on the spatial grid at one sampling time. At each sampling time $t_l$, spatial integration of the snapshot produces a block of $K_x$ rows indexed by the spatial query point. Each row contains a target value and one library entry per candidate PDE term. The target values form the target block, a vector obtained by integrating the selected state component against translated spatial test functions. The library entries form the library block, a matrix with one column per candidate term. We can retain the target and library blocks for each sampling time and defer temporal integration. During temporal integration, the time derivative acts on the temporal test function.

Second, we use a fixed Gaussian sketch to reduce memory requirements. Specifically, here we rely on sketching to reduce the spatial row dimension of the target and library blocks from $K_x$ to $k$. Sketching combines only rows from the same sampling time. It leaves the candidate PDE terms unchanged. Each raw snapshot is discarded after processing. Retained-history storage has no explicit factor of spatial resolution. Processing still requires temporary storage for the current full-resolution snapshot. For long streams, sequential QR factorization could further reduce the memory requirement related to the number of sampling times~\cite{gentleman1973least,hammarling2008updating}. In the present implementation, temporal integration of the retained sketched blocks assembles the compressed system over the full observation interval. We use the modified sequential-thresholded least squares (MSTLS) algorithm of Messenger and Bortz~\cite{messenger2021weak} to estimate the coefficients of the original candidate PDE terms directly from this system without reconstructing the observed field. The sketching strategy also applies to regression systems whose rows are linear temporal combinations of per-snapshot spatial blocks. This includes SINDy formulations whose rows are linear temporal combinations of per-snapshot spatial blocks.

We show that applying the same Gaussian sketch to the spatially integrated target and library blocks at each sampling time is equivalent to applying a repeated block-diagonal sketch to the offline WSINDy system. We then analyze the full-library ordinary least squares (OLS) sub-problems associated with the sparse regression. Section~\ref{sec:method_theory} gives a sufficient condition on $k$ under which the relative difference between the sketched and unsketched OLS solutions is bounded by a prescribed tolerance with high probability. This condition has no explicit dependence on spatial resolution. Appendix~\ref{sec:appendix_proof} gives the proof. Sketching can change which terms survive thresholding, so the bound gives no corresponding guarantee for the final MSTLS estimate. The sketch dimension used in the experiments is selected empirically. In Section~\ref{sec:results_offset_scaling}, we use the Euler--Bernoulli beam to compare sketched and unsketched MSTLS coefficient vectors. We examine how spatial resolution, noise level, and library size affect the sketch dimension needed to keep the geometric mean of their relative differences below a prescribed tolerance.

For each target equation, we combine the sketched blocks from all sampling times in a single global regression and estimate one coefficient vector. We do not update this vector as snapshots arrive and therefore cannot track time-varying coefficients. Our comparison with Online WSINDy thus focuses on identification accuracy at matched memory budgets for PDEs with fixed coefficients. Russo et al.~\cite{russo2025streaming} identify ODEs for the modal amplitudes to reconstruct the observed field. Their method does not directly estimate the coefficients of candidate PDE terms in physical coordinates, so the PDE recovery metrics used in our comparison with Online WSINDy do not apply. We therefore limit the comparison with the POD-based method to storage complexity in Section~\ref{sec:disc_related}. For a fixed number of POD modes, the storage required for the modes grows with spatial resolution and is independent of the number of sampling times $N_t$. Our method makes no low-rank assumption on the spatial data. For one target equation with $\Nlib$ candidate terms, the sketched target and library blocks occupy $k(\Nlib+1)$ entries per sampling time. Their total storage grows linearly with $N_t$ for fixed $k$ and $\Nlib$. For long streams, storing the spatial modes can therefore require less memory than retaining the sketched blocks, especially when few modes suffice for reconstruction or the spatial grid is coarse.

The remainder of the paper is organized as follows. Section~\ref{sec:tb} reviews WSINDy and its weak-form construction, the MSTLS sparse solver, the randomized-sketching theory for least squares, and the Online WSINDy baseline. Section~\ref{sec:method} develops the streaming algorithm and proves its equivalence to a block-diagonally sketched offline system. It summarizes the sketch-dimension bound proved in Appendix~\ref{sec:appendix_proof}. Section~\ref{sec:results} compares memory requirements and identification accuracy on four PDEs against the offline and online baselines. It also studies the empirical dependence of the MSTLS coefficient difference on sketch dimension using the Euler--Bernoulli beam. Section~\ref{sec:discussion} discusses possible reasons for the observed performance differences and compares the storage requirements of our method with those of Online WSINDy and POD-based streaming compression. It closes with the limitations and conclusions.


\section{Theoretical Background}
\label{sec:tb}

\subsection{Sparse Identification of Nonlinear Dynamics (SINDy)}
\label{sec:tb_wsindy}


SINDy~\cite{brunton2016discovering} recasts the discovery of a governing equation from the data as a sparse linear regression. Rudy~et~al.~\cite{rudy2017data} extended SINDy to identify PDEs from spatiotemporal measurements. The quantity of interest is a field
\begin{equation*}
\uvec(\x,t) : \Omega \times [0,T] \to \R^{\nvar},
\qquad \x \in \Omega \subset \R^{D},
\end{equation*}
assumed to obey a dynamic equation of the general form
\begin{equation}
\label{eq:pde_general}
\partial_t^{\alpha_0}\uvec = \fvec\!\left(\uvec,\, \uvec_{\x},\, \uvec_{\x \x},\, \dots\right),
\end{equation}
where $\partial_t^{\alpha_0}$ is the temporal derivative operator of order $\alpha_0\in\mathbb{N}$. Most systems we used for tests in Section~\ref{sec:results} have $\alpha_0=1$, whereas the Euler--Bernoulli beam in Section~\ref{sec:results} has $\alpha_0=2$. The right-hand side $\fvec$ is unknown. We assume that $\fvec$ has a sparse representation. It is a linear combination of a few candidate terms from a large prescribed set.

The field is observed on a uniform tensor-product grid in a rectangular domain $\Omega$. Each spatial axis $d=1,\dots,D$ has $N_d$ grid points. We assume an isotropic spatial grid with the same spacing $\Delta x$ along every axis. The total number of spatial samples is $N_x=\prod_{d=1}^{D}N_d$. The sampling times $\{t_1,\dots,t_{N_t}\}$ have spacing $\Delta t$. This uniform spacing enables the FFT-based weak-form evaluation described in Section~\ref{sec:tb_weakform}. At each time $t_l$, we observe a full spatial snapshot of $\uvec(\cdot,t_l)$ on this grid. It contains $\nvar$ state components with $N_x$ values per component. Vectorizing the snapshots and stacking them in time gives the data matrix $\U \in \R^{N_xN_t\times\nvar}$. Each row corresponds to a space--time sample $(\x_p,t_l)$. Rows are grouped by time, with the spatial index varying fastest within each time block. The columns correspond to state components. We denote its $m$-th column by $\U^{(m)}$. 

Let $\U_t^{\alpha_0}\in\R^{N_xN_t\times\nvar}$ denote the matrix of numerical estimates of the continuous-field derivative $\partial_t^{\alpha_0}\uvec$ at the same samples. In particular,
\begin{equation*}
\big[(\U_t^{\alpha_0})^{(m)}\big]_{(p,l)}
\;\approx\; (\partial_t^{\alpha_0}u^{(m)})(\x_p,t_l),
\end{equation*}
for $p=1,\dots,N_x$, $l=1,\dots,N_t$, and $m=1,\dots,\nvar$.
The superscript $\alpha_0$ in $\U_t^{\alpha_0}$ labels the derivative order, not a power of the data matrix.

We choose a library of candidate terms built from functions of the state and their spatial derivatives. Evaluating these terms at the sampling points gives the library matrix $\T(\U)\in\R^{N_xN_t\times\Nlib}$. Each column corresponds to one candidate term, with spatial derivatives evaluated numerically. SINDy then approximates the sampled dynamics by the linear regression system
\begin{equation}
\label{eq:sindy_system}
(\U_t^{\alpha_0})^{(m)} \;\approx\; \T(\U)\,\w^{(m)} ,
\end{equation}
where $\w^{(m)}\in\R^{\Nlib}$ contains the unknown coefficients for component $m$.

For example, consider a two-component field $\uvec=(u^{(1)},u^{(2)})^\top$ in one spatial dimension with $\alpha_0=1$. We use a shared library containing $1,u^{(1)},u^{(2)},u^{(1)}u^{(2)},\dots,\partial_{xx}u^{(2)}$. For components $m=1,2$, evaluating the corresponding continuous-field relation at the sampling points gives
\begin{equation}
\label{eq:sindy_system_expanded}
\underbrace{
\begin{bmatrix}
(\partial_t u^{(m)})(x_1,t_1) \\[1pt]
\vdots \\[1pt]
(\partial_t u^{(m)})(x_{N_x},t_1) \\[4pt]
(\partial_t u^{(m)})(x_1,t_2) \\[1pt]
\vdots \\[1pt]
(\partial_t u^{(m)})(x_{N_x},t_{N_t})
\end{bmatrix}
}_{\substack{\text{sampled target}\\\in\R^{N_xN_t}}}
\;\approx\;
\underbrace{
\begin{bmatrix}
1 & u^{(1)}(x_1,t_1) & u^{(2)}(x_1,t_1)
  & \cdots & (\partial_{xx}u^{(2)})(x_1,t_1) \\[1pt]
\vdots & \vdots & \vdots
  & \ddots & \vdots \\[1pt]
1 & u^{(1)}(x_{N_x},t_1) & u^{(2)}(x_{N_x},t_1)
  & \cdots & (\partial_{xx}u^{(2)})(x_{N_x},t_1) \\[4pt]
1 & u^{(1)}(x_1,t_2) & u^{(2)}(x_1,t_2)
  & \cdots & (\partial_{xx}u^{(2)})(x_1,t_2) \\[1pt]
\vdots & \vdots & \vdots
  & \ddots & \vdots \\[1pt]
1 & u^{(1)}(x_{N_x},t_{N_t}) & u^{(2)}(x_{N_x},t_{N_t})
  & \cdots & (\partial_{xx}u^{(2)})(x_{N_x},t_{N_t})
\end{bmatrix}
}_{\substack{\text{shared sampled library}\\
             \in\R^{N_xN_t\times\Nlib}}}
\,
\underbrace{
\begin{bmatrix}
w_1^{(m)} \\[1pt]
w_2^{(m)} \\[1pt]
w_3^{(m)} \\[1pt]
\vdots \\[1pt]
w_{\Nlib}^{(m)}
\end{bmatrix}
}_{\w^{(m)}\in\R^{\Nlib}}.
\end{equation}
The displayed target and library contain values of the continuous field and its derivatives at the sampling points. Their numerical approximations are $(\U_t^1)^{(m)}$ and $\T(\U)$ in \eqref{eq:sindy_system}.

The terms $1,u^{(1)},u^{(2)}$, and $u^{(1)}u^{(2)}$ are examples of monomials. For a vector-valued state, a monomial has the form $\prod_{m=1}^{\nvar}(u^{(m)})^{\tau_m}$, where each $\tau_m$ is a nonnegative integer. For a scalar state, these reduce to $1,u,u^2,\dots$. More generally, we select $Q$ scalar candidate functions $g_q:\R^{\nvar}\to\R$, $q=1,\dots,Q$. Each function maps the state value $\uvec(\x,t)$ at one space--time point to a scalar without using derivatives. The functions may include monomials or nonpolynomial functions, such as sine and cosine functions of the state components.

Spatial differentiation is specified separately by $S$ prescribed spatial-derivative multi-indices $\bm{\alpha}_s=(\alpha_{s,1},\dots,\alpha_{s,D})\in\mathbb{N}_0^D$, $s=1,\dots,S$. Here $\mathbb{N}_0=\{0,1,2,\dots\}$. The entry $\alpha_{s,d}$ gives the derivative order along spatial axis $d$, and
\[
\partial_{\x}^{\bm{\alpha}_s}
:=\prod_{d=1}^{D}\partial_{x_d}^{\alpha_{s,d}},
\qquad
|\bm{\alpha}_s|:=\sum_{d=1}^{D}\alpha_{s,d}.
\]
For example, in three spatial dimensions with $\x=(x,y,z)$, the multi-index $\bm{\alpha}_s=(0,1,1)$ specifies $\partial_y\partial_z$. The zero multi-index $\bm{\alpha}_s=\bm{0}$ gives the identity operator. These spatial multi-indices are distinct from the scalar temporal derivative order $\alpha_0$ in \eqref{eq:pde_general}.

The selected pairs $(s,q)$ are enumerated by a single library-column index $c=1,\dots,\Nlib$. Writing $(s(c),q(c))$ for the pair associated with column $c$, we define
\begin{equation}
\label{eq:candidate_term}
\Theta_c(\uvec)
:=\partial_{\x}^{\bm{\alpha}_{s(c)}}g_{q(c)}(\uvec).
\end{equation}
If all $SQ$ pairs are retained, then $\Nlib=SQ$. Otherwise, $\Nlib$ counts the selected pairs.

We solve \eqref{eq:sindy_system} enforcing sparsity through a sequential hard thresholding method to isolate a small set of active terms and recover the governing equation~\cite{rudy2017data}. For vector-valued states, one regression is solved for each component to be identified. The target $(\U_t^{\alpha_0})^{(m)}$ and coefficients $\w^{(m)}$ depend on $m$. The library $\T(\U)$ is evaluated on the full state and can be reused across the selected target equations. We write $\T$ for this library matrix below.

\subsubsection{Weak-Form Regression in WSINDy}
\label{sec:tb_weakform}

Assembling the target $(\U_t^{\alpha_0})^{(m)}$ and the spatial-derivative columns of $\T$ requires numerical differentiation of the noisy field. This ill-posed operation strongly amplifies noise~\cite{cortiella2021sparse,cortiella2023priori,wentz2023DSINDy}. WSINDy~\cite{messenger2021weak} avoids this operation by working with the weak form of the governing PDE. We multiply \eqref{eq:pde_general} by a smooth test function $\psi(\x,t)$ that is compactly supported in the sampled domain. Integration by parts over its support transfers all derivatives from the data to the analytically differentiable test function. For component $u^{(m)}$ and the $c$-th candidate term, integration by parts gives
\begin{equation}
\label{eq:ibp}
\begin{aligned}
\int\!\!\int \big(\partial_t^{\alpha_0} u^{(m)}\big)\, \psi \, d\x\,dt \;&=\; (-1)^{\alpha_0}\int\!\!\int u^{(m)}\, \partial_t^{\alpha_0}\psi \, d\x\,dt ,\\
\int\!\!\int \big(\partial_{\x}^{\bm{\alpha}_{s(c)}} g_{q(c)}(\uvec)\big)\, \psi \, d\x\,dt \;&=\; (-1)^{|\bm{\alpha}_{s(c)}|}\int\!\!\int g_{q(c)}(\uvec)\, \partial_{\x}^{\bm{\alpha}_{s(c)}}\psi \, d\x\,dt .
\end{aligned}
\end{equation}
The support of $\psi$ lies within the sampled domain. On the boundary of its support, $\psi$ and all its derivatives that appear in the boundary terms vanish. Thus, \eqref{eq:ibp} holds exactly. The resulting integrals require no derivatives of the data, thus mitigating the effect of measurement noise.

\paragraph{Test Functions.}
Following the standard WSINDy construction~\cite{messenger2021weak}, we start with a single separable test function centered at the origin. We call it the reference function. We use $K_x$ spatial centers $\Xvec_i$ and $K_t$ temporal centers $T_j$
on regular grids. Together, they define the space--time query set
\[\mathcal{Q}=\left\{(\Xvec_i,T_j)\mid i=1,\dots,K_x,\quad j=1,\dots,K_t\right\}.\]
We place a translated copy of the reference function at each query point:
\begin{equation}
\label{eq:testfcn}
\psi_{i,j}(\x,t) \;=\; \phi\!\left(\x - \Xvec_i\right)\,\vartheta\!\left(t - T_j\right),
\qquad
(\Xvec_i, T_j) \in \mathcal{Q},
\qquad
\phi(\x)=\prod_{d=1}^{D}\phi(x_d).
\end{equation}
We use the following spatial and temporal factors for the reference test function:
\begin{equation}
\label{eq:bump}
\begin{aligned}
\phi(x_d) &=
\begin{cases}
\left[1-\left(\dfrac{x_d}{m_x\Delta x}\right)^2\right]^{p_x},
& |x_d|<m_x\Delta x,\\
0, & \text{otherwise},
\end{cases}\\[3pt]
\vartheta(t) &=
\begin{cases}
\left[1-\left(\dfrac{t}{m_t\Delta t}\right)^2\right]^{p_t},
& |t|<m_t\Delta t,\\
0, & \text{otherwise}.
\end{cases}
\end{aligned}
\end{equation}
Here $\phi$ is the spatial factor and $\vartheta$ is the temporal factor. The spatial factor is a product of one-dimensional functions, one for each spatial coordinate. Both reference factors are even about the origin and are compactly supported piecewise polynomials. The integers $m_x$ and $m_t$ specify the support half-widths in grid intervals. The corresponding half-widths in physical coordinates are $m_x\Delta x$ and $m_t\Delta t$. The spatial support spans $2m_x+1$ grid points along each axis. The temporal support spans $2m_t+1$ grid points. The integer powers $p_x$ and $p_t$ control the smoothness at the support boundaries.

Let $r_x=\max_{c,d}\alpha_{s(c),d}$ denote the highest derivative order along any spatial axis in the candidate library. We choose $p_x\ge r_x+1$ and $p_t\ge\alpha_0+1$. The factors and all derivatives needed for integration by parts then vanish at the support boundaries. This eliminates the boundary terms in \eqref{eq:ibp}. The support widths control how strongly the weak form smooths the data. The test function parameters can be set directly or initialized using the data-driven spectral criterion of~\cite{messenger2021weak}. This criterion balances noise suppression and signal preservation. Table~\ref{tab:hyperparameters} lists the values used in this study. Section~\ref{sec:results_parameters} describes the selection procedure.

\paragraph{Query-Point Placement.}
The centers $(\Xvec_i,T_j)$ in (\ref{eq:testfcn}) are selected by uniformly subsampling the data grid with user-chosen strides $(s_x,s_t)$. Each spatial center is at least $m_x$ grid intervals from the spatial boundaries, and each temporal center is at least $m_t$ grid intervals from the endpoints of the observation interval. These margins keep the entire test function support within the sampled domain. Together with the vanishing conditions on the test functions described above, they ensure that \eqref{eq:ibp} has no boundary contribution. For a grid of $N$ points along an axis this leaves $\lfloor (N-2m-1)/s\rfloor+1$ admissible centers, so that
\begin{equation}
\label{eq:querypts}
K_x \;=\; \prod_{d=1}^{D}\left(\left\lfloor \frac{N_d - 2m_x - 1}{s_x}\right\rfloor + 1\right),
\qquad
K_t \;=\; \left\lfloor \frac{N_t - 2m_t - 1}{s_t}\right\rfloor + 1.
\end{equation}
The query set $\mathcal{Q}$ contains $K=K_xK_t$ points. Each point defines one translated copy of the reference test function.

\paragraph{Assembling the Weak-Form Regression System.}
For each state component $m$ to be identified, WSINDy constructs one weak equation for each test function $\psi_{i,j}$. After space--time integration, the $K_x$ equations sharing a temporal center $T_j$ form a target block $\bvec_j^{(m)}\in\R^{K_x}$ and a library block $\G_j\in\R^{K_x\times\Nlib}$. Applying \eqref{eq:ibp} defines their entries. Stacking the blocks over $j=1,\dots,K_t$ gives the weak-form regression system:
\begin{equation}
\label{eq:weakform_system}
\begin{gathered}
\begin{aligned}
\bigl[\bvec_j^{(m)}\bigr]_i
&=
(-1)^{\alpha_0}
\int\!\!\int
u^{(m)}\,\partial_t^{\alpha_0}\psi_{i,j}
\,d\x\,dt,
\\[4pt]
\bigl[\G_j\bigr]_{i,c}
&=
(-1)^{|\bm{\alpha}_{s(c)}|}
\int\!\!\int
g_{q(c)}(\uvec)\,
\partial_{\x}^{\bm{\alpha}_{s(c)}}\psi_{i,j}
\,d\x\,dt,
\end{aligned}
\\[10pt]
\underbrace{
\begin{bmatrix}
\bvec_1^{(m)}\\
\bvec_2^{(m)}\\
\vdots\\
\bvec_{K_t}^{(m)}
\end{bmatrix}
}_{\bvec^{(m)}\in\R^{K_xK_t}}
\;\approx\;
\underbrace{
\begin{bmatrix}
\G_1\\
\G_2\\
\vdots\\
\G_{K_t}
\end{bmatrix}
}_{\G\in\R^{K_xK_t\times\Nlib}}
\w^{(m)}.
\end{gathered}
\end{equation}
Here $i=1,\dots,K_x$ indexes rows within each block, and $c=1,\dots,\Nlib$ indexes candidate terms. The library matrix $\G$ is shared across the component equations. The target $\bvec^{(m)}$ and coefficients $\w^{(m)}$ depend on component $m$. Below, we fix one target component and omit its superscript $(m)$. Thus, $u$, $\bvec_j$, $\bvec$, and $\w$ refer to the component. The vector $\uvec$ continues to denote the full state.

Three structural facts about \eqref{eq:weakform_system} are used repeatedly in what follows. First, numerical quadrature on the uniform grid gives discrete convolutions. These convolve sampled candidate-function values with the reference test function and its derivatives. These convolutions are evaluated by FFT at near-linear cost in the data size~\cite{messenger2021weak}. Second, the test functions in \eqref{eq:testfcn} factor into spatial and temporal components. This factorization allows each space--time integral to be split into per-snapshot spatial integration and deferred temporal integration, as described in Section~\ref{sec:method_flow}. Third, each row of $(\bvec,\G)$ corresponds to a test function $\psi_{i,j}$. The sketching introduced in Section~\ref{sec:method} mixes rows only within each temporal block. It reduces the spatial-query dimension $K_x$ while preserving the temporal block structure of \eqref{eq:weakform_system}. Appendix~\ref{sec:appendix_proof} analyzes the block-diagonal sketch.

\subsubsection{Optimization Algorithm: MSTLS}
\label{sec:tb_mstls}

To solve the sparse regression problem in \eqref{eq:weakform_system}, we use the modified sequential-thresholded least squares (MSTLS) algorithm~\cite{messenger2021weak}. MSTLS alternates OLS with hard thresholding. It starts from the non-regularized least squares solution. For each candidate sparsity threshold $\lambda$ in a predefined finite set $\Lgrid$, MSTLS checks coefficient magnitudes against bounds determined by $\lambda$ and the ratio of the target norm to each column norm. It refits the retained terms by OLS and repeats the procedure until the active set stabilizes. MSTLS selects the smallest $\lambda$ minimizing the sum of the $\ell_2$ distance between the sparse and full fitted vectors, normalized by the $\ell_2$ norm of the full OLS fit, and the fraction of active terms. The exact thresholding bounds and cost function are given in~\cite{messenger2021weak}. Messenger and Bortz~\cite{messenger2021weak} suggest appropriate normalization of $\G$ and $\bvec$ to improve conditioning. In the least squares analysis, $\G$ and $\bvec$ denote the rescaled system.

\subsection{Randomized Sketching for Least Squares}
\label{sec:tb_sketching}

\paragraph{Johnson--Lindenstrauss Lemma and Subspace Embedding}
\label{sec:tb_jl}

Randomized sketching reduces dimension using a random linear map. The Johnson--Lindenstrauss (JL) lemma applies to a fixed finite set of vectors in $\R^N$. A suitable random linear map $\Smat\in\R^{k\times N}$ approximately preserves their pairwise Euclidean distances with high probability~\cite{woodruff2014sketching, mahoney2011randomized}. The number of rows $k$ is called the sketch dimension. We use the Gaussian sketch
\begin{equation}
\label{eq:sketch_def}
\Smat = \tfrac{1}{\sqrt{k}}\,\Rmat \in \R^{k\times N},
\qquad R_{ij} \overset{\text{i.i.d.}}{\sim} \mathcal{N}(0,1).
\end{equation}
Subspace embedding extends this geometric preservation to all vectors in a fixed subspace. Let $\G\in\R^{N\times d}$ have full column rank, so that $\col(\G)$ has dimension $d$. For $\epsilon_0\in(0,1)$, we call $\Smat$ an $\epsilon_0$-subspace embedding for $\col(\G)$ when it satisfies the following inequalities. 
\begin{equation}
\label{eq:subspace_embed}
(1-\epsilon_0)\,\norm{\G\w}_2^2 \;\le\; \norm{\Smat\G\w}_2^2 \;\le\; (1+\epsilon_0)\,\norm{\G\w}_2^2
\qquad \text{for every } \w\in\R^{d} .
\end{equation}
Let $\delta\in(0,1)$ be the allowed failure probability. For a Gaussian sketch, \eqref{eq:subspace_embed} holds with probability at least $1-\delta$ when $k \gtrsim (d + \log(1/\delta))/\epsilon_0^2$~\cite[Theorem~2.3]{woodruff2014sketching}. Throughout, $\epsilon_0$ denotes the geometric embedding distortion. We use $\epsilon$ for the least squares accuracy parameter introduced next.
 
These guarantees are established for a dense Gaussian random matrix with independent entries. Our streaming construction applies the same Gaussian sketch to the spatially integrated target and library blocks at each sampling time. After temporal integration, it produces the same system as a block-diagonal sketch of the offline WSINDy system. The standard dense Gaussian sketch result does not directly cover this block-diagonal structure. The streaming equivalence is established in Section~\ref{sec:method_sketch_view} and Appendix~\ref{sec:appendix_kron}. The embedding guarantee is proved in Appendix~\ref{sec:appendix_se} and used in Section~\ref{sec:method_theory} to derive the coefficient-error bound.

\paragraph{Least Squares Approximation via Sketching}
\label{sec:tb_sketched_ls}

Subspace embeddings are the standard tool for accelerating overdetermined least squares~\cite{sarlos2006improved, drineas2011faster, pilanci2015randomized}. Consider the least squares problem $\bvec \approx \G\w$ with the same matrix $\G$ and a target $\bvec\in\R^N$. We assume $N\gg d$. Its least squares solution $\wopt = \argmin_{\w}\,\norm{\G\w-\bvec}_2$ is approximated by the solution of a sketched problem with $k$ rows instead of $N$:
\begin{equation}
\label{eq:sketched_ls}
\wtil = \argmin_{\w}\,\big\lVert\,\Smat(\G\w - \bvec)\,\big\rVert_2 ,
\qquad \Smat\in\R^{k\times N},\;\; k\ll N .
\end{equation}
For $\epsilon\in(0,1)$, the two sketch conditions stated in Appendix~\ref{sec:appendix_framework} imply the following guarantees~\cite{drineas2011faster}. The residual of the sketched solution is nearly optimal.
\begin{equation}
\label{eq:residual_guarantee}
\norm{\G\wtil - \bvec}_2 \;\le\; (1+\epsilon)\,\norm{\G\wopt - \bvec}_2 .
\end{equation}
A near-optimal residual does not by itself certify accurate coefficients. Accurate coefficients are essential because they encode the identified physics. Let $\UG\in\R^{N\times d}$ have orthonormal columns spanning $\col(\G)$. Throughout, $\Imat$ denotes an identity matrix. Its size is indicated by a subscript when needed. Then $\UG^\top\UG=\Imat_d$, and $\UG\UG^\top$ is the orthogonal projector onto $\col(\G)$. Assume that $\norm{\UG\UG^{\!\top}\bvec}_2 \ge \gamma\norm{\bvec}_2$ for some $\gamma\in(0,1]$. Together with the two sketch conditions, this assumption gives the following coefficient error bound~\cite{drineas2011faster}:
\begin{equation}
\label{eq:drineas_bound}
\big\lVert\,\wopt - \wtil\,\big\rVert_2
\;\le\; \sqrt{\epsilon}\;\,\kappa(\G)\,\sqrt{\gamma^{-2}-1}\;\,\big\lVert\wopt\big\rVert_2 .
\end{equation}

\subsection{Online WSINDy}
\label{sec:tb_online}

 We compare against the online WSINDy framework of Messenger et al.~\cite{messenger2022online} as the principal baseline. Online WSINDy assembles a windowed analogue of \eqref{eq:weakform_system} using a sliding window of size $\Kmem$ snapshots. We initialize the full coefficient vector by OLS on the first $\Kmem$ snapshots. Once the buffer is full, each incoming snapshot replaces the oldest one. The windowed weak-form library and target $(\G^{(t)},\bvec^{(t)})$ are then reassembled by FFT convolution over the current window. Online WSINDy updates the coefficient estimates as new snapshots arrive, enabling online tracking of the identified dynamics. Each coefficient update uses a single proximal-gradient step on the current window. This update consists of a gradient step on the windowed least squares objective followed by hard thresholding to enforce sparsity. The procedure updates the coefficients without solving a global batch problem over all data observed so far. The sparsity threshold $\lambda$ is also updated according to a time-varying rule. The retained raw snapshots require $\mathcal{O}(\Kmem N_x\nvar)$ storage. Our method estimates one coefficient vector per target equation over the full observation interval and therefore cannot track time-varying coefficients. For the fixed-coefficient PDEs considered here, we compare identification accuracy at matched memory budgets using the Online estimate after the final window update.

The finite window imposes a constraint that is central to the comparisons in Sections~\ref{sec:results} and~\ref{sec:discussion}. In our Online comparisons, the temporal test function must fit within the window while leaving at least two query centers. With $s_t=1$, this gives
\begin{equation}
\label{eq:online_mt_cap}
m_t \;\le\; \left\lfloor \frac{\Kmem-2}{2}\right\rfloor .
\end{equation}
Consecutive temporal test function centers are one snapshot interval $\Delta t$ apart. The margin in \eqref{eq:online_mt_cap} therefore guarantees at least two temporal query points per window. The window capacity $\Kmem$ therefore limits the temporal support length and the resulting noise filtering supplied by the weak form. Section~\ref{sec:disc_mechanism} examines how this coupling affects identification accuracy. It also analyzes incremental coefficient updates. Section~\ref{sec:results_parameters} specifies the window sizes and remaining online hyperparameters.


\section{Methodology: Streaming WSINDy with Randomized Sketching}
\label{sec:method}

We now build on the components reviewed in Section~\ref{sec:tb} towards a streaming WSINDy algorithm with reduced storage requirements. Space--time separability allows each snapshot to be spatially integrated on arrival, with temporal integration deferred. A fixed Gaussian sketch reduces the spatial row dimension of the resulting library and target blocks. We then establish two analytical results. First, the streaming construction produces the same library matrix and target vector as applying a block-diagonal sketch to the standard offline WSINDy system. Second, we derive a sketch-dimension condition that bounds the relative difference between the sketched and offline least squares solutions with high probability.

\subsection{From Offline Batch Processing to a Streaming Pipeline}
\label{sec:method_flow}

The standard offline WSINDy formulation assembles the weak-form system \eqref{eq:weakform_system} from data over the entire observation interval. In a streaming setting, snapshots $\uvec(\cdot,t_l)$ arrive sequentially, so the complete dataset is not available in advance. The batch assembly must therefore be reorganized to process snapshots as they arrive. Space--time separability permits spatial integration of each incoming snapshot, with the resulting library and target blocks retained for deferred temporal integration. This reformulation enables the sequential assembly of the system.

Retaining these blocks at their original spatial row dimension can still require substantial storage. To reduce this storage cost, we apply the same fixed Gaussian sketch to the spatially integrated target and library blocks at each sampling time, reducing their spatial row dimension from $K_x$ to the sketch dimension $k$. Only the sketched blocks are retained. The snapshot and unsketched blocks are discarded after processing. Temporal integration is subsequently performed on the stored sketched blocks to assemble the sketched target vector and library matrix.

\begin{figure}[pos=!htbp]
  \centering
  \input{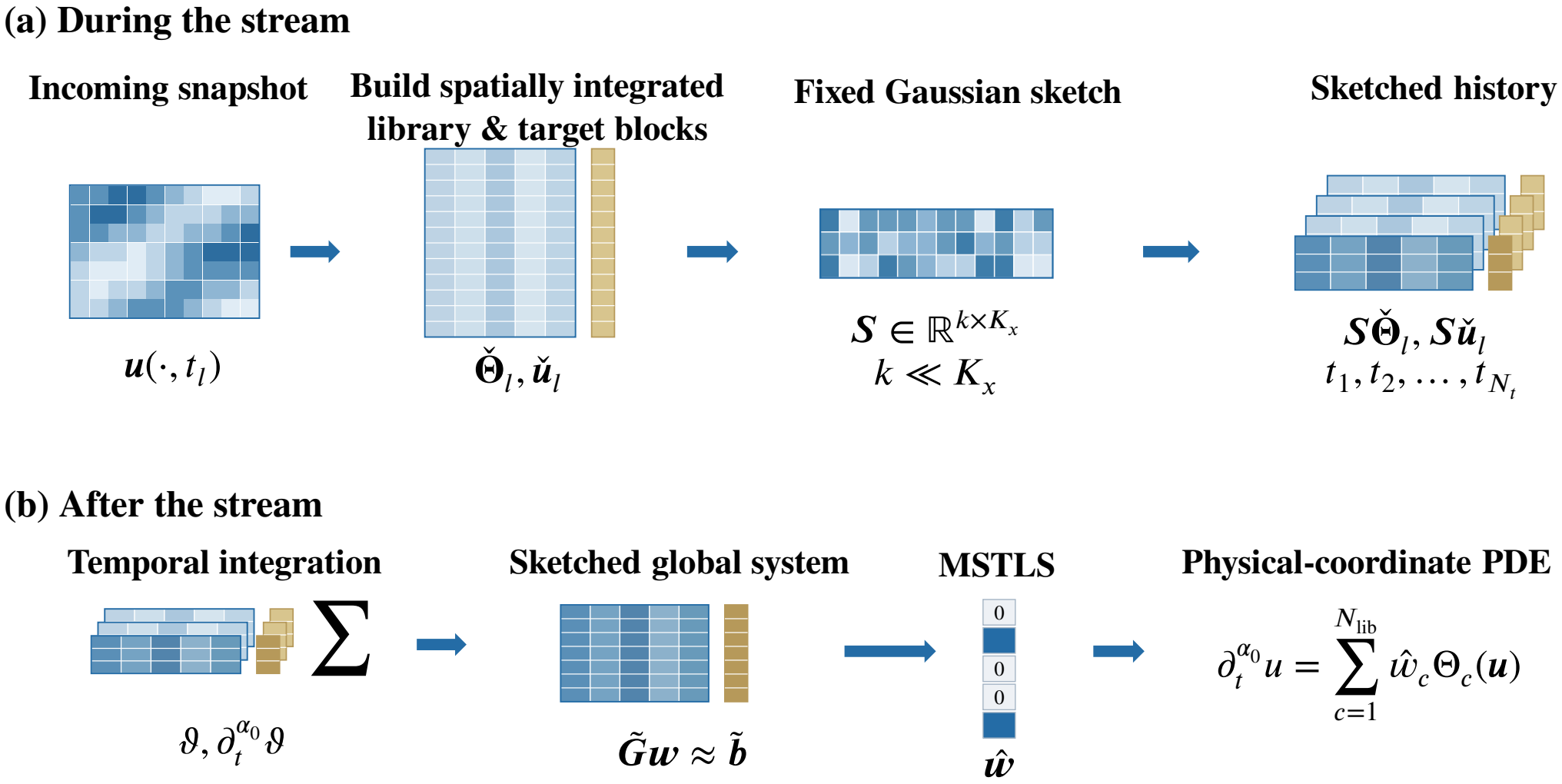}
  \caption{Streaming WSINDy pipeline. (a) Each snapshot produces spatially integrated library and target blocks, shown in blue and gold. The same fixed Gaussian sketch $\Smat$ reduces their spatial row count from $K_x$ to $k$. Only the sketched blocks are retained. (b) Deferred temporal integration assembles the sketched global system $(\tilde{\G},\tilde{\bvec})$ from the retained history. MSTLS then identifies a sparse PDE in physical coordinates. Section~\ref{sec:method_flow} and Algorithm~\ref{alg:streaming_wsindy} give the details. The initial schematic was generated using ChatGPT (OpenAI, GPT-6 Astra) and subsequently revised by the authors.}
  \label{fig:streaming_flow}
\end{figure}

The separable test function $\psi_{i,j}(\x,t)=\phi(\x-\Xvec_i)\,\vartheta(t-T_j)$ splits the space--time integral in \eqref{eq:weakform_system} into spatial and temporal integrals. The spatial integral can be evaluated independently for each snapshot. For a target entry, the temporal derivative acts on $\vartheta$, not on the data:
\begin{equation}
\label{eq:separation}
\bigl[\bvec_j\bigr]_i
=
(-1)^{\alpha_0}
\int\!
\bigg(
\underbrace{
\int u(\x,t)\,\phi(\x-\Xvec_i)\,d\x
}_{\text{spatial integration (per snapshot)}}
\bigg)
\,\partial_t^{\alpha_0}\vartheta(t-T_j)\,dt.
\end{equation}
For library column $c$, the spatial derivatives act on $\phi$ through $\partial_{\x}^{\bm{\alpha}_{s(c)}}\phi$ while the temporal factor is $\vartheta$. In the common first-order case $\alpha_0=1$, the target factor is $(-1)^{\alpha_0}\partial_t^{\alpha_0}\vartheta=-\partial_t\vartheta$. The Euler--Bernoulli example uses $\alpha_0=2$. This separation enables streaming. We evaluate the spatial integral as each snapshot arrives and defer the temporal integral. Figure~\ref{fig:streaming_flow} and Algorithm~\ref{alg:streaming_wsindy} summarize the pipeline. It consists of a per-snapshot loop followed by finalization.

\paragraph{Per-Snapshot Streaming Loop.}
For each incoming snapshot at $t_l$, we form the spatially integrated target and library blocks by FFT convolution with one row per spatial query point $\Xvec_i$. A check accent denotes a spatially integrated quantity before sketching. Convolving the sampled target $u(\cdot,t_l)$ with $\phi$ gives the target block $\check{\uvec}_l\in\R^{K_x}$. For column $c$ of the library block $\check{\T}_l\in\R^{K_x\times\Nlib}$, we convolve $g_{q(c)}(\uvec(\cdot,t_l))$ with $(-1)^{|\bm{\alpha}_{s(c)}|}\partial_{\x}^{\bm{\alpha}_{s(c)}}\phi$. Before temporal integration, we apply the same fixed Gaussian sketch $\Smat\in\R^{k\times K_x}$ from \eqref{eq:sketch_def} to the target and library blocks at $t_l$, reducing their spatial row count from $K_x$ to $k\ll K_x$.

The sketch matrix $\Smat$ is generated one row at a time instead of storing it in full. The $h$-th row is reproduced from the derived seed $\xi_h$ for $h=1,\dots,k$. Each $\xi_h$ is determined by the master seed $\xi$ and the row index $h$. The loop multiplies each row by the spatial blocks and then discards it, as shown in Algorithm~\ref{alg:streaming_wsindy}. This reduces the memory needed to hold the sketch from $\mathcal{O}(kK_x)$ to $\mathcal{O}(K_x)$. After sketching, we discard the raw snapshot and unsketched spatial blocks. We append only $\Smat\check{\T}_l\in\R^{k\times \Nlib}$ and $\Smat\check{\uvec}_l\in\R^{k}$ to the retained history. During each step, the raw snapshot and unsketched spatial blocks occupy transient memory. The memory footprint has two parts. The transient part is reused at each step. The persistent sketched history grows by $k(\Nlib+1)$ entries per snapshot. In the present implementation, persistent storage therefore grows linearly with $N_t$ and is unbounded for an indefinite stream. Section~\ref{sec:results_memory} counts both parts and reports their combined storage. For fixed $m_t$, we could avoid this linear growth by buffering $2m_t+1$ sketched blocks for temporal integration and applying sequential QR updates~\cite{hammarling2008updating} to the resulting regression rows.

\begin{algorithm}[t]
\caption{Streaming WSINDy with Randomized Sketching}
\label{alg:streaming_wsindy}
\begin{algorithmic}[1]
\Require snapshot stream $\{\uvec(\cdot,t_l)\}_{l=1}^{N_t}$;
target component $m_\star$;
test functions $\phi,\vartheta$ and query grids;
candidate terms $\{\Theta_c\}_{c=1}^{\Nlib}$ built from monomials;
sketch dimension $k$; master seed $\xi$; threshold grid $\Lgrid$
\Ensure sparse coefficients $\w$ for component $m_\star$ in the original units
\State Define $\xi_h$ from $\xi$ and $h$ for $h=1,\dots,k$
\State Compute the spatial and temporal scale factors $\gamma_x$ and $\gamma_t$ from the test functions, derivative orders, and grid spacings
\State Incorporate $\gamma_x,\gamma_t$ into the test function derivative weights
\State Initialize empty sketched histories $\mathcal{H}_{\T}$ and $\mathcal{H}_u$
\State Initialize the power sums $P^{(m)}_2,P^{(m)}_{2\beta}\gets0$ for $m=1,\dots,\nvar$
\Statex \textit{Streaming loop}
\For{$l=1$ \textbf{to} $N_t$}
  \State Receive snapshot $\uvec(\cdot,t_l)$
  \For{$m=1$ \textbf{to} $\nvar$}
    \State $P^{(m)}_2\gets P^{(m)}_2+\sum_{p=1}^{N_x}|u^{(m)}(\x_p,t_l)|^2$
    \State $P^{(m)}_{2\beta}\gets P^{(m)}_{2\beta}+\sum_{p=1}^{N_x}|u^{(m)}(\x_p,t_l)|^{2\beta}$
  \EndFor
  \State Form $\check{\T}_l$ by spatial weak-form FFT convolution
  \State Form $\check{\uvec}_l$ by spatial FFT convolution of $u^{(m_\star)}(\cdot,t_l)$ with $\phi$
  \For{$h=1$ \textbf{to} $k$}
    \State Regenerate $\Smat_{h,:}\in\R^{1\times K_x}$ from $\xi_h$
    \State $(\Smat\check{\T}_l)_{h,:}\gets\Smat_{h,:}\check{\T}_l$
    \State $(\Smat\check{\uvec}_l)_h\gets\Smat_{h,:}\check{\uvec}_l$
    \State Discard $\Smat_{h,:}$
  \EndFor
  \State Append $\Smat\check{\T}_l$ to $\mathcal{H}_{\T}$ and $\Smat\check{\uvec}_l$ to $\mathcal{H}_u$
  \State Discard the raw snapshot, $\check{\T}_l$, and $\check{\uvec}_l$
\EndFor
\Statex \textit{One-shot finalization}
\State Form $\tilde{\G}$ by temporal FFT convolution of $\mathcal{H}_{\T}$ with $\vartheta$
\State Form $\tilde{\bvec}$ by temporal FFT convolution of $\mathcal{H}_u$ with $(-1)^{\alpha_0}\partial_t^{\alpha_0}\vartheta$
\State Compute the amplitude scale $\gamma_u^{(m)}$ from the power sums for $m=1,\dots,\nvar$
\State Scale column $c$ of $\tilde{\G}$ by $\prod_{m=1}^{\nvar}(\gamma_u^{(m)})^{-\tau_{c,m}}$ for each $c$
\State Scale $\tilde{\bvec}$ by $(\gamma_u^{(m_\star)})^{-1}$
\State Recover $\w$ by MSTLS on $(\tilde{\G},\tilde{\bvec})$ over $\Lgrid$
\State \Return $\w$
\end{algorithmic}
\end{algorithm}

\paragraph{One-Shot Finalization.}
Finalization can begin when the stream pauses or a sufficient temporal record has accumulated. We then integrate the buffered sketched blocks in time using FFT convolution. For each temporal query point $T_j$, $j=1,\dots,K_t$, we assemble the target and library blocks from the stored contributions at the sampling times $t_l$. The library uses $\vartheta$, and the target uses $\partial_t^{\alpha_0}\vartheta$ as specified in \eqref{eq:separation}:
\begin{equation}
\label{eq:temporal_block}
\tilde{\G}_j = \sum_{l=1}^{N_t} \big(\Smat\,\check{\T}_l\big)\,\vartheta(t_l - T_j)\,\Delta t \in \R^{k\times \Nlib},
\qquad
\tilde{\bvec}_j = (-1)^{\alpha_0}\sum_{l=1}^{N_t} \big(\Smat\,\check{\uvec}_l\big)\,\partial_t^{\alpha_0}\vartheta(t_l - T_j)\,\Delta t \in \R^{k}.
\end{equation}
On the uniform temporal grid, these quadrature sums are discrete convolutions. We evaluate them by FFT. The full compressed system is obtained by stacking these $K_t$ blocks over the temporal query points:
\begin{equation}
\label{eq:temporal_assembly}
\tilde{\G} =
\begin{bmatrix} \tilde{\G}_1 \\ \vdots \\ \tilde{\G}_{K_t} \end{bmatrix}
\in \R^{kK_t\times \Nlib},
\qquad
\tilde{\bvec} =
\begin{bmatrix} \tilde{\bvec}_1 \\ \vdots \\ \tilde{\bvec}_{K_t} \end{bmatrix}
\in \R^{kK_t}.
\end{equation}
The sparse coefficients are then recovered by applying MSTLS (Section~\ref{sec:tb_mstls}) to $\tilde{\bvec}\approx\tilde{\G}\w$. The squared residual norm is additive over the stacked temporal-query blocks:
\begin{equation}
\label{eq:residual_decomp}
\big\|\,\tilde{\bvec} - \tilde{\G}\w\,\big\|_2^2
= \sum_{j=1}^{K_t} \big\|\,\tilde{\bvec}_j - \tilde{\G}_j\,\w\,\big\|_2^2 .
\end{equation}
Each block $(\tilde{\G}_j,\tilde{\bvec}_j)$ is assembled from the per-snapshot sketched contributions in \eqref{eq:temporal_block}. The equivalence proved in Section~\ref{sec:method_sketch_view} shows that this construction gives exactly the sketched offline objective. The retained compressed history allows us to solve this problem at any time, using the temporal blocks completed so far, without revisiting the discarded raw data.

\paragraph{Data Rescaling.}
Only the amplitude scales $\gamma_u^{(m)}$ depend on the data. The coordinate scales $\gamma_x$ and $\gamma_t$ are fixed by the test functions and the grid. Both coordinate scales can be computed before the first snapshot arrives. Offline WSINDy computes $\gamma_u^{(m)}$ from the full record of raw snapshots. Our streaming loop does not retain this record. For the monomial libraries used in this study, column $c$ uses the candidate function $g_{q(c)}(\uvec)=\prod_{m=1}^{\nvar}(u^{(m)})^{\tau_{c,m}}$ and the spatial multi-index $\bm{\alpha}_{s(c)}$. Here $\tau_{c,m}$ is the exponent of component $m$ in the monomial selected for column $c$. The column scaling factor separates into a coordinate factor and an amplitude factor:
\begin{equation}
\label{eq:col_scale}
\mu_c \;=\; \gamma_x^{-|\bm{\alpha}_{s(c)}|} \prod_{m=1}^{\nvar} \big(\gamma_u^{(m)}\big)^{-\tau_{c,m}}.
\end{equation}
The coordinate factor is folded into the spatial test function coefficients during assembly, as in offline WSINDy. The factor $\gamma_t$ is absent from \eqref{eq:col_scale} because the library terms of Table~\ref{tab:hyperparameters} contain no time derivatives. We multiply the temporal derivative weights for the target by $\gamma_t^{-\alpha_0}$. For the selected target component $m_\star$, the overall target scaling factor is $\mu_b=\gamma_t^{-\alpha_0}(\gamma_u^{(m_\star)})^{-1}$. The sketch $\Smat$ combines rows within each library column without mixing columns. Amplitude rescaling multiplies each column by a constant shared by all snapshots. Applying this constant before or after sketching gives the same result. The constant can also be taken outside the spatial and temporal integrals. We therefore apply the amplitude factors computed from the full record once after assembly.

To compute the amplitude scales, the loop retains two power sums of the $m$-th component:
\begin{equation}
\label{eq:power_sums}
P^{(m)}_{2}=\sum_{p,l}\big|u^{(m)}(\x_p,t_l)\big|^{2},
\qquad
P^{(m)}_{2\beta}=\sum_{p,l}\big|u^{(m)}(\x_p,t_l)\big|^{2\beta}.
\end{equation}
Here $\beta$ is the highest exponent of a single state component in the monomial library. Each arriving snapshot updates $2\nvar$ running scalars and is then discarded. These sums add only $2\nvar$ numbers to persistent storage. No additional snapshot buffer is needed for rescaling. At finalization, they yield the same amplitude scales as offline WSINDy. The column scaling factor $\mu_c$ is the same as in offline WSINDy. Following the WSINDy implementation of Messenger and Bortz~\cite{messenger2021weak}, we multiply the coefficient for column $c$ obtained from each OLS fit within MSTLS by $\mu_c/\mu_b$ to restore its original units before thresholding. Only the stage at which the amplitude scaling factors enter $\tilde{\G}$ and $\tilde{\bvec}$ changes.

\subsection{Why Sketching Can Precede Temporal Integration}
\label{sec:method_sketch_view}

The streaming pipeline sketches the spatially integrated target and library blocks at each sampling time before temporal integration. This order produces the same system as applying a block-diagonal sketch to the assembled offline system. The identity follows from the Kronecker structure of the two operations. Let $\check{\T} = [\,\check{\T}_1^{\top}\;\cdots\;\check{\T}_{N_t}^{\top}\,]^{\top}\in\R^{K_xN_t\times \Nlib}$ stack the spatially integrated library blocks from Section~\ref{sec:method_flow}. Let $\check{\uvec}=[\,\check{\uvec}_1^{\top}\ \cdots\ \check{\uvec}_{N_t}^{\top}\,]^{\top}$ stack the corresponding target blocks. Applying the same fixed sketch $\Smat\in\R^{k\times K_x}$ to each library block gives
\begin{equation}
\label{eq:blockdiag_sketch}
\big(\Imat_{N_t}\otimes \Smat\big)\,\check{\T}
= \mathrm{blkdiag}\big(\Smat,\dots,\Smat\big)
\begin{bmatrix}
\check{\T}_1 \\ \vdots \\ \check{\T}_{N_t}
\end{bmatrix}
=
\begin{bmatrix}
\Smat\,\check{\T}_1 \\ \vdots \\ \Smat\,\check{\T}_{N_t}
\end{bmatrix}.
\end{equation}
The same operator sketches the stacked target $\check{\uvec}$.

Define the temporal quadrature matrices $\Phimat,\Psimat\in\R^{K_t\times N_t}$ by $\Phi_{j,l}=\vartheta(t_l-T_j)\,\Delta t, \qquad \Psi_{j,l}=(-1)^{\alpha_0}\partial_t^{\alpha_0}\vartheta(t_l-T_j)\,\Delta t$. Their rows correspond to temporal query points $T_j$, and their columns correspond to sampling times $t_l$. The matrix $\Phimat$ supplies the library weights. The matrix $\Psimat$ supplies the target weights. Equations~\eqref{eq:temporal_block} and~\eqref{eq:temporal_assembly} then give:
\begin{equation}
\label{eq:streaming_temporal_system}
\begin{aligned}
\tilde{\G}&=(\Phimat\otimes\Imat_k)(\Imat_{N_t}\otimes\Smat)\check{\T}\\[4pt]
&=
\begin{pmatrix}
\Phi_{1,1}\Imat_k & \cdots & \Phi_{1,N_t}\Imat_k\\
\vdots & \ddots & \vdots\\
\Phi_{K_t,1}\Imat_k & \cdots & \Phi_{K_t,N_t}\Imat_k
\end{pmatrix}
\begin{pmatrix}
\Smat\check{\T}_1\\
\vdots\\
\Smat\check{\T}_{N_t}
\end{pmatrix},
\\[6pt]
\tilde{\bvec}&=(\Psimat\otimes\Imat_k)(\Imat_{N_t}\otimes\Smat)\check{\uvec}.
\end{aligned}
\end{equation}
For temporal query point $T_j$, the block $\Phi_{j,l}\Imat_k$ weights the contribution from snapshot $l$. Summing over $l$ performs temporal quadrature separately for each of the $k$ sketched rows. Thus, temporal integration combines snapshot blocks without further mixing their spatial rows. The target uses the same construction with $\Psimat$.

Using the same quadrature, the unsketched WSINDy library and target in \eqref{eq:weakform_system} can be written as
\begin{equation}
\label{eq:offline_temporal_system}
\G=(\Phimat\otimes\Imat_{K_x})\check{\T},
\qquad
\bvec=(\Psimat\otimes\Imat_{K_x})\check{\uvec}.
\end{equation}
Define the sketch of this assembled system by $\Stil=\Imat_{K_t}\otimes\Smat\in\R^{kK_t\times K_xK_t}$. The Kronecker mixed-product identity gives
\begin{equation}
\label{eq:streaming_kron_identity}
\begin{aligned}
\tilde{\G}&=(\Phimat\otimes\Imat_k)\,(\Imat_{N_t}\otimes\Smat)\,\check{\T}\\
&=(\Phimat\otimes\Smat)\check{\T}\\
&=(\Imat_{K_t}\otimes\Smat)(\Phimat\otimes\Imat_{K_x})\check{\T}=\Stil\G,\\[4pt]
\tilde{\bvec}&=(\Psimat\otimes\Imat_k)\,(\Imat_{N_t}\otimes\Smat)\,\check{\uvec}\\
&=(\Psimat\otimes\Smat)\check{\uvec}\\
&=(\Imat_{K_t}\otimes\Smat)(\Psimat\otimes\Imat_{K_x})\check{\uvec}=\Stil\bvec.
\end{aligned}
\end{equation}
The streaming construction therefore produces the same library and target as applying $\Stil$ to the offline system. This equivalence holds for any fixed $\Smat$. Appendix~\ref{sec:appendix_kron} explains why we use one shared sketch across snapshots. These block operators describe the mathematical construction. The implementation processes each snapshot separately. It forms neither $\Imat_{N_t}\otimes \Smat$ nor the uncompressed stack $\check{\T}$. Only $\Smat\check{\T}_l$ and $\Smat\check{\uvec}_l$ are retained for temporal integration. The final system has $k K_t$ rows instead of $K_x K_t$ rows, with the same $\Nlib$ candidate columns.

\subsection{Sketch Dimension: A Coefficient-Error Bound for Gaussian Sketches}
\label{sec:method_theory}

Section~\ref{sec:method_sketch_view} identifies the streamed system as the offline system sketched by $\Stil=\Imat_{K_t}\otimes\Smat$. We now determine a sufficient sketch dimension $k$ that controls the difference between their OLS coefficients. This requires an embedding guarantee for $\Stil$ and verification of the two conditions of Drineas~et~al.~\cite{drineas2011faster} stated in Appendix~\ref{sec:appendix_framework}. The dense Gaussian result assumes independent Gaussian entries throughout the sketching matrix. The block-diagonal matrix $\Stil$ repeats the same sketch block on its diagonal and has zero off-diagonal blocks. Thus, it does not satisfy this assumption. We summarize how these guarantees yield a sufficient condition on $k$. Their proofs are given in Appendix~\ref{sec:appendix_proof}.

Appendix~\ref{sec:appendix_se} proves an $\epsilon_0$-subspace embedding guarantee for $\Stil$ on $\col([\,\G\;\;\bvec\,])$. This space has dimension at most $(d+1)$, where $d=\Nlib$. The guarantee holds with probability at least $1-\delta$ when $k\gtrsim\big(d+\log(1/\delta)\big)/\epsilon_0^2$. Appendix~\ref{sec:appendix_framework} then verifies the two Drineas conditions. The first prevents excessive contraction of the library column space. The second keeps the sketched offline residual approximately orthogonal to the sketched library column space. Taking $\epsilon_0$ to be a sufficiently small constant multiple of $\sqrt{\epsilon}$ satisfies both conditions. Here $0<\epsilon<1$ is the least squares accuracy parameter from Section~\ref{sec:tb_sketched_ls}. Together, these results give
\begin{equation}
\label{eq:ls_rowcount}
k \;\gtrsim\; \big(d+\log(1/\delta)\big)\,\big/\,\epsilon
\end{equation}
Let $\epsilon_w\in(0,1)$ denote the target relative coefficient tolerance. We require $\norm{\wopt-\wtil}_2\le\epsilon_w\norm{\wopt}_2$. By \eqref{eq:drineas_bound}, it suffices to choose $0<\epsilon<1$ such that $\epsilon\,\kappa^2(\G)(\gamma^{-2}-1)\le\epsilon_w^2$. Combining this condition with \eqref{eq:ls_rowcount} gives the following sufficient dimension. Appendix~\ref{sec:appendix_dimension} provides the derivation.

\begin{equation}
\label{eq:sketch_bound}
k \;>\; c'\,\big(d+\log(1/\delta)\big)
\left(1+\frac{\kappa^2(\G)(\gamma^{-2}-1)}{\epsilon_w^2}\right).
\end{equation}
For a full-column-rank $\G$, this tolerance holds with probability at least $1-\delta$ under \eqref{eq:sketch_bound}. The quantity $\kappa(\G)$ is the condition number of the rescaled weak-form library. The columns of $\UG$ form an orthonormal basis for $\col(\G)$. Assume $\UG\UG^\top\bvec\ne\bm{0}$. Define $\gamma=\norm{\UG\UG^\top\bvec}_2/\norm{\bvec}_2$, so that $0<\gamma\le1$. The constant $c'>0$ is absolute.

The bound \eqref{eq:sketch_bound} does not assume low spatial rank: Its row count per block scales with the regression dimension $d$, not with the number of spatial modes needed to represent the field, as in POD-based compression~\cite{russo2025streaming}. 

Poor conditioning increases the sufficient sketch dimension in \eqref{eq:sketch_bound} when a set of candidate functions is fixed. A smaller $\gamma$ indicates that the library columns explain less of the target and can also increase the requirement. Missing governing terms or heavy noise can reduce $\gamma$. The bound has no explicit dependence on $N_x$ or $N_t$. Changing the resolution changes the assembled $\G$ and $\bvec$, so it may change $\kappa(\G)$ and $\gamma$.

The bound above applies to OLS. It does not establish a coefficient-error guarantee for MSTLS, whose thresholding can select different terms after sketching. The bound shows how the sufficient sketch dimension depends on conditioning and on the fraction of the target norm explained by the library. The Euler--Bernoulli example in Section~\ref{sec:results_offset_scaling} illustrates how conservative this sufficient condition can be. Our implementation does not assemble the unsketched system, so $\kappa(\G)$ and $\gamma$ are unavailable for choosing $k$ during streaming. Section~\ref{sec:results_offset_scaling} therefore examines MSTLS empirically using spatial resolution, noise level, and candidate library size as directly controlled parameters. We measure the relative coefficient difference between sketched and unsketched MSTLS fits. We also estimate the sketch dimension needed to reach a prescribed relative difference.

\subsection{Characteristics and Advantages}
\label{sec:method_advantages}

The location of the sketch gives three structural advantages. First, retained history consists only of the sketched library and target blocks. Retaining these blocks requires $\mathcal{O}(k\,N_t\,\Nlib)$ memory. This requirement has no explicit dependence on $N_x$. Section~\ref{sec:results_memory} accounts for the transient memory required during processing. Second, when the compressed record fits in memory, the method retains the full temporal record. The temporal support $m_t$ can then match the offline choice over the same observation interval. It is not capped by a rolling-window capacity. Finalization solves one global MSTLS problem over this record. Section~\ref{sec:disc_mechanism} discusses these features as possible explanations for the observed differences from windowed Online WSINDy. Third, the method identifies a PDE directly in physical coordinates. Sketching changes the rows of the regression system while preserving the span of the candidate PDE terms in the original physical variables. Sequential QR can also preserve the global fit and the original PDE library but for a fixed temporal support.


\section{Numerical Results}
\label{sec:results}
This section evaluates the proposed method on four PDE systems. The identification experiments in Section~\ref{sec:results_identification} use 18 runs per configuration at each noise ratio (NR) from 0.0 to 1.0 in steps of 0.1. The sketch-dimension study in Section~\ref{sec:results_offset_scaling} uses 200 realizations per configuration on the parameter grids specified there.

\subsection{Experimental Setup}
\label{sec:results_setup}

The test suite contains two 1D and two 2D systems. Each tests a different capability. The Euler--Bernoulli (EB) beam tests recovery of a high-order spatial derivative ($u_{xxxx}$). The Kuramoto--Sivashinsky (KS) equation tests how $k$ affects identification from spatiotemporally chaotic data. The anisotropic porous medium (PM) equation tests recovery of cross-derivative terms from a 2D field. One such term is $(u^2)_{xy}$. The 2D Navier--Stokes (NS) flow past a cylinder tests high-dimensional data with three state components. Table~\ref{tab:pde_verification} summarizes the equations and raw data dimensions.

\begin{table}[pos=!htbp]
\centering
\caption{Test PDEs and raw data dimensions using the notation of Section~\ref{sec:tb_wsindy}. For the 1D systems, $N_2=1$. The coefficients in each PDE are the ground-truth values used to generate its dataset.}
\label{tab:pde_verification}
\renewcommand{\arraystretch}{1.5}
\begin{tabular}{lll}
\toprule
\textbf{Model} & \textbf{PDE} & \textbf{Data Size ($\nvar \times N_1 \times N_2 \times N_t$)} \\ \midrule
Euler-Bernoulli Beam & $u_{tt} = -10\, u_{xxxx}$ & $1 \times 2001 \times 1 \times 1001$ \\
Kuramoto-Sivashinsky & $u_t = -0.5(u^2)_x - u_{xx} - u_{xxxx}$ & $1 \times 256 \times 1 \times 301$ \\
Anisotropic Porous Medium & $u_t = 0.3 (u^2)_{xx} - 0.8 (u^2)_{xy} + (u^2)_{yy}$ & $1 \times 200 \times 200 \times 128$ \\
Navier-Stokes (2D) & $\omega_t = - (\omega u)_x - (\omega v)_y + 0.01 \omega_{xx} + 0.01 \omega_{yy}$ & $3 \times 326 \times 151 \times 1001$ \\ \bottomrule
\end{tabular}
\end{table}

The EB dataset is constructed analytically from beam eigenmodes. It satisfies $u_{tt}=-10\,u_{xxxx}$ exactly. The KS and PM datasets are taken from the WSINDy group's public repository~\cite{messenger2021weak}. The NS solution is computed with COMSOL. Appendix~\ref{sec:appendix_data_generation} gives the domain, boundary, and initial conditions. Streaming WSINDy draws an independent Gaussian sketch for each of the 18 runs. At nonzero noise ratios, each run also uses an independent noise field. Its reported averages, therefore, reflect both noise and sketch variability.

Gaussian white noise is added to the clean data following the convention of~\cite{messenger2021weak}. The observation is $\U=\U^{\star}+\epsvec$. Here $\U^{\star}$ is the clean field sampled on the space--time grid, and $\epsvec$ contains independent additive Gaussian entries. State components may differ in magnitude, so we set their noise standard deviation separately. Let $\U^{\star(m)}$ denote the $m$-th column of $\U^{\star}$. The corresponding noise entries are drawn from $\mathcal{N}(0,(\sigma^{(m)})^2)$, where
\begin{equation}
\label{eq:noise_def}
\sigma^{(m)} \;=\; \mathrm{NR}\cdot\big\|\U^{\star(m)}\big\|_{\mathrm{RMS}},
\qquad
\big\|\U^{\star(m)}\big\|_{\mathrm{RMS}}
=\left(\frac{1}{N_xN_t}\sum_{p=1}^{N_x}\sum_{l=1}^{N_t}\big|\U^{\star(m)}(\x_p,t_l)\big|^2\right)^{1/2}.
\end{equation}
Here $\U^{\star(m)}(\x_p,t_l)$ denotes the entry at sample $(\x_p,t_l)$. NR is the ratio of the noise standard deviation to the RMS amplitude of the clean components. All components use the same NR. At $\mathrm{NR}=1$, the noise standard deviation equals the signal RMS. For the scalar state, the index $m$ can be omitted. Each component of the NS state $(\omega,u,v)$ uses its own $\sigma^{(m)}$ to achieve the common NR.

\subsection{Performance Metrics}
\label{sec:results_metrics}

We quantify recovery with three metrics. Let $\widehat{\w}$ denote the coefficient vector returned by the method being evaluated. The first is: 
\begin{equation}
\label{eq:TPR}
\mathrm{TPR}
=\frac{\mathrm{TP}}{\mathrm{TP}+\mathrm{FP}+\mathrm{FN}}.
\end{equation}
Following the WSINDy convention~\cite{messenger2021weak}, we call this the true positivity ratio. TP counts terms whose true and estimated coefficients are both nonzero. FP counts terms whose true coefficients are zero but whose estimated coefficients are nonzero. FN counts terms whose true coefficients are nonzero but whose estimated coefficients are zero. Identifying exactly the terms with nonzero true coefficients gives $\mathrm{TPR}=1$. The second metric is the overall relative coefficient error
\begin{equation}
\label{eq:E2}
E_2(\widehat{\w})
=\frac{\Big\|\widehat{\w}-\wtrue\Big\|_2}{\Big\|\wtrue\Big\|_2}.
\end{equation}
It uses all candidate coefficients. It therefore includes errors in the true coefficients and nonzero estimates for terms absent from the true equation.

The third metric measures relative error on the nonzero true coefficients. Let $\mathcal{A}=\{\,c\mid(\wtrue)_c\neq 0\,\}$ denote their index set. For each $c\in\mathcal{A}$, define the error rate
\begin{equation}
\label{eq:error_rate}
r_c(\widehat{\w})
=\frac{\big|(\widehat{\w})_c-(\wtrue)_c\big|}{\big|(\wtrue)_c\big|},
\qquad c\in\mathcal{A}.
\end{equation}
The per-term error tables report $r_c$ as a percentage for each nonzero true coefficient. In these tables, a true coefficient estimated as exactly zero is marked ``Fail'' and has $100\%$ relative error. We summarize these rates by their $\ell_2$ norm over $\mathcal{A}$:
\begin{equation}
\label{eq:etp}
\etrue(\widehat{\w})
=\Big\|\big(r_c(\widehat{\w})\big)_{c\in\mathcal{A}}\Big\|_2 .
\end{equation}
The figures report $100\,\etrue$ as a percentage. Unlike $E_2$, $\etrue$ ignores false positives and measures errors only in the nonzero true coefficients. A true term recovered as zero contributes $r_c=1$ to $\etrue$. This makes the metric sensitive to missing small coefficients that may contribute little to $E_2$. Each true term contributes through its own relative error. A diffusion coefficient that is only 1\% of a dominant coefficient, therefore, receives equal weight for the same relative error.

The three metrics above compare recovery with the true coefficients. For the identification experiments, the coefficient tables report means over the 18 realizations. The per-term errors and $\etrue$ curves are computed from these mean coefficients. We compute TPR and $E_2$ separately for each realization and plot their means. In figures showing both metrics, the error bars indicate $\pm1$ standard deviation. A fourth diagnostic, $\mathrm{rel}(k)$, compares sketched and unsketched recovery on identical data using the same pipeline. It isolates the change caused by sketching. Section~\ref{sec:results_offset_scaling} defines and uses this diagnostic.

\subsection{Parameter Setup}
\label{sec:results_parameters}

Streaming and Offline WSINDy use the same candidate library, test function supports $(m_x,m_t)$, degrees $(p_x,p_t)$, and strides $(s_x,s_t)$. Both select the sparsity threshold from $\Lgrid=\{10^{-4+j\frac{4}{99}}:j\in\{0,\dots,99\}\}$. In the main KS and PM comparisons, we use the test function supports, degrees, and query strides of~\cite{messenger2021weak}. For EB and NS, we initialize the test function supports and degrees using the automatic selection procedure of~\cite{messenger2021weak} with $\hat{\tau}=3$ and $\tau=10^{-10}$. We then manually compare nearby settings and select those that best recover the known PDEs. We give highest priority to the TPR and also consider errors in the estimated coefficients. For each comparison, we keep the candidate library and weak-form parameters fixed across noise levels. Table~\ref{tab:hyperparameters} lists these settings for the main comparisons. For the additional KS comparison in Figure~\ref{fig:ks_ols_mstls}, we set $(s_x,s_t)=(8,1)$ for Offline and Streaming to match Online.

For Online WSINDy, we use the same spatial test function parameters $(m_x,p_x)$ as Offline for each problem in Table~\ref{tab:hyperparameters}. For EB and NS, these are the values selected by the manual search. The window capacity limits the temporal half-support through~\eqref{eq:online_mt_cap}. We set $m_t=\min\big(\lfloor(\Kmem-2)/2\rfloor,\;m_t^*\big)$, where $m_t^*$ is the offline half-support selected in Table~\ref{tab:hyperparameters}. The floor term keeps the test function inside the buffer and allows at least two temporal query points per window. We thus choose the largest half-support no greater than $m_t^*$ that leaves at least two temporal query points in the window. For first-order time derivatives, this rule can yield $m_t=1$, for which all sampled temporal derivative weights vanish. We retain these cases to illustrate the effect of memory constraints on the feasibility of identification, as discussed in Section~\ref{sec:disc_mechanism}. We use $p_t=9$ as in~\cite{messenger2022online}. We set $s_t=1$ to place temporal query centers one snapshot interval apart within each window. We use the spatial-query subsampling strategy of~\cite{messenger2022online} to control the size of the windowed regression. We select $s_x$ using a target of 5,000 regression rows. The sparsity threshold $\lambda$ follows the method's time-varying update rule.

The additional parameters are the sketch dimension $k$ for Streaming and the window size $\Kmem$ for Online. For each realization, we report the Online coefficient vector after the final window update. We test multiple values of both. The recovery tables and figure legends identify each value next to its method. Unless otherwise specified, Offline and Streaming use the default code settings in the MATLAB code of Messenger and Bortz~\cite{messenger2021weak}. Online uses the default code settings in the MATLAB code of Messenger et al.~\cite{messenger2022online}.

\begin{table}[pos=!htbp]
\centering
\caption{Weak-form hyperparameters used to identify each test PDE. The library combines the listed candidate functions and spatial multi-indices. The Navier--Stokes row specifies restrictions on their combinations. Here $[n]=\{1,\dots,n\}$, and all exponents and derivative orders are nonnegative integers.}
\label{tab:hyperparameters}
\renewcommand{\arraystretch}{1.3}
\resizebox{\textwidth}{!}{
\begin{tabular}{lccccc}
\toprule
\textbf{Model} & \textbf{Candidate Functions ($g_q$)} & \textbf{Spatial Multi-indices ($\bm{\alpha}_s$)} & \textbf{\shortstack{Half-supports\\$(m_x, m_t)$}} & \textbf{\shortstack{Degrees\\$(p_x, p_t)$}} & \textbf{\shortstack{Strides\\$(s_x, s_t)$}} \\ \midrule
Euler-Bernoulli Beam
& $(u^j)_{j\in[2]}$ & $\{(\ell)\}_{0\le\ell\le5}$ & (800, 108) & (6, 6) & (1, 1) \\

Kuramoto-Sivashinsky
& $(u^j)_{j\in[3]}$ & $\{(\ell)\}_{0\le\ell\le5}$ & (23, 22) & (10, 10) & (5, 6) \\

Anisotropic Porous Medium
& $(u^j)_{j\in[3]}$ & $\{(\ell_1,\ell_2)\}_{0\le\ell_1,\ell_2\le3}$ & (37, 20) & (8, 10) & (8, 5) \\

Navier-Stokes (2D)
& $\begin{cases} (\omega^a u^b v^c)_{1\le a+b+c\le2} & |\bm{\alpha}_s|=0 \\ (\omega^a u^b v^c)_{0\le a+b+c\le3,\ a>0} & |\bm{\alpha}_s|>0 \end{cases}$ & $\{(\ell,0),(0,\ell)\}_{0\le\ell\le2}$ & (32, 50) & (9, 12) & (4, 4) \\ \bottomrule
\end{tabular}
}
\end{table}

\subsection{Memory Requirements}
\label{sec:results_memory}

The required $k$ and $\Kmem$ depend on the dynamics. We therefore compare storage requirements by counting the entries in the arrays specified below. The memory counts below are for one target equation and $\nvar$ observed state components. We count only raw snapshots for Offline and Online WSINDy, whereas for Streaming we also count the intermediate arrays listed in Tables~\ref{tab:streaming_memory_breakdown_eb_transposed}--\ref{tab:streaming_memory_breakdown_ns} of Appendix~\ref{sec:appendix_memory_breakdown}. Excluding work arrays for Offline and Online makes the estimated savings from Streaming smaller. These counts exclude additional storage for temporal finalization, FFT workspace, and the MSTLS solve. Transient storage holds the current snapshot, one sketch row, and the spatially integrated library and target blocks together with their sketched versions. These arrays are overwritten at each sampling time, so their storage does not grow with stream length. Persistent storage holds the accumulated sketched history and grows by $k(\Nlib+1)$ entries per snapshot. The running power sums add $2\nvar$ scalars. Persistent storage accounts for most of the total memory requirement in the listed configurations. Table~\ref{tab:memory_summary} gives the memory requirements for all four systems.

For the anisotropic porous medium equation, Streaming with $k=100$ requires 684,902 entries. Each raw snapshot contains $N_x\nvar=40{,}000$ entries. Dividing the Streaming requirement by this snapshot size gives a matched Online window of 17 snapshots. This window gives $m_t=7$, compared with the offline value $m_t^*=20$ in Table~\ref{tab:hyperparameters}. At this memory requirement, Streaming retains the sketched library and target blocks from all 128 snapshots.

The largest relative memory reduction in these tests occurs for the 2D NS system. With three observed state components, its Streaming memory requirement is over 96\% lower than Offline for every tested $k$. The savings can be smaller for compact 1D datasets such as KS. The KS raw history occupies only about 0.6~MB. For $k\ge14$, Streaming uses more memory than the history.

\begin{table}[pos=!htbp]
\centering
\caption{Memory requirements in double-precision entries for Streaming and Offline WSINDy. Counts follow Section~\ref{sec:results_memory}, and percentages are relative to Offline. ``Matched Online $\Kmem$'' is the window size whose raw-snapshot storage differs from the Streaming requirement by at most one snapshot.}
\label{tab:memory_summary}
\begin{tabular}{llrrr}
\hline
Equation & Method & \shortstack{Memory\\(entries)} & \shortstack{Relative to\\Offline} & Matched Online $\Kmem$ \\
\hline
Euler--Bernoulli Beam & Offline ($N_t=1001$) & 2{,}003{,}001 & 100.0\% & $\Kmem=1001$ \\
 & Streaming $k=5$   & 72{,}747    & 3.6\%  & 36 \\
 & Streaming $k=10$  & 137{,}877   & 6.9\%  & 68 \\
 & Streaming $k=20$  & 268{,}137   & 13.4\% & 134 \\
 & Streaming $k=50$  & 658{,}917   & 32.9\% & 329 \\
 & Streaming $k=100$ & 1{,}310{,}217 & 65.4\% & 654 \\
\hline
Kuramoto--Sivashinsky & Offline ($N_t=301$) & 77{,}056 & 100.0\% & $\Kmem=301$ \\
 & Streaming $k=2$   & 12{,}574 & 16.3\% & 49 \\
 & Streaming $k=5$   & 29{,}788 & 38.7\% & 116 \\
 & Streaming $k=10$  & 58{,}478 & 75.9\% & 228 \\
\hline
Anisotropic Porous Medium & Offline ($N_t=128$) & 5{,}120{,}000 & 100.0\% & $\Kmem=128$ \\
 & Streaming $k=20$  & 179{,}222 & 3.5\%  & 4 \\
 & Streaming $k=50$  & 368{,}852 & 7.2\%  & 9 \\
 & Streaming $k=100$ & 684{,}902 & 13.4\% & 17 \\
\hline
Navier--Stokes (2D) & Offline ($N_t=1001$) & 147{,}825{,}678 & 100.0\% & $\Kmem=1001$ \\
 & Streaming $k=10$  & 722{,}736   & 0.5\% & 5 \\
 & Streaming $k=20$  & 1{,}223{,}736 & 0.8\% & 8 \\
 & Streaming $k=50$  & 2{,}726{,}736 & 1.8\% & 18 \\
 & Streaming $k=100$ & 5{,}231{,}736 & 3.5\% & 35 \\
\hline
\end{tabular}
\end{table}

\subsection{Equation Identification Performance}
\label{sec:results_identification}

We now evaluate coefficient recovery on the four systems. For each PDE, the error-rate table in the main text and the $\etrue$ figure compare Offline, Streaming, and Online. We select one representative value of $k$ for Streaming and choose $\Kmem$ to match its memory requirement. The figures that show both TPR and $E_2$ cover all tested values of $k$ and $\Kmem$. Tables~\ref{tab:eb_recovery_coeffs_app}--\ref{tab:ns_recovery_results_full_updated} in Appendix~\ref{sec:appendix_coefficient_recovery} report the mean coefficients for Offline, Streaming, and Online in the main comparisons.

\subsubsection{Euler-Bernoulli Equation}
\begin{figure}[pos=!htbp]
    \centering
    \includegraphics[width=0.4\textwidth]{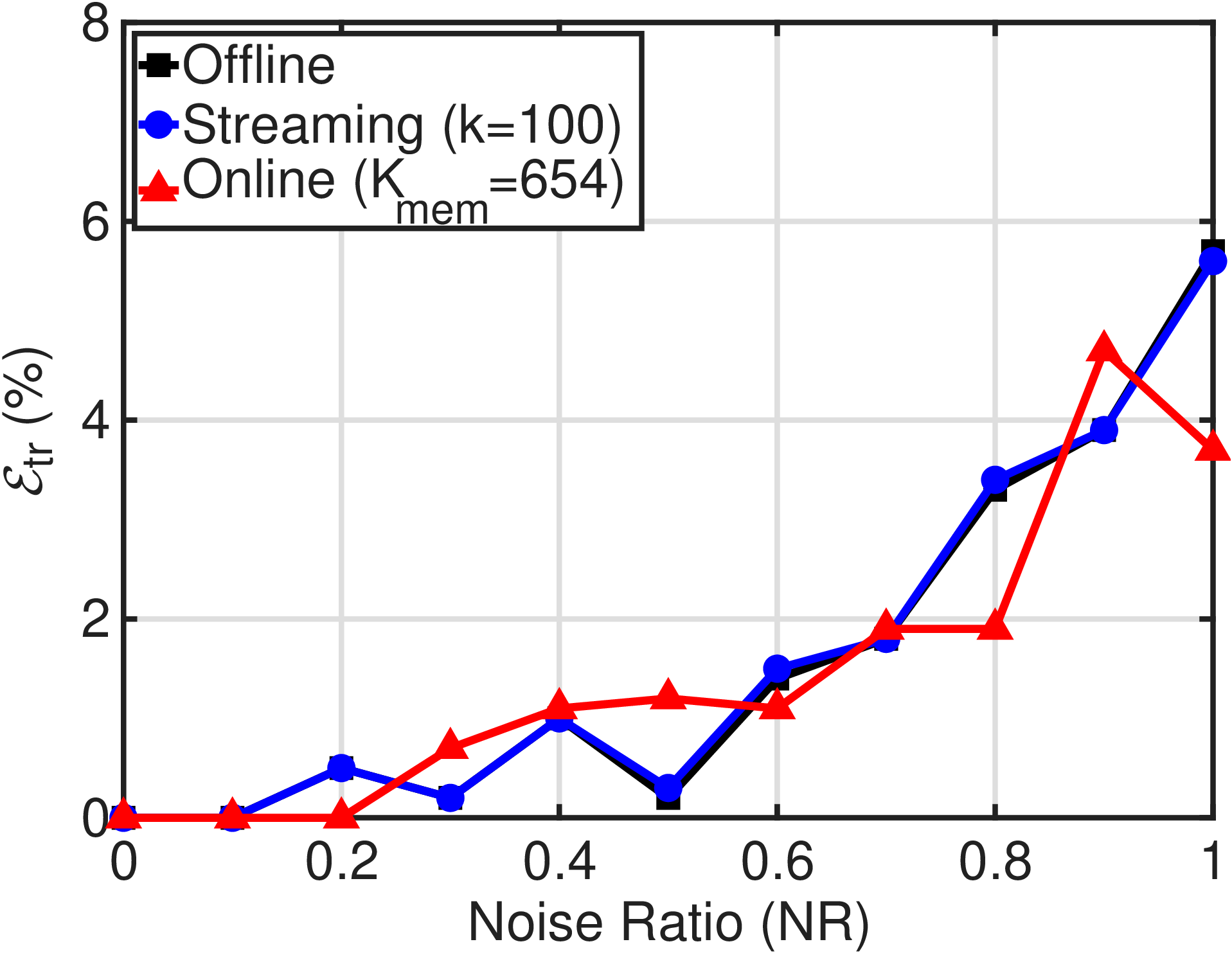}
    \caption{Coefficient error $\etrue(\widehat{\w})$ (equation~\eqref{eq:etp}) for the Euler--Bernoulli beam equation. Streaming and Online are at their representative memory-matched configurations.}
    \label{fig:l2_norm_eb}
\end{figure}

The representative memory-matched pair is Streaming with $k=100$ and Online with $\Kmem=654$. Both use about $65\%$ of the Offline memory, as shown in Table~\ref{tab:memory_summary}. Table~\ref{tab:eb_recovery_error_rates} compares the relative error in the mean $u_{xxxx}$ coefficient. The Streaming and Offline errors differ by less than $0.2$ percentage points at every tested noise ratio. Both errors remain below about $6\%$ up to $\mathrm{NR}=1.0$. For Online, the relative error in the mean $u_{xxxx}$ coefficient also stays below $5\%$. The Streaming and Offline $\etrue$ curves nearly coincide in Figure~\ref{fig:l2_norm_eb}.

\begin{figure}[pos=!htbp]
    \centering

    \begin{subfigure}[b]{0.48\textwidth}
        \centering
        \includegraphics[width=\textwidth]{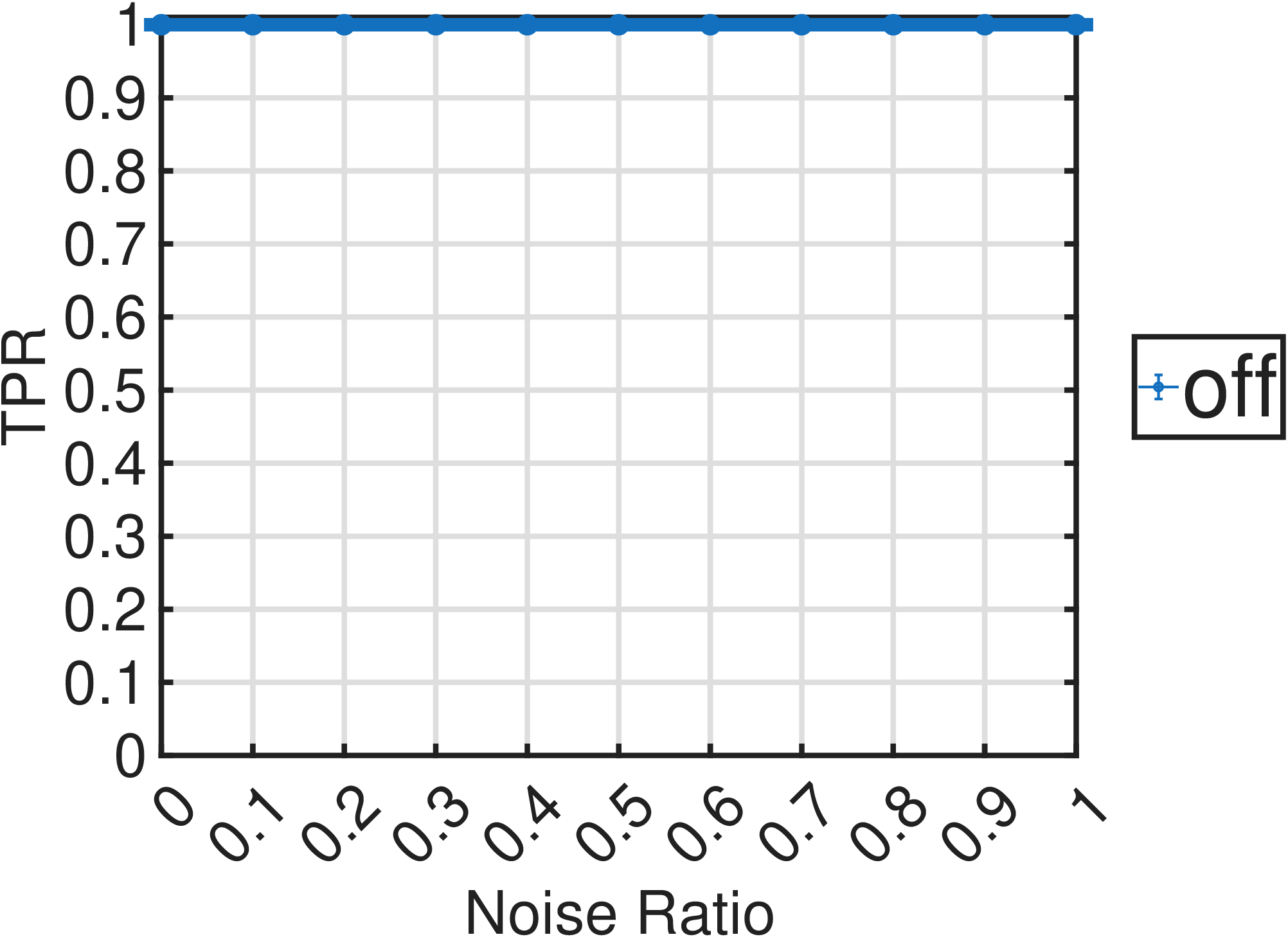}
        \caption{Offline: TPR}
        \label{fig:offline_tpr}
    \end{subfigure}
    \hfill
    \begin{subfigure}[b]{0.48\textwidth}
        \centering
        \includegraphics[width=\textwidth]{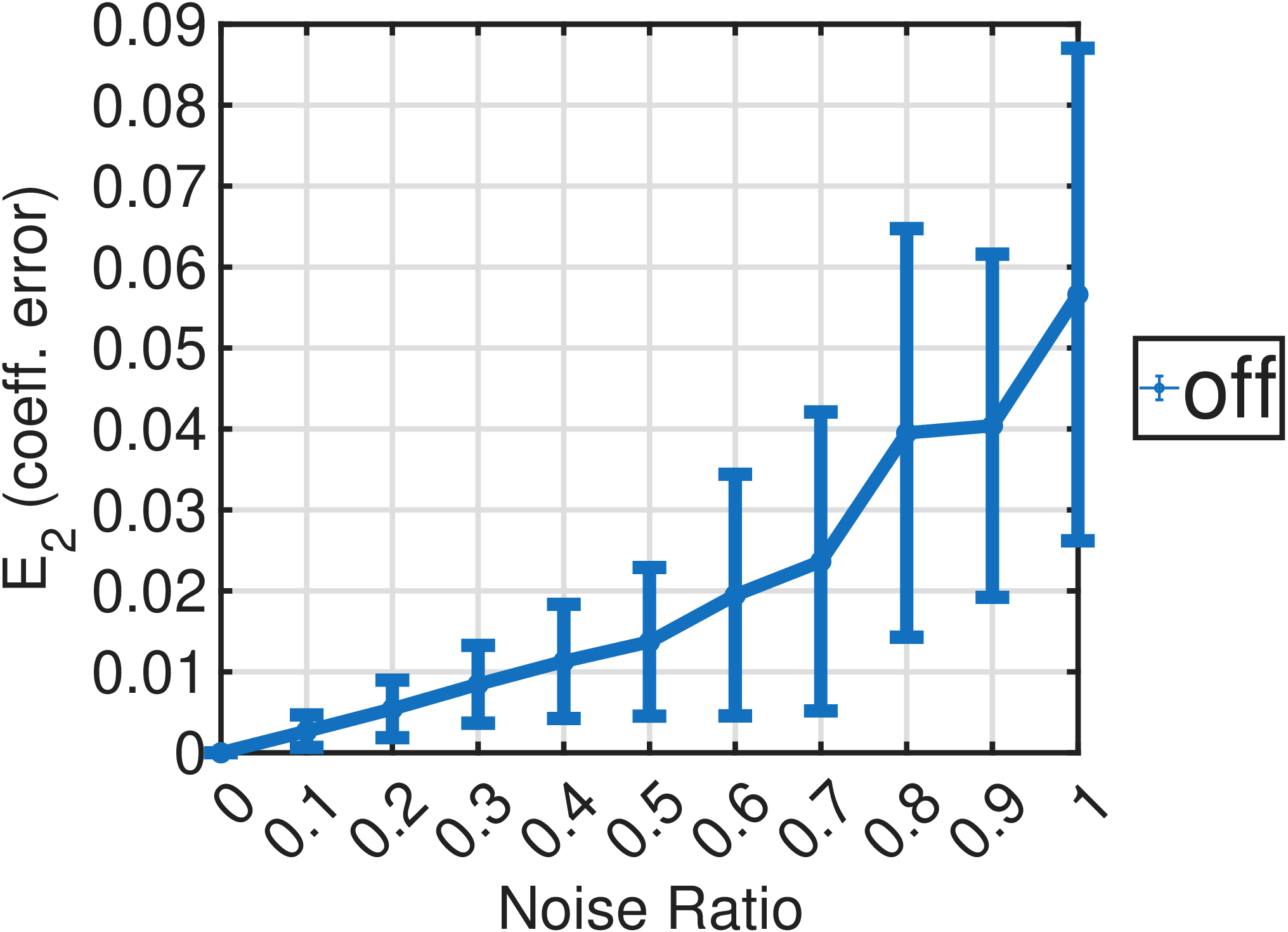}
        \caption{Offline: $E_2$}
        \label{fig:offline_e2}
    \end{subfigure}

    \vspace{0.4cm}

    \begin{subfigure}[b]{0.48\textwidth}
        \centering
        \includegraphics[width=\textwidth]{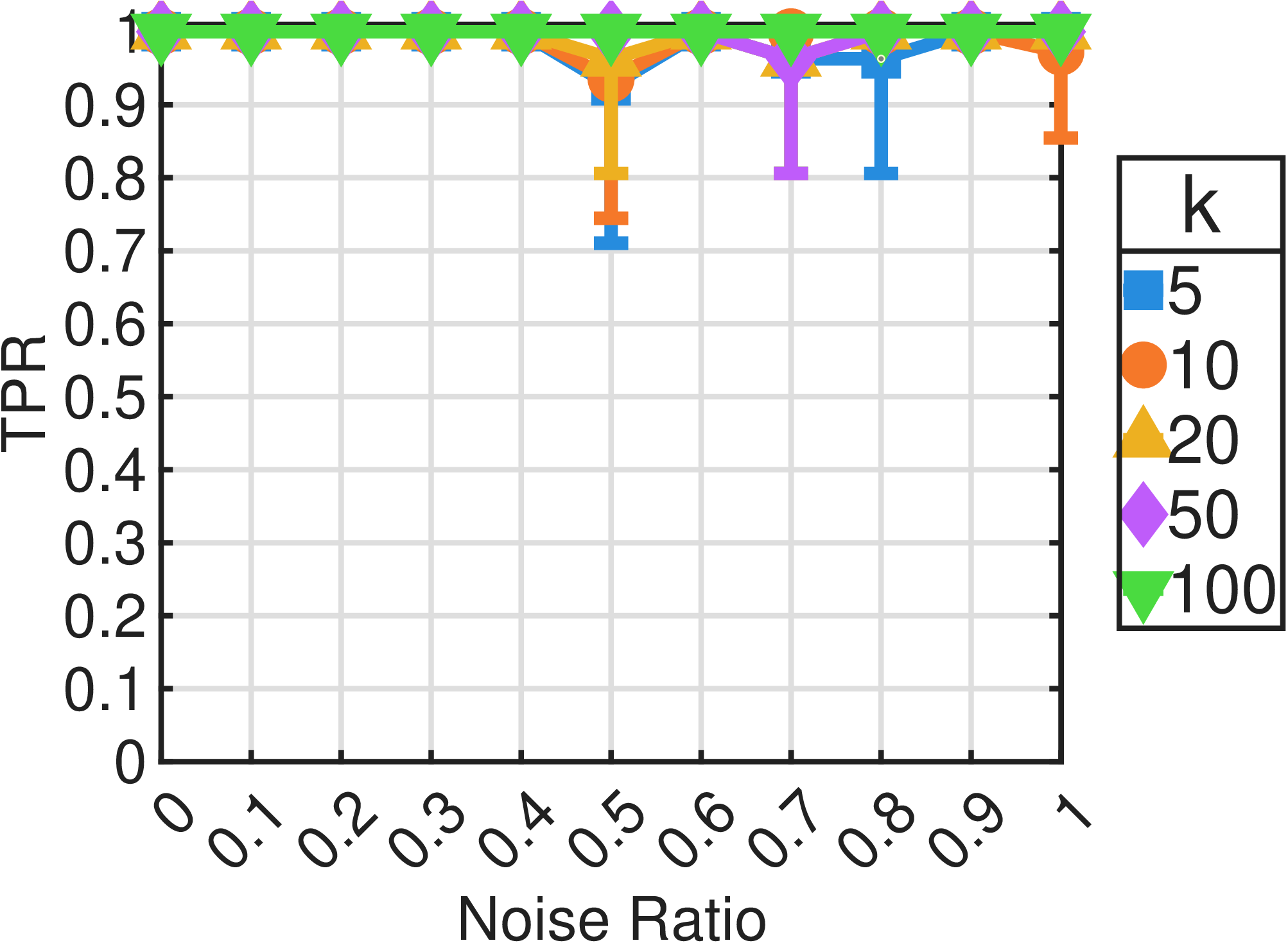}
        \caption{Streaming: TPR}
        \label{fig:streaming_tpr}
    \end{subfigure}
    \hfill
    \begin{subfigure}[b]{0.48\textwidth}
        \centering
        \includegraphics[width=\textwidth]{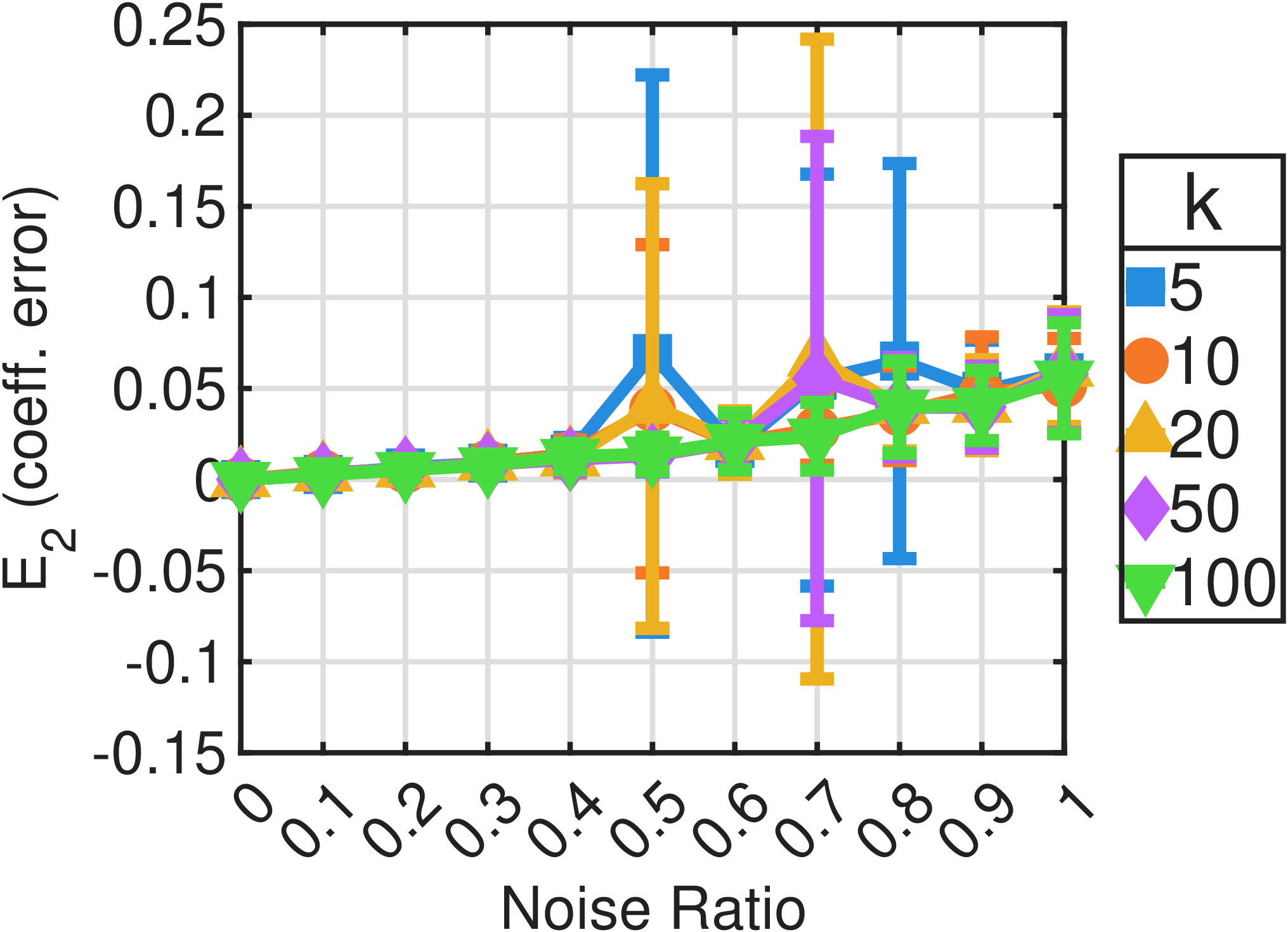}
        \caption{Streaming: $E_2$}
        \label{fig:streaming_e2}
    \end{subfigure}

    \vspace{0.4cm}

    \begin{subfigure}[b]{0.48\textwidth}
        \centering
        \includegraphics[width=\textwidth]{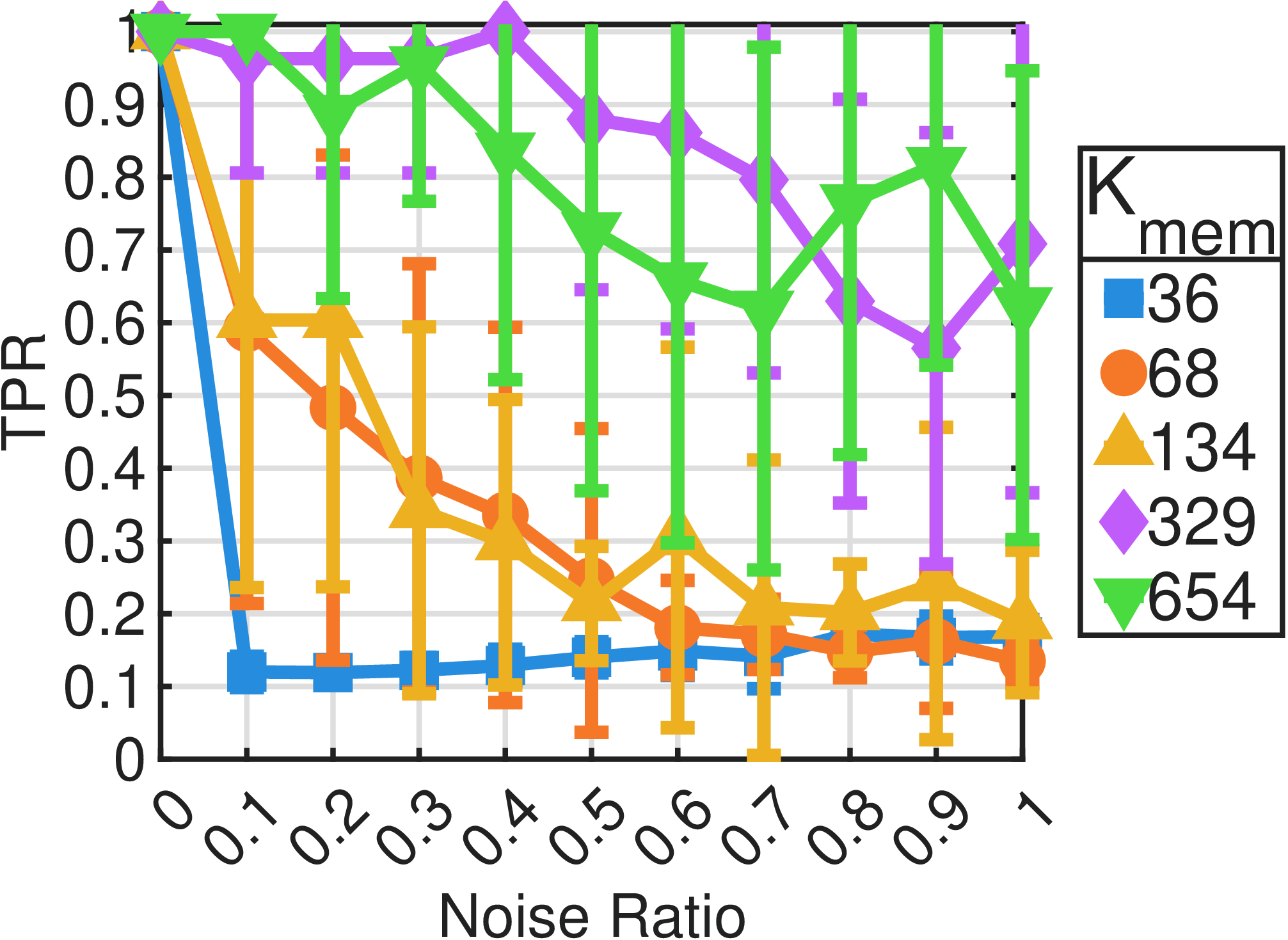}
        \caption{Online: TPR}
        \label{fig:online_tpr}
    \end{subfigure}
    \hfill
    \begin{subfigure}[b]{0.48\textwidth}
        \centering
        \includegraphics[width=\textwidth]{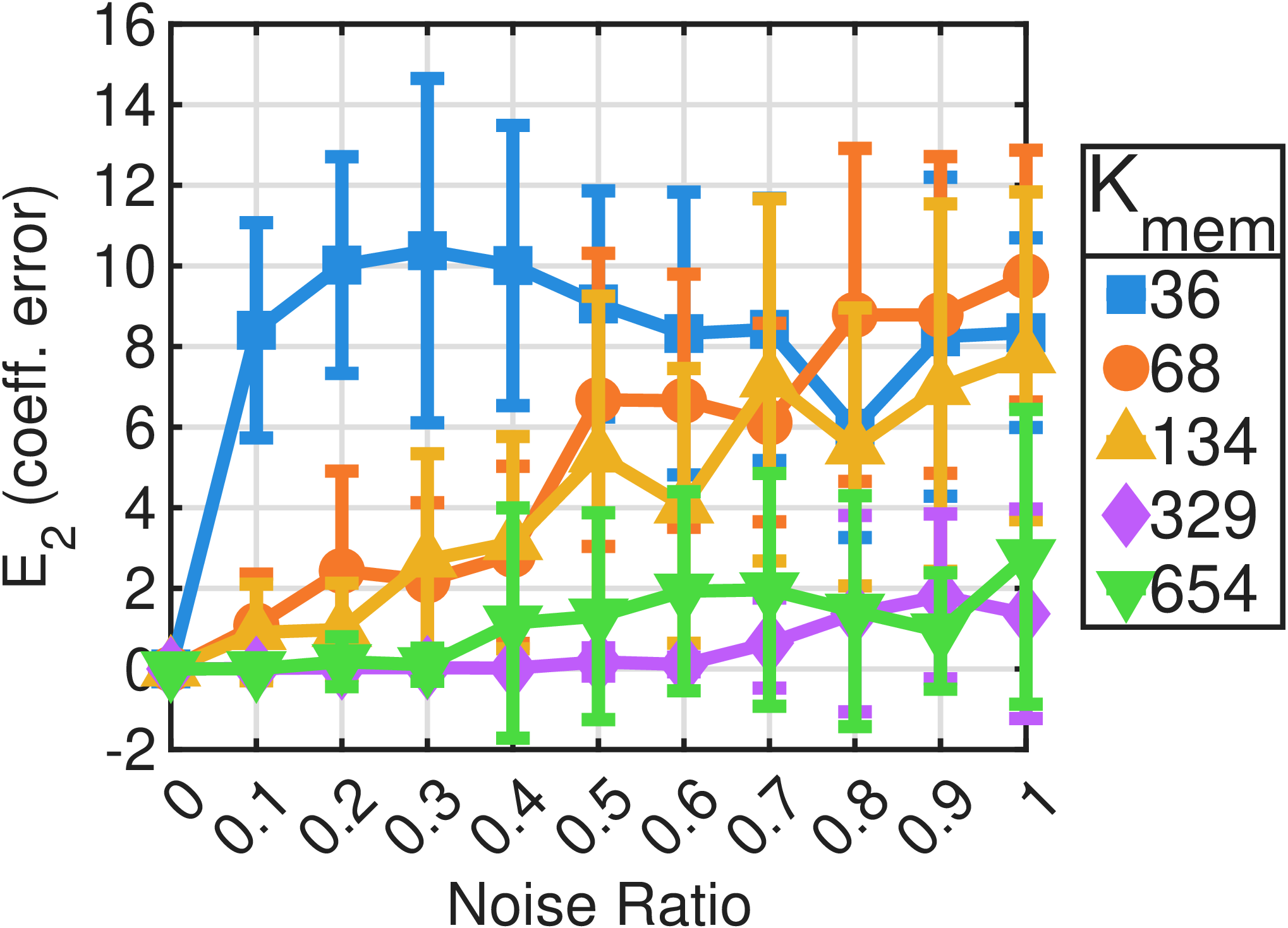}
        \caption{Online: $E_2$}
        \label{fig:online_e2}
    \end{subfigure}

    \caption{Identification performance for the Euler--Bernoulli beam equation. The top, middle, and bottom rows show Offline, Streaming, and Online results. Left column: true positivity ratio $\mathrm{TPR}(\widehat{\w})$ (equation~\eqref{eq:TPR}). Right column: overall relative coefficient error $E_2(\widehat{\w})$ (equation~\eqref{eq:E2}). Curves correspond to different $k$ (Streaming) or $\Kmem$ (Online). Points show means over 18 realizations with error bars of $\pm1$ standard deviation.}
    \label{fig:TPR_E2_EB}
\end{figure}

The methods differ more at smaller budgets, as shown in Figure~\ref{fig:TPR_E2_EB}. Streaming maintains a mean $\mathrm{TPR}\ge0.9$ at every tested $k$, including $k=5$. This smallest sketch uses $3.6\%$ of the Offline memory. The true term $u_{xxxx}$ is retained in every tested Streaming realization. The small drops in mean TPR arise from additional false terms. Online also usually retains $u_{xxxx}$, but selects false terms much more often. For the memory-matched Online windows with $\Kmem\le134$, the mean TPR collapses to $\le0.3$ at $\mathrm{NR}=0.5$. These Online windows have memory requirements matched to Streaming with $k\le20$. At $\mathrm{NR}=0.9$, Online with $\Kmem=329$ has a mean TPR of $0.56$ and a mean $E_2$ of $1.80$, about 45 times the mean $E_2$ of $0.040$ for Streaming with $k=50$ at the same memory budget.

\begin{table}[pos=!htbp]
\centering
\caption{Relative errors for the nonzero true coefficients (equation~\eqref{eq:error_rate}) for the Euler--Bernoulli beam equation at the representative setting. Streaming and Online use matched memory. Values are percentages.}
\label{tab:eb_recovery_error_rates}
\resizebox{\textwidth}{!}{
\begin{tabular}{clccccccccccc}
\toprule
 & & \multicolumn{11}{c}{\textbf{Noise Ratio}} \\ \cmidrule(lr){3-13}
\textbf{Term} & \textbf{Method} & \textbf{0.0} & \textbf{0.1} & \textbf{0.2} & \textbf{0.3} & \textbf{0.4} & \textbf{0.5} & \textbf{0.6} & \textbf{0.7} & \textbf{0.8} & \textbf{0.9} & \textbf{1.0} \\ \midrule
\multirow{3}{*}{$-10.0u_{xxxx}$} 
& Offline & 0.0 & 0.0 & 0.5 & 0.2 & 1.0 & 0.2 & 1.4 & 1.8 & 3.3 & 3.9 & 5.7 \\
& Streaming ($k=100$) & 0.0 & 0.0 & 0.5 & 0.2 & 1.0 & 0.3 & 1.5 & 1.8 & 3.4 & 3.9 & 5.6 \\
& Online ($\Kmem=654$) & 0.0 & 0.0 & 0.0 & 0.7 & 1.1 & 1.2 & 1.1 & 1.9 & 1.9 & 4.7 & 3.7 \\ \bottomrule
\end{tabular}
}
\end{table}

\subsubsection{Kuramoto-Sivashinsky Equation}
\begin{figure}[pos=!htbp]
    \centering
    \includegraphics[width=0.4\textwidth]{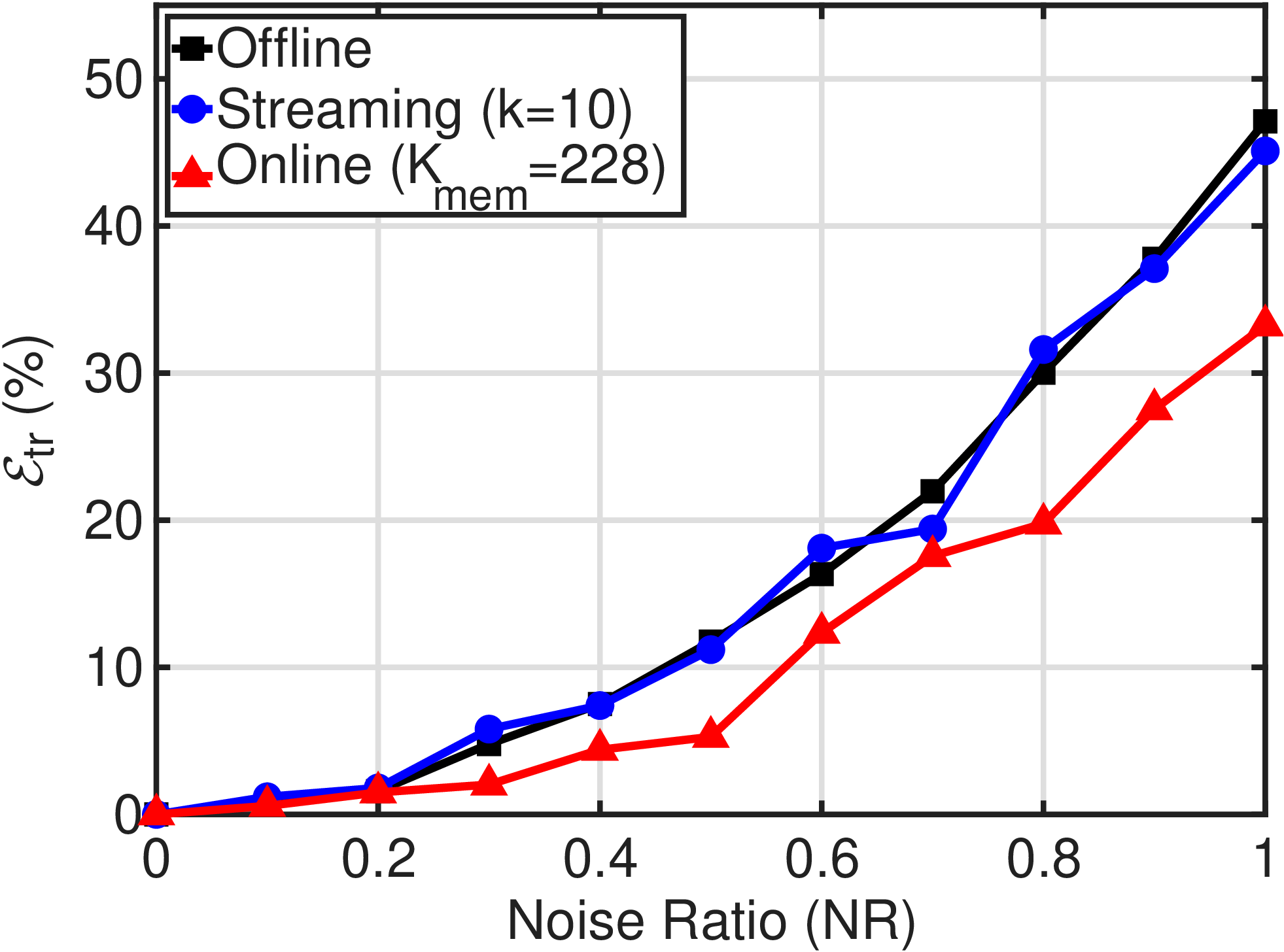}
    \caption{Coefficient error $\etrue(\widehat{\w})$ (equation~\eqref{eq:etp}) for the Kuramoto--Sivashinsky equation. Streaming and Online are at their representative memory-matched configurations.}
    \label{fig:l2_norm_ks}
\end{figure}

\begin{figure}[pos=!htbp]
    \centering

    \begin{subfigure}[b]{0.48\textwidth}
        \centering
        \includegraphics[width=\textwidth]{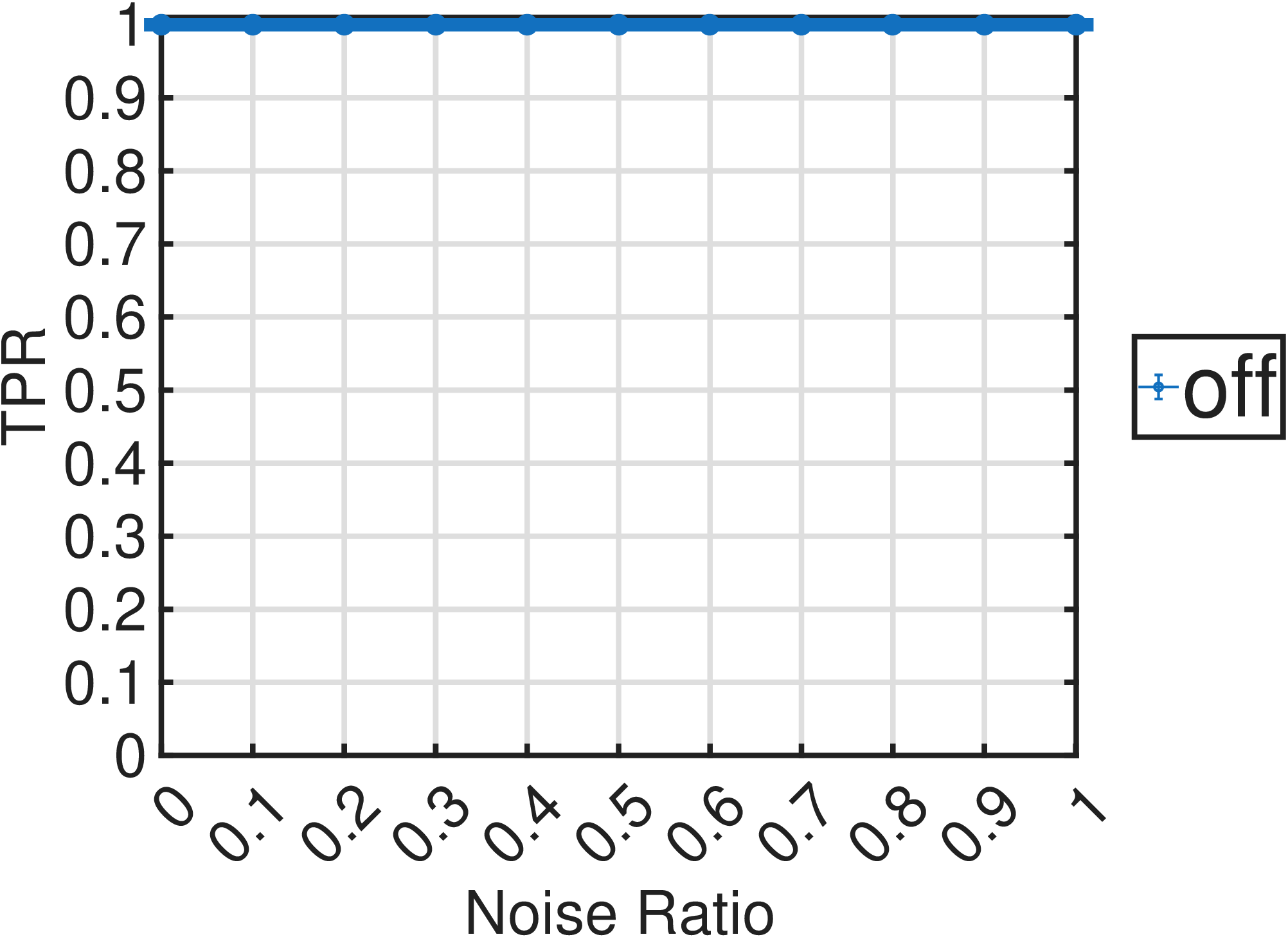}
        \caption{Offline: TPR}
        \label{fig:ks_offline_tpr}
    \end{subfigure}
    \hfill
    \begin{subfigure}[b]{0.48\textwidth}
        \centering
        \includegraphics[width=\textwidth]{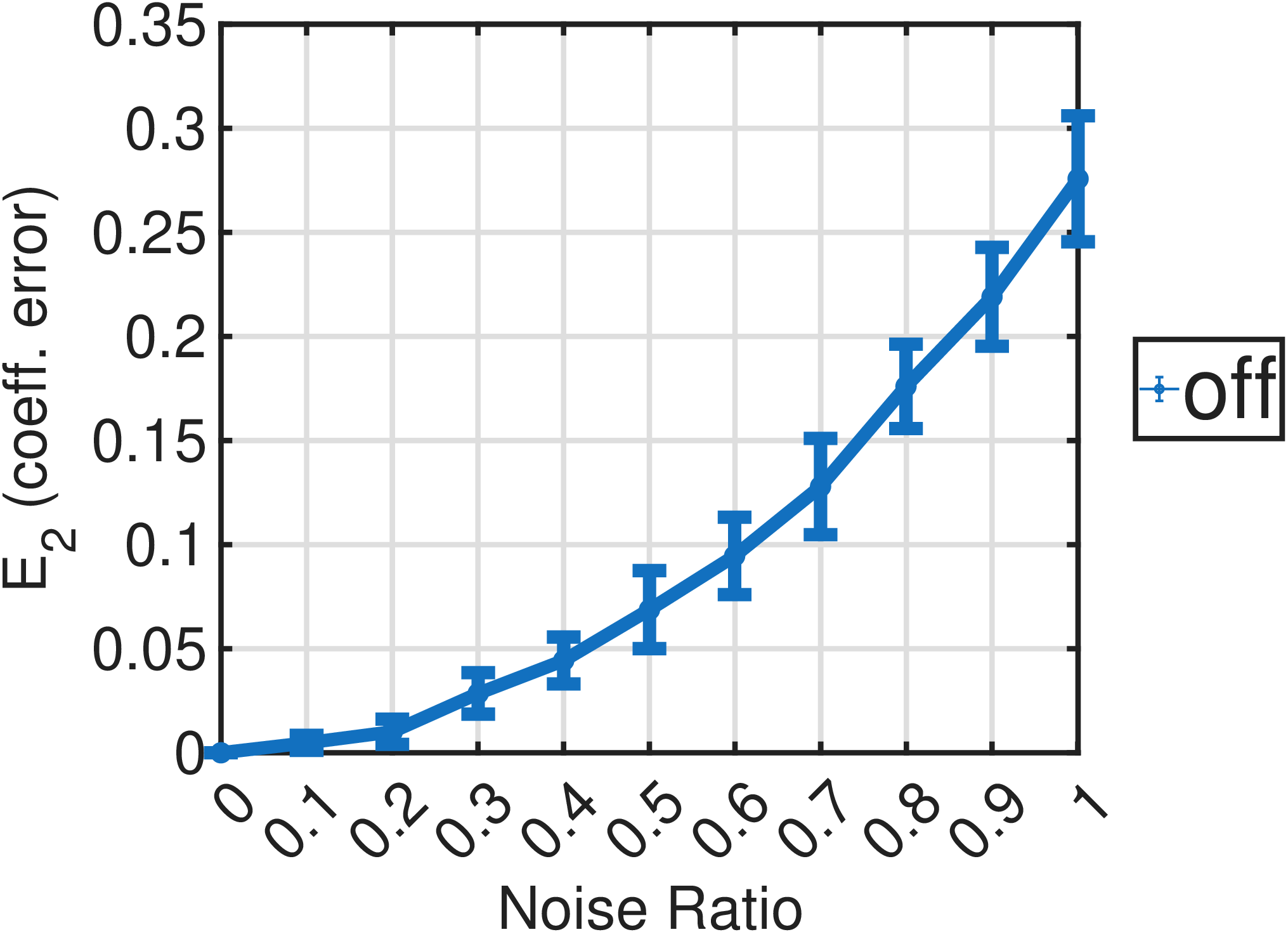}
        \caption{Offline: $E_2$}
        \label{fig:ks_offline_e2}
    \end{subfigure}

    \vspace{0.4cm}

    \begin{subfigure}[b]{0.48\textwidth}
        \centering
        \includegraphics[width=\textwidth]{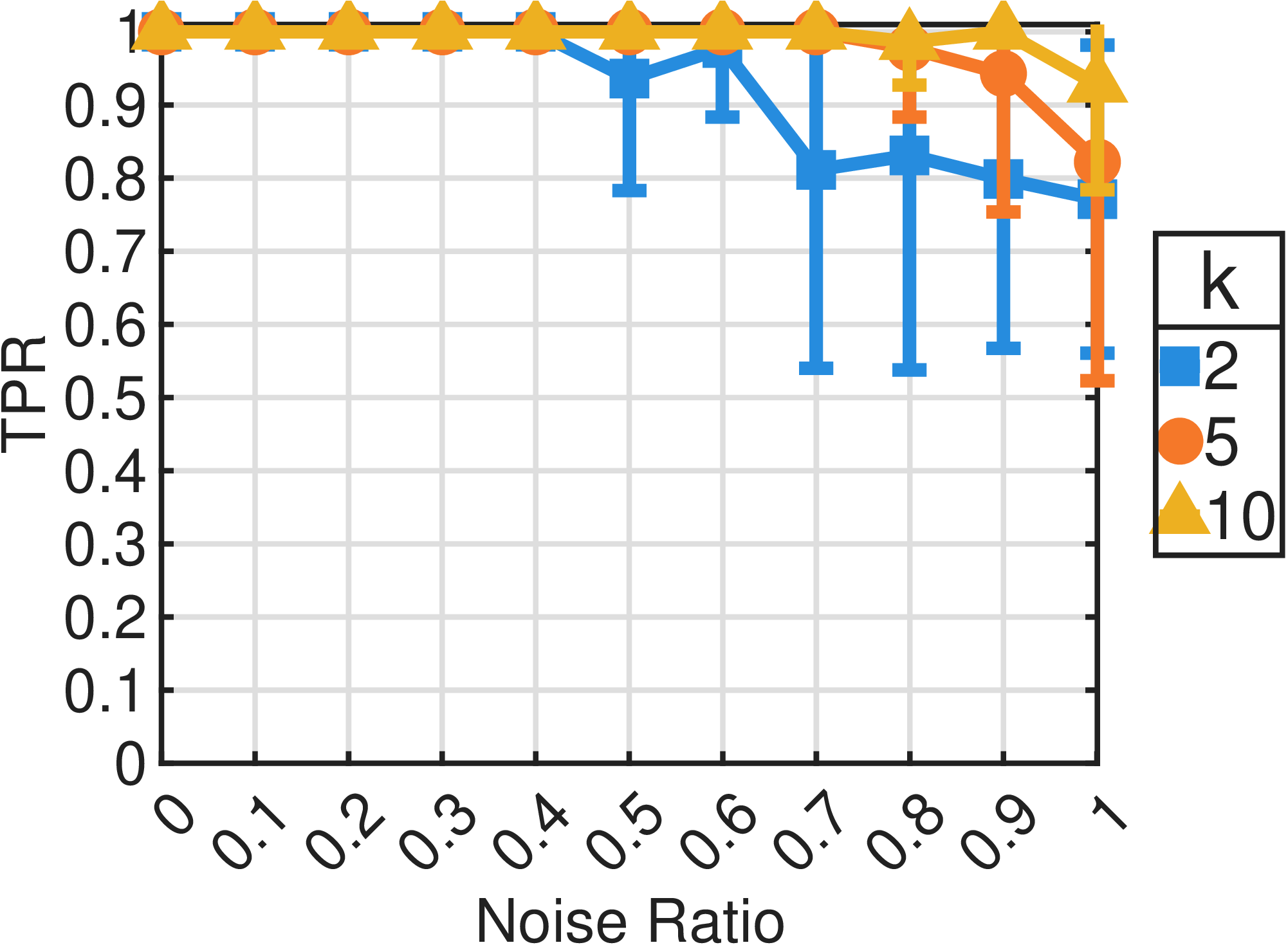}
        \caption{Streaming: TPR}
        \label{fig:ks_streaming_tpr}
    \end{subfigure}
    \hfill
    \begin{subfigure}[b]{0.48\textwidth}
        \centering
        \includegraphics[width=\textwidth]{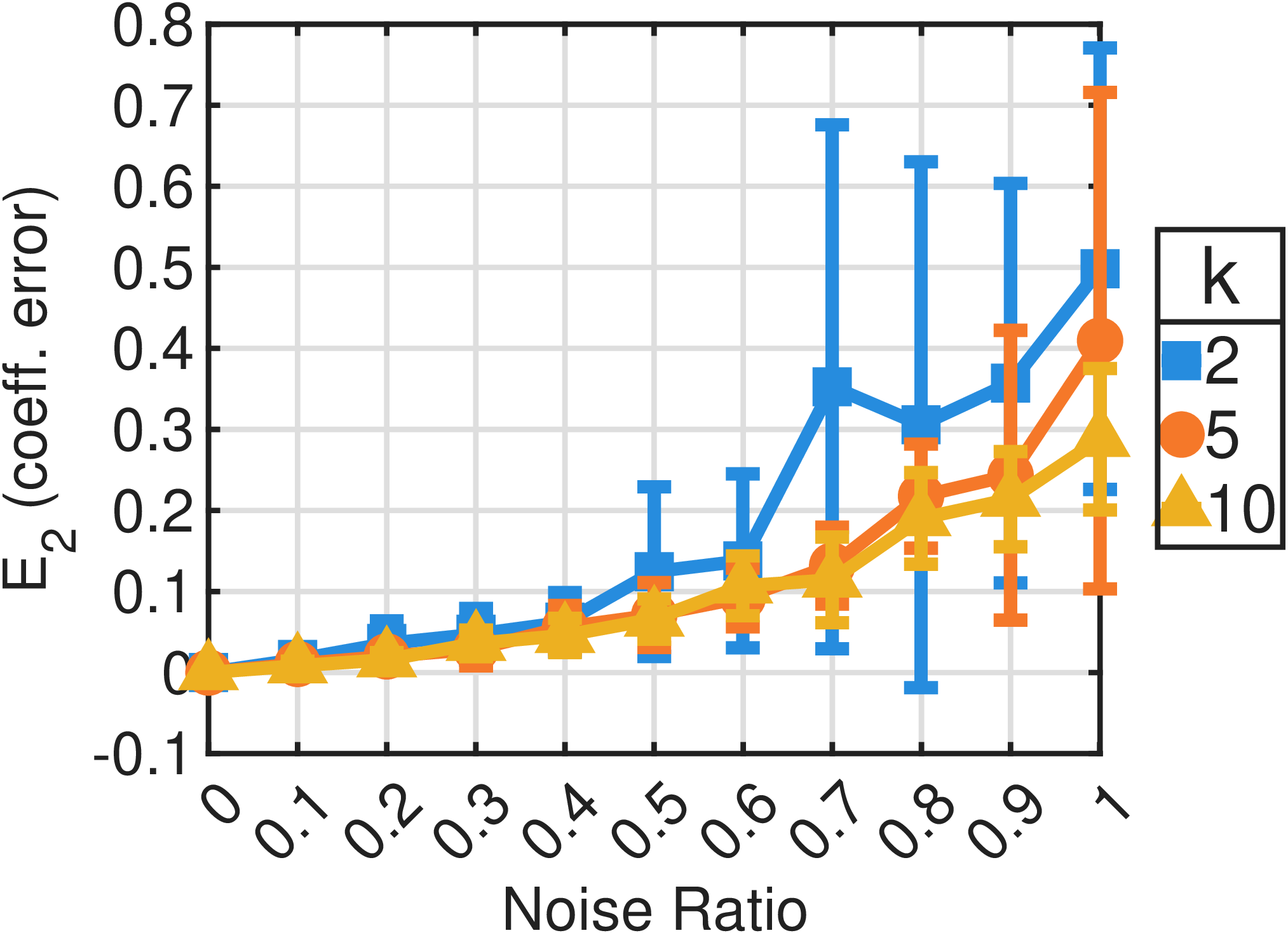}
        \caption{Streaming: $E_2$}
        \label{fig:ks_streaming_e2}
    \end{subfigure}

    \vspace{0.4cm}

    \begin{subfigure}[b]{0.48\textwidth}
        \centering
        \includegraphics[width=\textwidth]{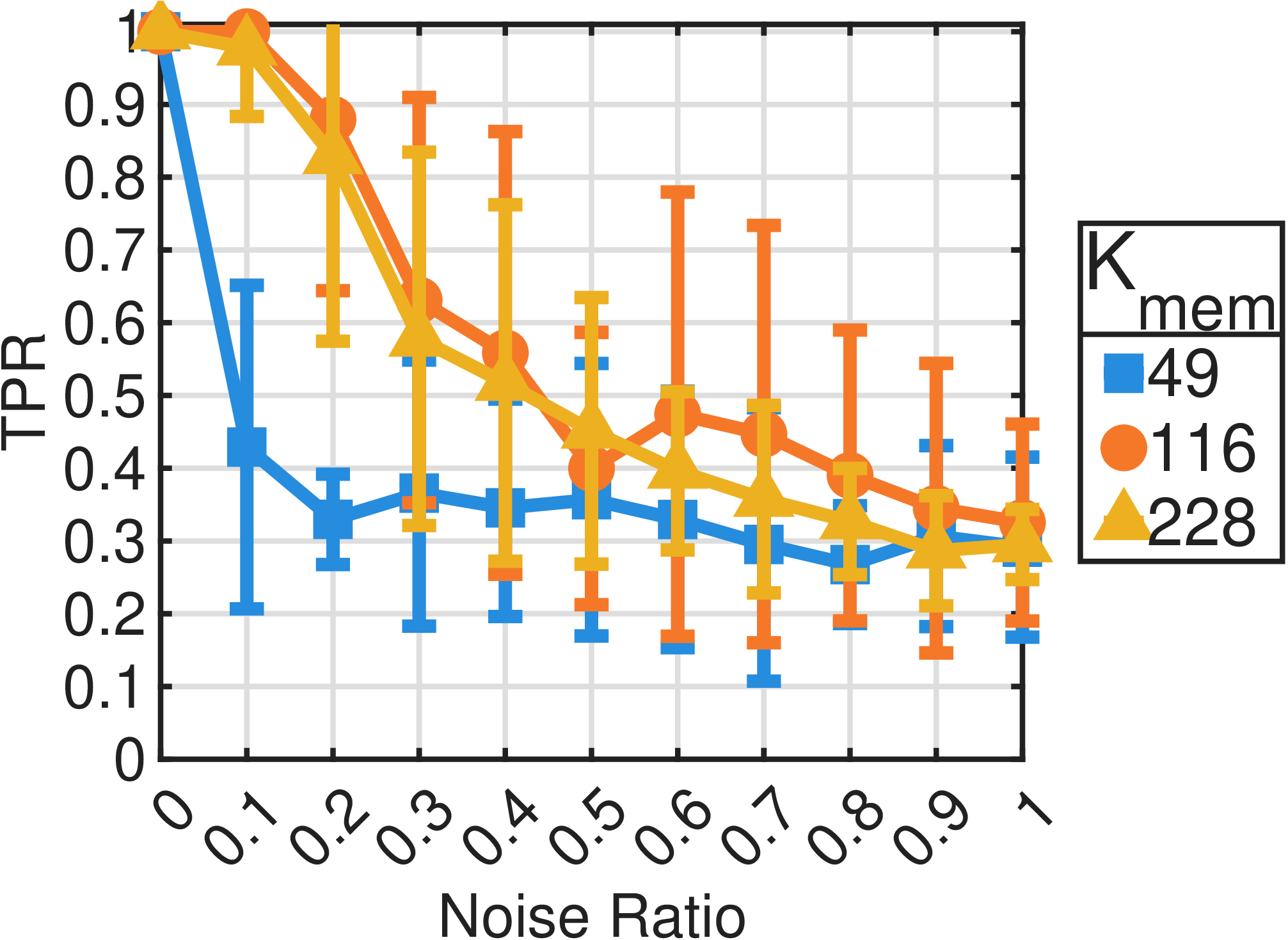}
        \caption{Online: TPR}
        \label{fig:ks_online_tpr}
    \end{subfigure}
    \hfill
    \begin{subfigure}[b]{0.48\textwidth}
        \centering
        \includegraphics[width=\textwidth]{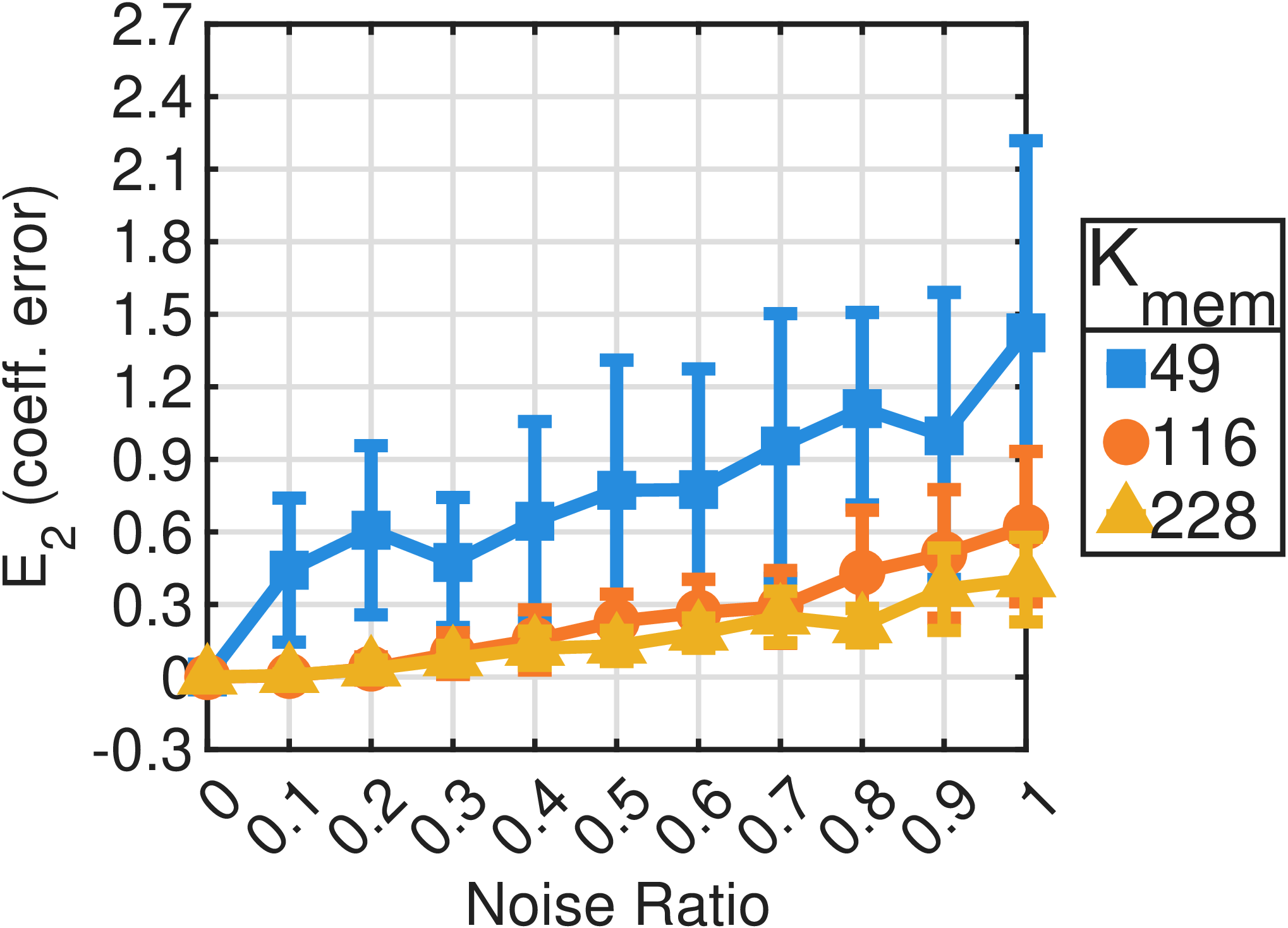}
        \caption{Online: $E_2$}
        \label{fig:ks_online_e2}
    \end{subfigure}

    \caption{Identification performance for the Kuramoto--Sivashinsky equation. The top, middle, and bottom rows show Offline, Streaming, and Online results. Left column: true positivity ratio $\mathrm{TPR}(\widehat{\w})$ (equation~\eqref{eq:TPR}). Right column: overall relative coefficient error $E_2(\widehat{\w})$ (equation~\eqref{eq:E2}). Curves correspond to different $k$ (Streaming) or $\Kmem$ (Online). Points show means over 18 realizations with error bars of $\pm1$ standard deviation.}
    \label{fig:TPR_E2_KS}
\end{figure}

As shown in Table~\ref{tab:memory_summary}, the representative memory-matched pair is Streaming with $k=10$ and Online with $\Kmem=228$. Both require about $76\%$ of the Offline memory. In Table~\ref{tab:ks_recovery_error_rates}, the relative errors for each true coefficient differ by at most $3.1$ percentage points between Offline and Streaming at any fixed noise level. At $\mathrm{NR}=1.0$, these errors reach $23.0$--$28.3\%$. Offline retains the correct set of terms at every noise level, as shown by a mean TPR of $1$ in Figure~\ref{fig:TPR_E2_KS}. Its high-noise error, therefore, comes from inaccurate coefficient values. The Offline and Streaming $\etrue$ curves nearly coincide in Figure~\ref{fig:l2_norm_ks}.

Figure~\ref{fig:TPR_E2_KS} shows generally higher mean TPR as $k$ increases for Streaming. Streaming preserves a mean TPR of at least $0.7$ even at $k=2$. Among the Online windows, $\Kmem=116$ generally gives the highest mean TPR, which drops to about $0.33$ at $\mathrm{NR}=1.0$. This window admits the selected offline temporal support $m_t^*=22$, since $\lfloor(116-2)/2\rfloor=57\ge22$. The temporal-support cap alone, therefore, does not explain the lower mean TPR.

At every nonzero noise ratio in Figure~\ref{fig:l2_norm_ks}, Online with $\Kmem=228$ yields a lower $\etrue$ than both Offline and Streaming. The largest difference in Table~\ref{tab:ks_recovery_error_rates} occurs for $u_{xxxx}$ at $\mathrm{NR}=1.0$. The relative error in its mean coefficient is $12.4\%$ for Online, $28.3\%$ for Offline, and $27.7\%$ for Streaming. Online fixes $s_t=1$ and uses the spatial-query subsampling strategy of~\cite{messenger2022online}, which gives $s_x=8$ for our target of $5{,}000$ regression rows. From the first 228 snapshots, Online assembles a regression system with $4{,}968$ rows and estimates all 18 coefficients by OLS. For each of the remaining 73 snapshots, Online takes one gradient step followed by hard thresholding, as described in Section~\ref{sec:tb_online}. The initial and final values of $\etrue$ for Online differ by less than $0.7$ percentage points at every tested noise ratio.

\begin{figure}[pos=!htbp]
    \centering
    \begin{subfigure}[b]{0.48\textwidth}
        \centering
        \includegraphics[width=\linewidth]{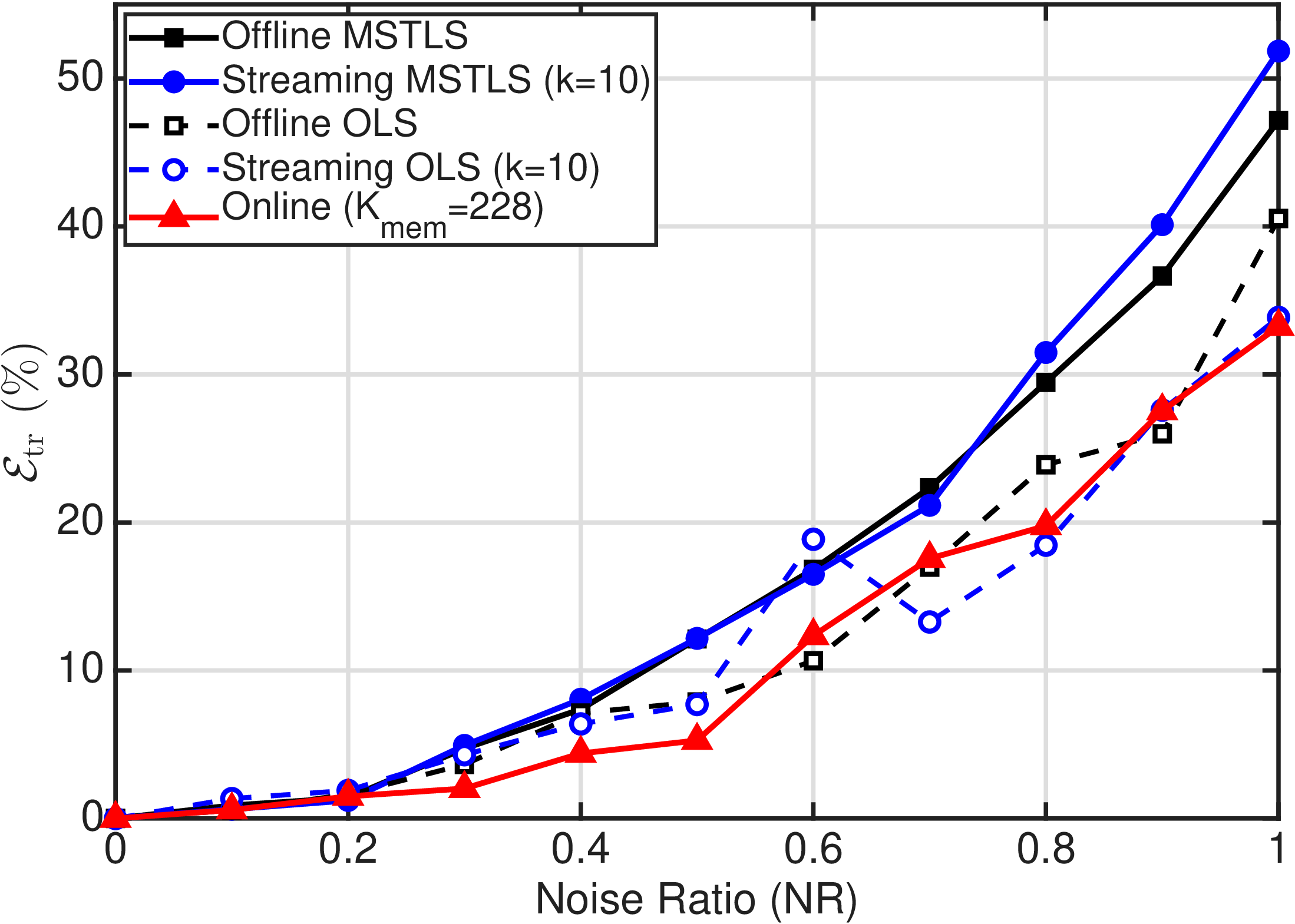}
        \caption{True-term error $\etrue$ (\%)}
        \label{fig:ks_ols_mstls_etr}
    \end{subfigure}
    \hfill
    \begin{subfigure}[b]{0.48\textwidth}
        \centering
        \includegraphics[width=\linewidth]{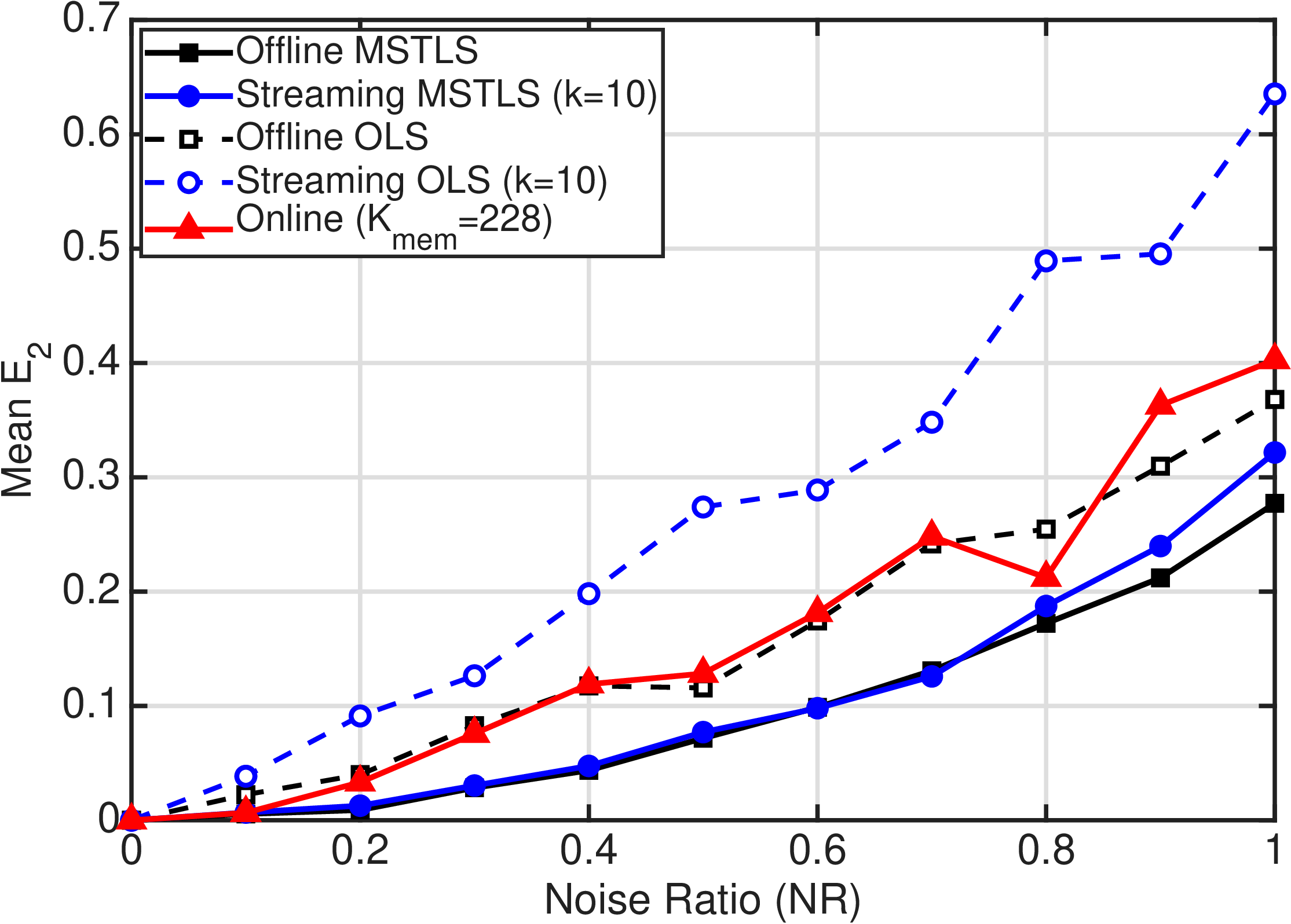}
        \caption{Mean full-vector error $E_2$}
        \label{fig:ks_ols_mstls_e2}
    \end{subfigure}
    \caption{Coefficient recovery for the Kuramoto--Sivashinsky equation with $(s_x,s_t)=(8,1)$. Offline and Streaming ($k=10$) use all 301 snapshots. Online ($\Kmem=228$) reports the final estimate. Panel (a) shows $100\,\etrue$ evaluated at the mean coefficient vector over 18 realizations. Panel (b) shows the mean of the 18 individual $E_2$ values.}
    \label{fig:ks_ols_mstls}
\end{figure}

One factor that may contribute to the difference in $\etrue$ is the choice of query strides $(s_x,s_t)$. Offline and Streaming use $(5,6)$ in Figure~\ref{fig:l2_norm_ks}, whereas Online uses $(8,1)$. To compare the three methods at the same query strides, we repeated the Offline and Streaming fits on all 301 snapshots, changing only $(s_x,s_t)$ to $(8,1)$. We also compare the initial full-library OLS fit with the final MSTLS fit for both methods. As shown in Figure~\ref{fig:ks_ols_mstls}(a), OLS yields a lower $\etrue$ than MSTLS at nine of the ten nonzero noise ratios for Offline and seven for Streaming. At $\mathrm{NR}=1.0$, the Streaming OLS error is $33.86\%$, close to the final Online error of $33.24\%$.

The comparison changes when we include all 18 coefficients in $E_2$, as shown in Figure~\ref{fig:ks_ols_mstls}(b). At $\mathrm{NR}=1.0$, the initial Offline and Streaming OLS fits assign nonzero coefficients to all 15 false terms. Online retains an average of $7.44$ false terms after its final update. With MSTLS, Offline retains no false terms, and Streaming retains an average of $0.28$. The mean $E_2$ decreases from $0.368$ to $0.277$ for Offline and from $0.635$ to $0.322$ for Streaming. Both MSTLS values are below the Online value of $0.403$. At this noise level, the MSTLS fits for both methods retain fewer false terms and yield a lower mean $E_2$ than the corresponding OLS fits, even though $\etrue$ increases.

\begin{table}[pos=!htbp]
\centering
\caption{Relative errors for the nonzero true coefficients (equation~\eqref{eq:error_rate}) for the Kuramoto-Sivashinsky equation at the representative setting. Streaming and Online use matched memory. Values are percentages.}
\label{tab:ks_recovery_error_rates}
\resizebox{\textwidth}{!}{
\begin{tabular}{clccccccccccc}
\toprule
 & & \multicolumn{11}{c}{\textbf{Noise Ratio}} \\ \cmidrule(lr){3-13}
\textbf{Term} & \textbf{Method} & \textbf{0.0} & \textbf{0.1} & \textbf{0.2} & \textbf{0.3} & \textbf{0.4} & \textbf{0.5} & \textbf{0.6} & \textbf{0.7} & \textbf{0.8} & \textbf{0.9} & \textbf{1.0} \\ \midrule
\multirow{3}{*}{$-1.0u_{xx}$} 
& Offline & 0.0 & 0.4 & 0.9 & 2.8 & 4.4 & 6.8 & 9.3 & 12.7 & 17.4 & 21.5 & 27.2 \\
& Streaming ($k=10$) & 0.0 & 0.6 & 1.1 & 3.3 & 4.4 & 6.6 & 10.4 & 11.1 & 18.7 & 21.1 & 27.2 \\
& Online ($\Kmem=228$) & 0.0 & 0.4 & 0.9 & 1.0 & 2.8 & 2.6 & 7.9 & 12.4 & 14.6 & 20.8 & 23.3 \\ \midrule
\multirow{3}{*}{$-1.0u_{xxxx}$} 
& Offline & 0.0 & 0.5 & 1.0 & 3.0 & 4.5 & 7.0 & 9.6 & 13.0 & 18.0 & 22.4 & 28.3 \\
& Streaming ($k=10$) & 0.0 & 0.8 & 1.1 & 4.0 & 4.7 & 6.6 & 10.9 & 11.4 & 19.1 & 21.4 & 27.7 \\
& Online ($\Kmem=228$) & 0.0 & 0.4 & 0.9 & 0.1 & 1.4 & 1.3 & 6.0 & 8.0 & 5.3 & 10.0 & 12.4 \\ \midrule
\multirow{3}{*}{$-0.5(u^2)_x$} 
& Offline & 0.0 & 0.4 & 0.8 & 2.5 & 4.0 & 6.5 & 9.4 & 12.4 & 16.5 & 21.5 & 26.1 \\
& Streaming ($k=10$) & 0.0 & 0.6 & 0.9 & 2.6 & 3.7 & 6.2 & 10.0 & 11.1 & 16.8 & 21.7 & 23.0 \\
& Online ($\Kmem=228$) & 0.0 & 0.3 & 0.8 & 1.8 & 3.1 & 4.4 & 7.4 & 9.5 & 12.3 & 15.0 & 20.2 \\ \bottomrule
\end{tabular}
}
\end{table}

\subsubsection{Anisotropic Porous Medium Equation}
The larger snapshots of the 2D PM system leave room for fewer snapshots in a memory-matched Online window. Streaming with $k=100$ uses $13.4\%$ of the Offline memory. At the same budget, Online can retain only $\Kmem=17$ snapshots, as shown in Table~\ref{tab:memory_summary}. Table~\ref{tab:porous_recovery_error_rates} compares the relative errors in the mean true coefficients. The Streaming and Offline errors differ by at most $0.4$ percentage points at every tested noise ratio. Both methods have small errors. Online recovery is much less stable. The relative error in the coefficient of $(u^2)_{xy}$ exceeds $50\%$ for every $\mathrm{NR}\ge0.3$ and reaches $84.6\%$ at $\mathrm{NR}=0.4$. Errors in the other two terms range from $0.2\%$ to $34.7\%$. Table~\ref{tab:porous_recovery_coeffs_app} in Appendix~\ref{sec:appendix_coefficient_recovery} lists the mean recovered coefficients of the true terms for smaller Online windows. At $\Kmem=4$, all three true coefficients are returned as zero.

\begin{figure}[pos=!htbp]
    \centering
    \includegraphics[width=0.4\textwidth]{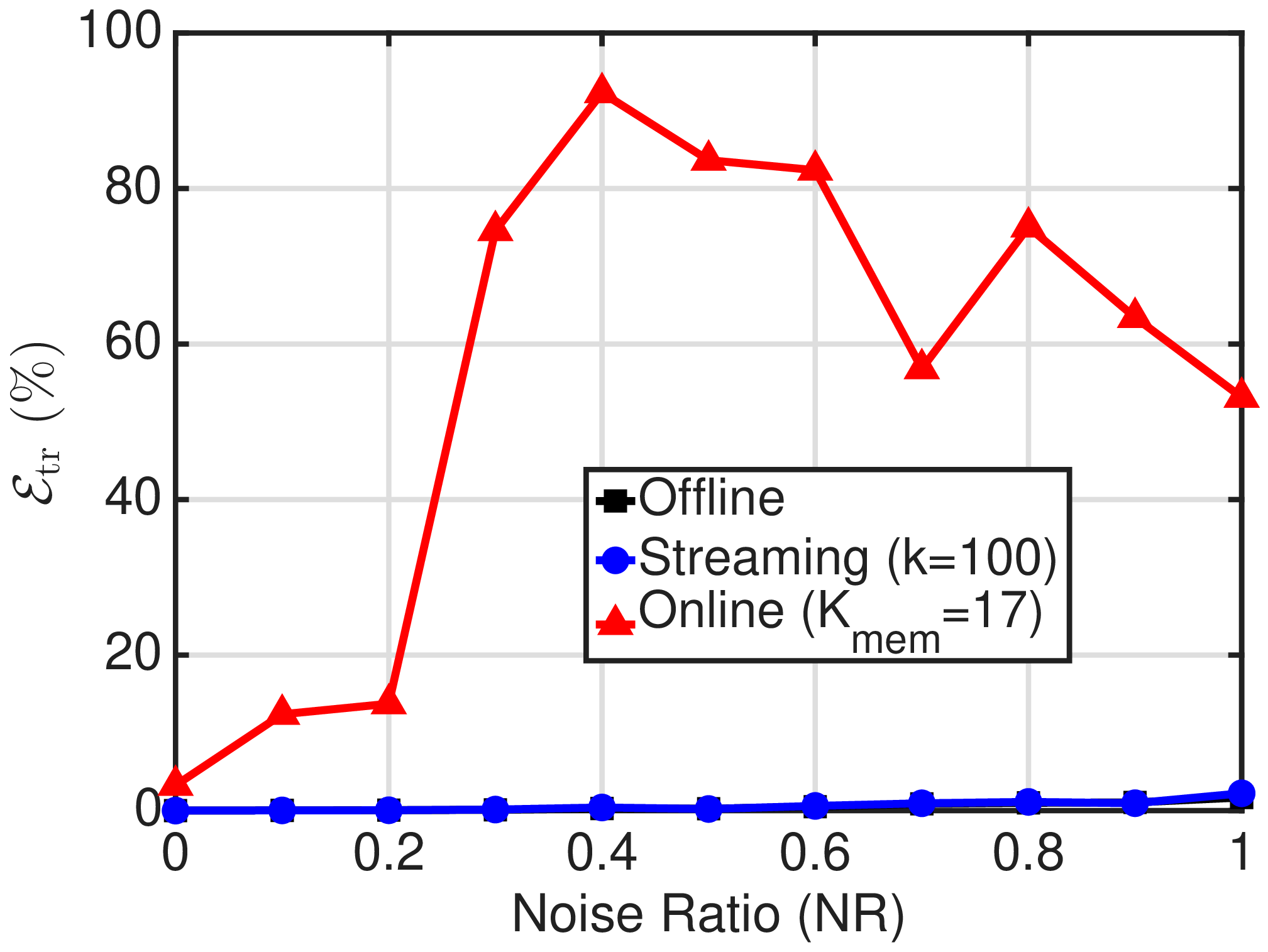}
    \caption{Coefficient error $\etrue(\widehat{\w})$ (equation~\eqref{eq:etp}) for the anisotropic porous medium equation. Streaming and Online are at their representative memory-matched configurations.}
    \label{fig:l2_norm_porous}
\end{figure}

\begin{figure}[pos=!htbp]
    \centering

    \begin{subfigure}[b]{0.48\textwidth}
        \centering
        \includegraphics[width=\textwidth]{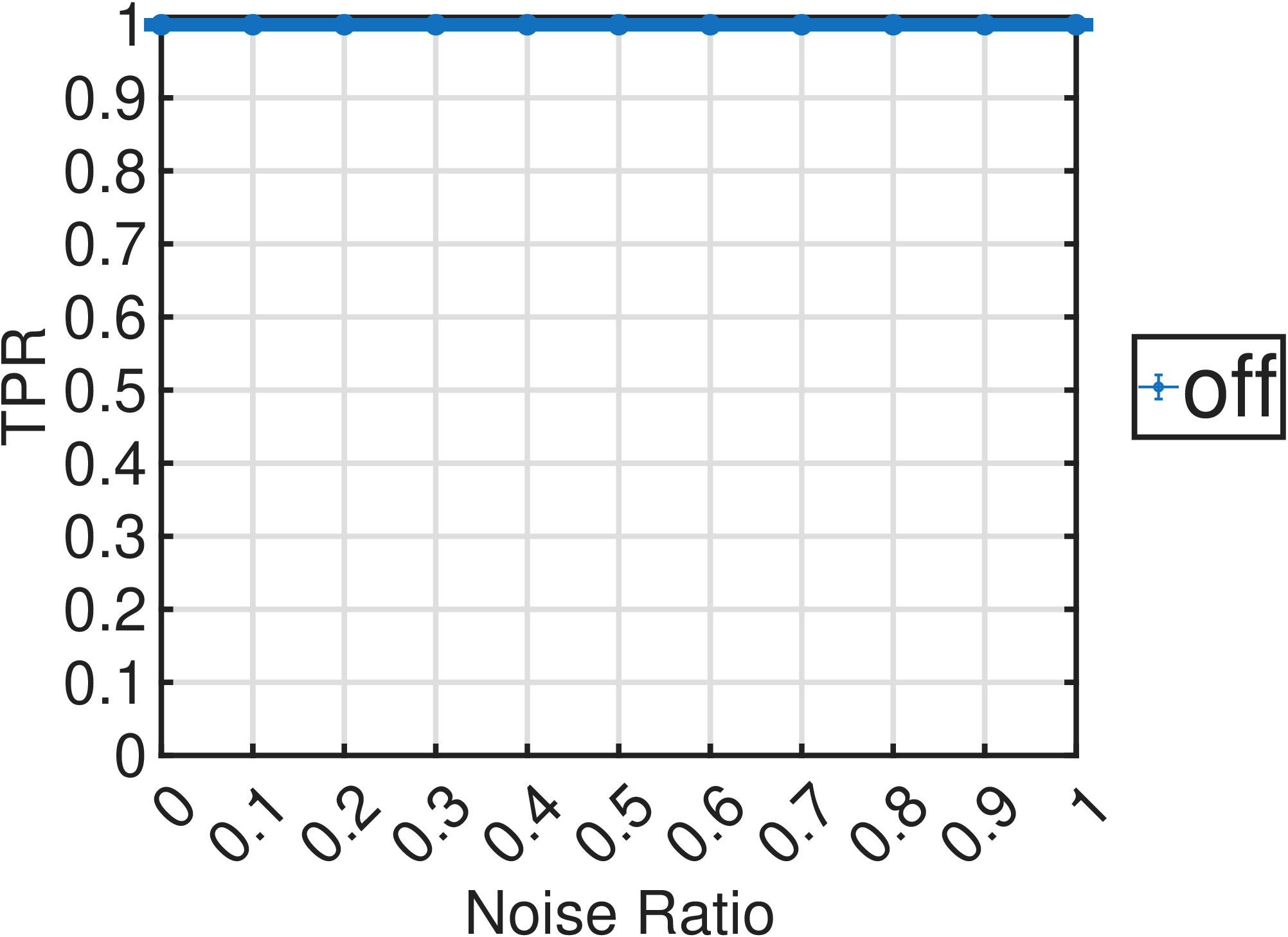}
        \caption{Offline: TPR}
        \label{fig:porous_offline_tpr}
    \end{subfigure}
    \hfill
    \begin{subfigure}[b]{0.48\textwidth}
        \centering
        \includegraphics[width=\textwidth]{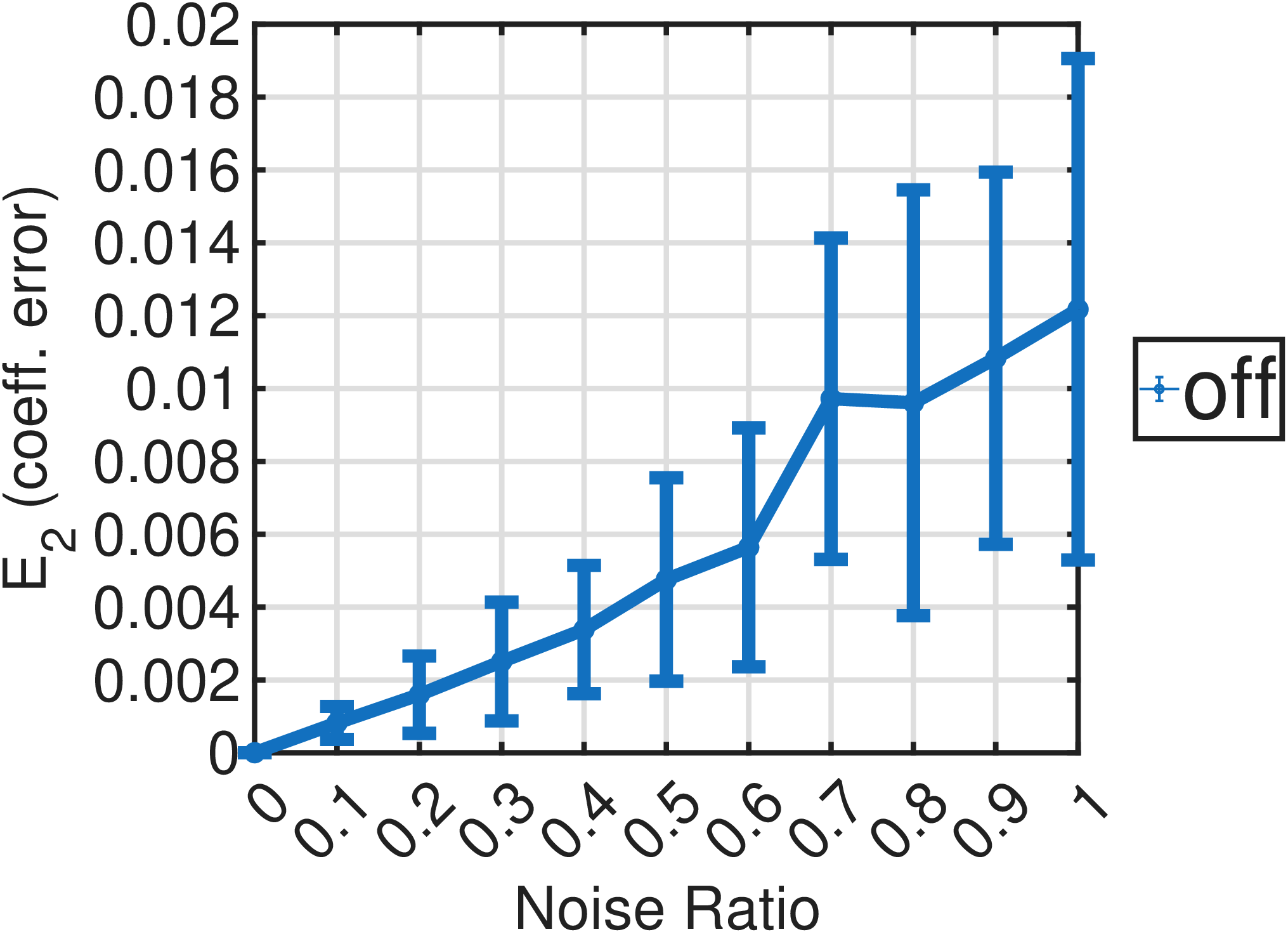}
        \caption{Offline: $E_2$}
        \label{fig:porous_offline_e2}
    \end{subfigure}

    \vspace{0.4cm}

    \begin{subfigure}[b]{0.48\textwidth}
        \centering
        \includegraphics[width=\textwidth]{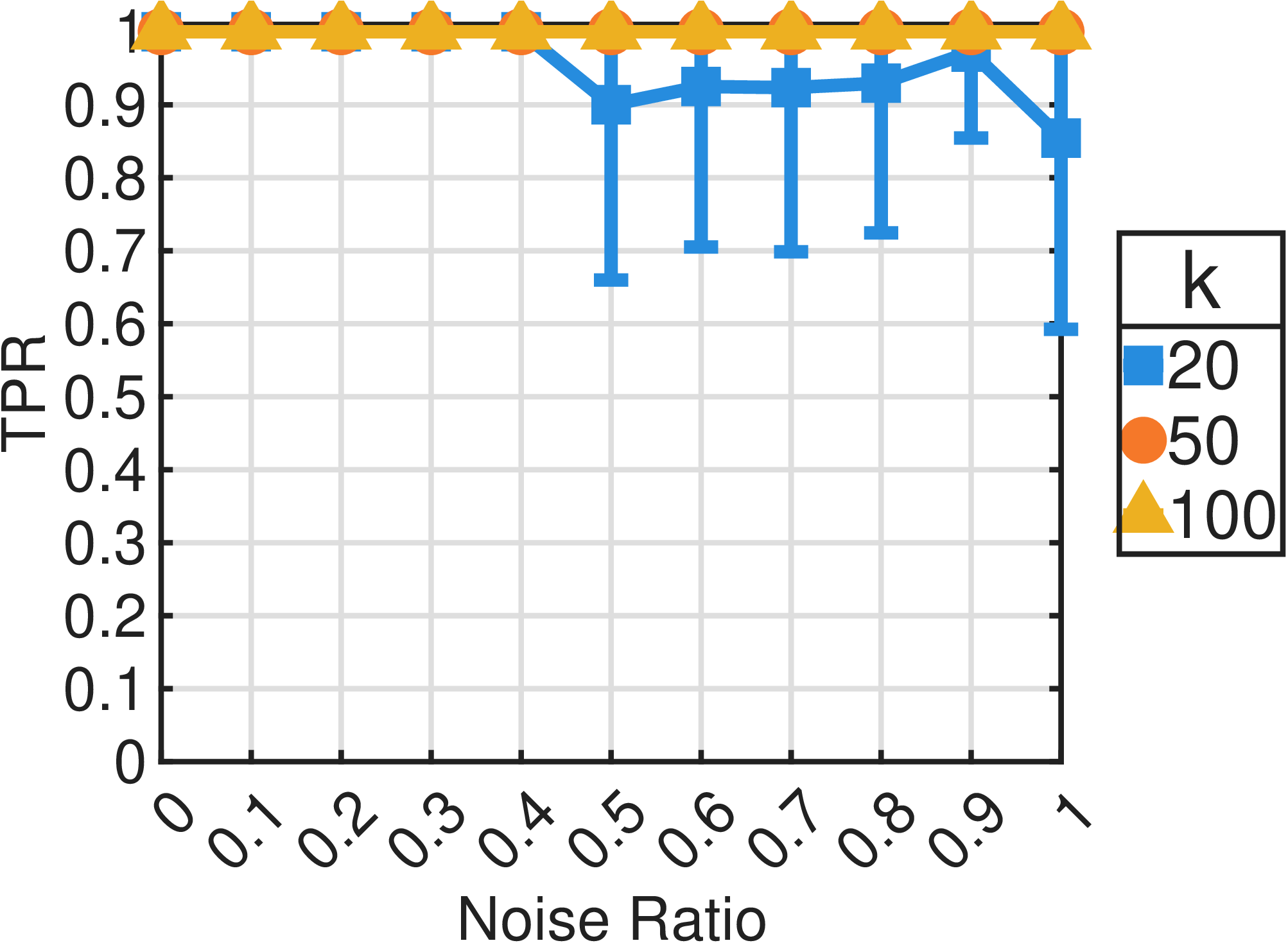}
        \caption{Streaming: TPR}
        \label{fig:porous_streaming_tpr}
    \end{subfigure}
    \hfill
    \begin{subfigure}[b]{0.48\textwidth}
        \centering
        \includegraphics[width=\textwidth]{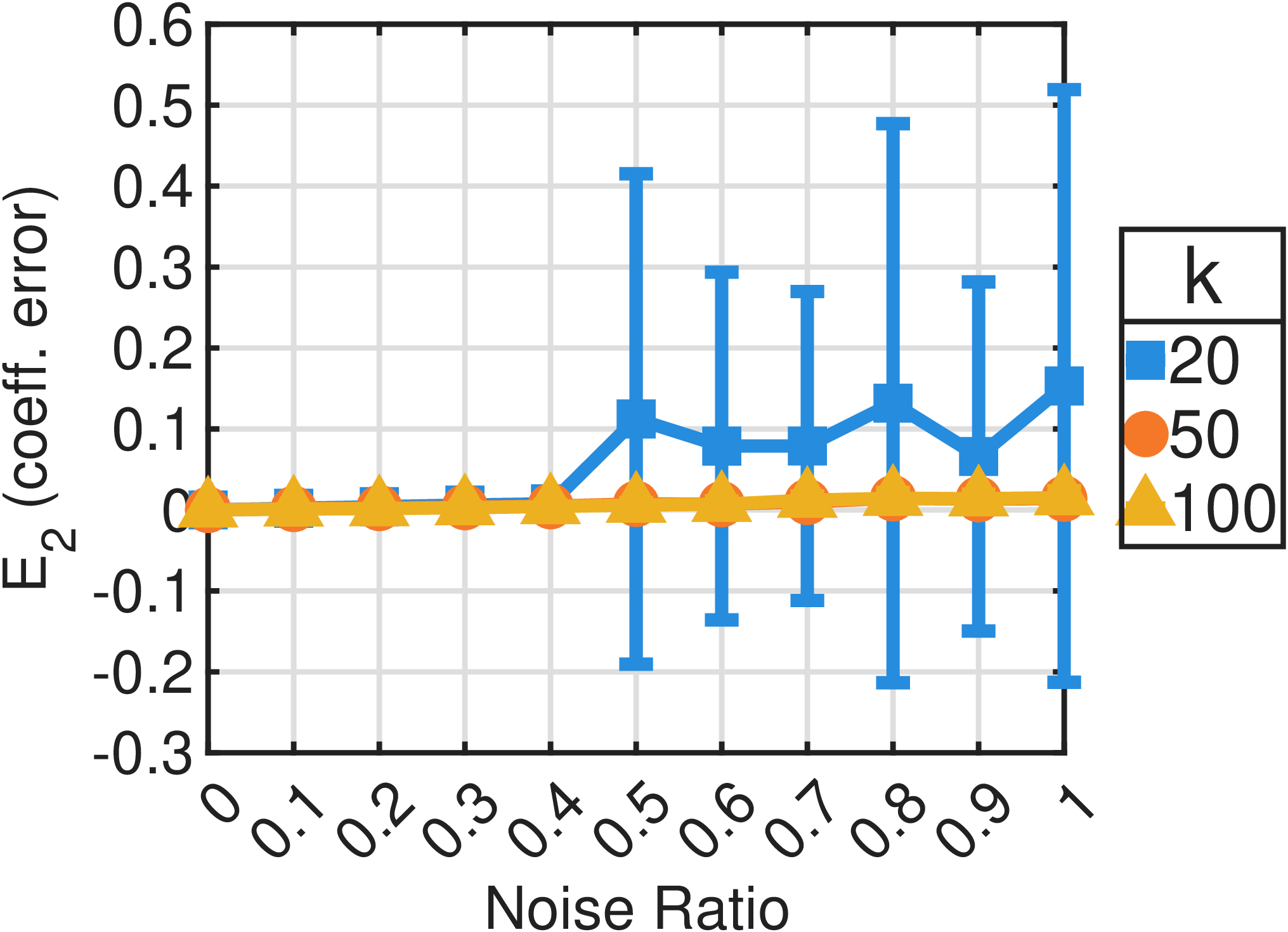}
        \caption{Streaming: $E_2$}
        \label{fig:porous_streaming_e2}
    \end{subfigure}

    \vspace{0.4cm}

    \begin{subfigure}[b]{0.48\textwidth}
        \centering
        \includegraphics[width=\textwidth]{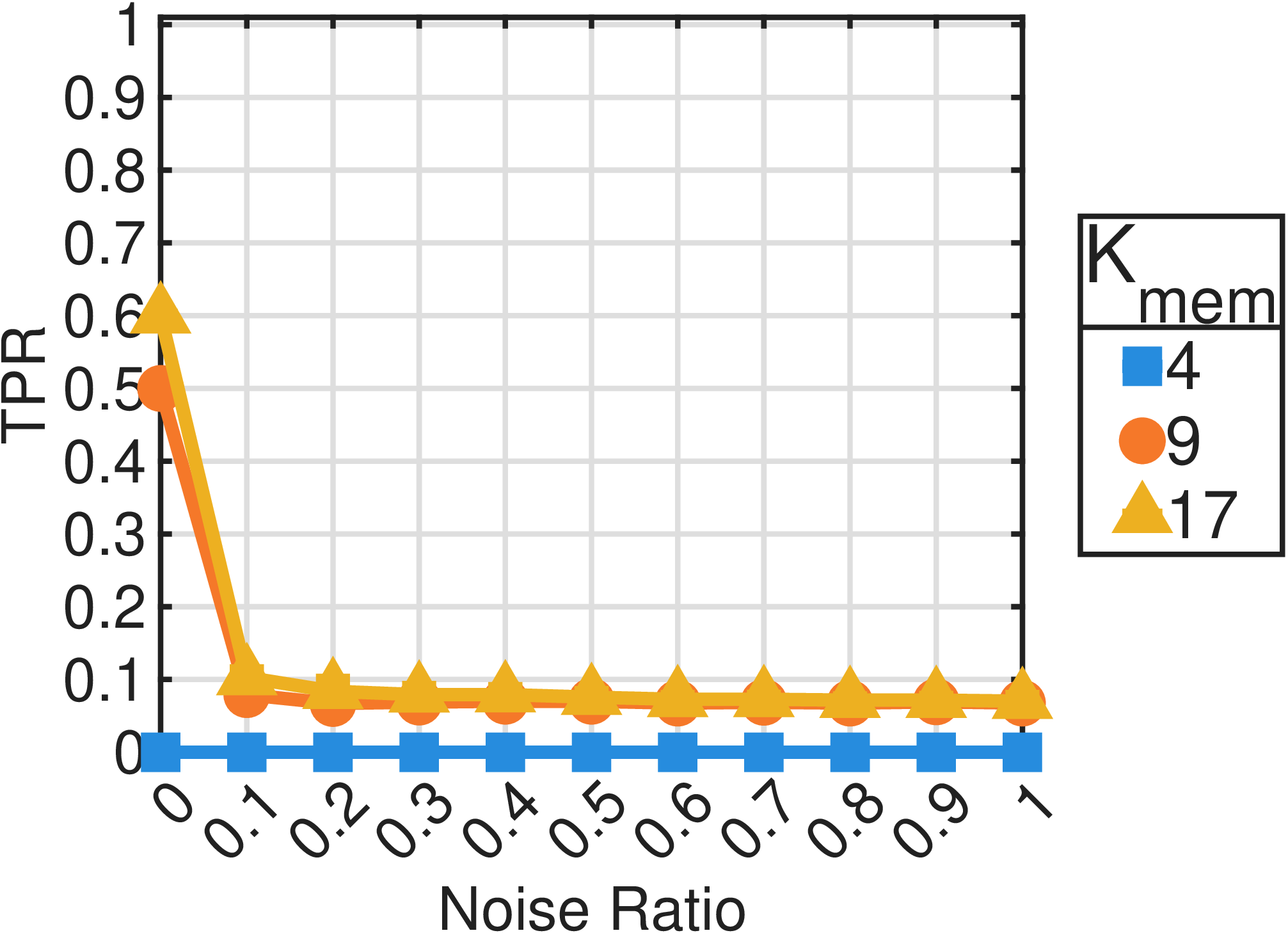}
        \caption{Online: TPR}
        \label{fig:porous_online_tpr}
    \end{subfigure}
    \hfill
    \begin{subfigure}[b]{0.48\textwidth}
        \centering
        \includegraphics[width=\textwidth]{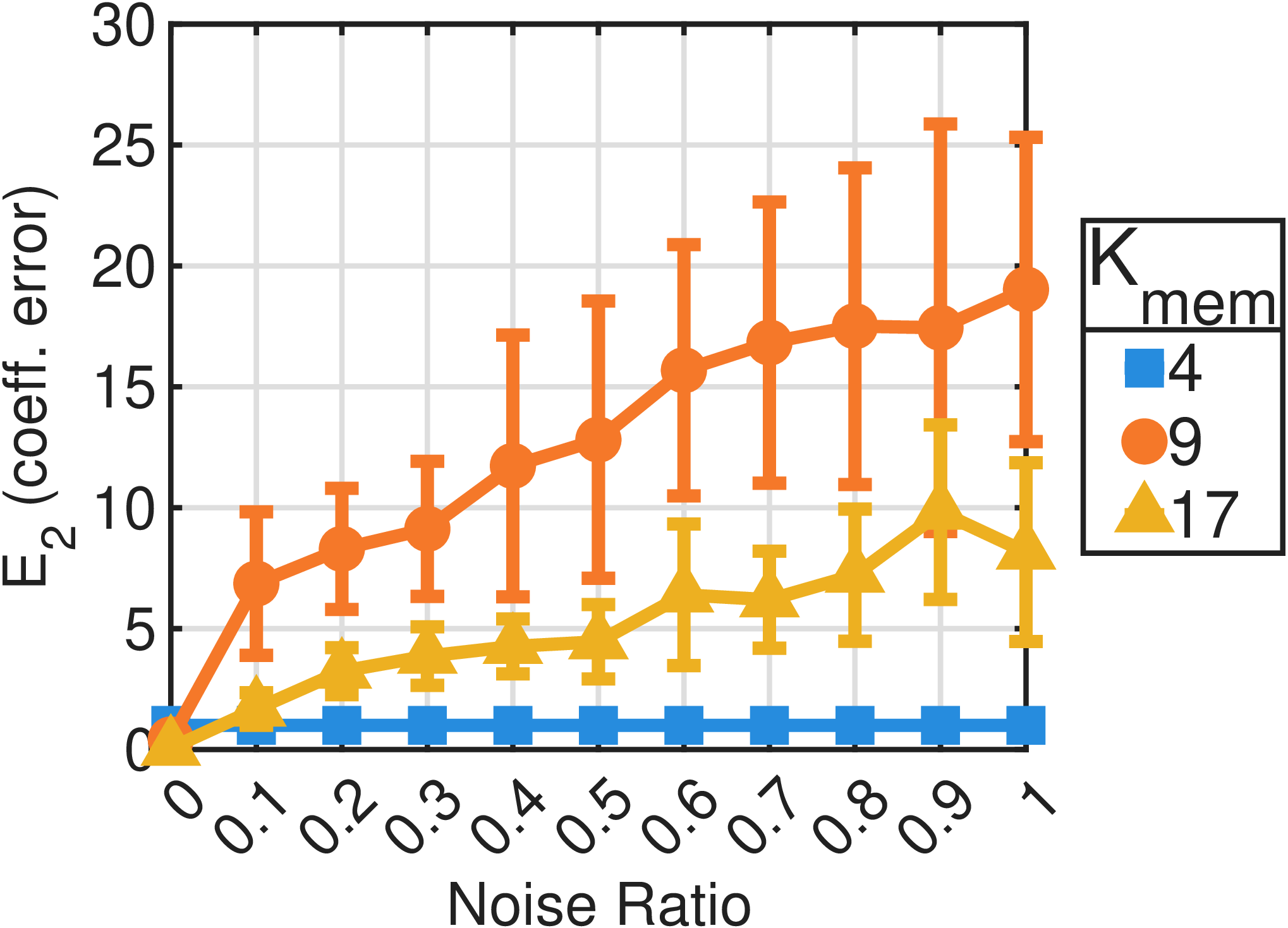}
        \caption{Online: $E_2$}
        \label{fig:porous_online_e2}
    \end{subfigure}

    \caption{Identification performance for the anisotropic porous medium equation. The top, middle, and bottom rows show Offline, Streaming, and Online results. Left column: true positivity ratio $\mathrm{TPR}(\widehat{\w})$ (equation~\eqref{eq:TPR}). Right column: overall relative coefficient error $E_2(\widehat{\w})$ (equation~\eqref{eq:E2}). Curves correspond to different $k$ (Streaming) or $\Kmem$ (Online). Points show means over 18 realizations with error bars of $\pm1$ standard deviation. Online with $\Kmem=4$ has $E_2=1$ and $\mathrm{TPR}=0$ at all tested noise levels because all coefficients are zero.}
    \label{fig:TPR_E2_Porous}
\end{figure}

Figure~\ref{fig:TPR_E2_Porous} shows the same pattern. Streaming maintains a mean TPR of at least $0.8$ at every tested $k$. For $k\ge50$, its mean TPR is $1$ and matches Offline. The mean TPR for Online falls to $0.2$ or less under even mild noise. At nonzero noise levels, Online with $\Kmem=17$ has mean $E_2$ roughly three orders of magnitude larger than the corresponding means for Streaming with $k=100$ and Offline. Figure~\ref{fig:l2_norm_porous} also shows much larger and less stable Online errors.

\begin{table}[pos=!htbp]
\centering
\caption{Relative errors for the nonzero true coefficients (equation~\eqref{eq:error_rate}) for the anisotropic porous medium equation at the representative setting. Streaming and Online use matched memory. Values are percentages.}
\label{tab:porous_recovery_error_rates}
\resizebox{\textwidth}{!}{
\begin{tabular}{clccccccccccc}
\toprule
 & & \multicolumn{11}{c}{\textbf{Noise Ratio}} \\ \cmidrule(lr){3-13}
\textbf{Term} & \textbf{Method} & \textbf{0.0} & \textbf{0.1} & \textbf{0.2} & \textbf{0.3} & \textbf{0.4} & \textbf{0.5} & \textbf{0.6} & \textbf{0.7} & \textbf{0.8} & \textbf{0.9} & \textbf{1.0} \\ \midrule
\multirow{3}{*}{$1.0(u^2)_{yy}$} 
& Offline & 0.0 & 0.0 & 0.0 & 0.1 & 0.2 & 0.1 & 0.1 & 0.5 & 0.6 & 0.6 & 0.7 \\
& Streaming ($k=100$) & 0.0 & 0.0 & 0.0 & 0.1 & 0.1 & 0.1 & 0.2 & 0.6 & 0.8 & 0.6 & 1.0 \\
& Online ($\Kmem=17$) & 2.3 & 8.6 & 8.4 & 14.0 & 12.9 & 20.3 & 0.2 & 1.9 & 4.6 & 12.8 & 3.0 \\ \midrule
\multirow{3}{*}{$-0.8(u^2)_{xy}$} 
& Offline & 0.0 & 0.0 & 0.0 & 0.0 & 0.2 & 0.2 & 0.4 & 0.6 & 0.7 & 0.8 & 1.3 \\
& Streaming ($k=100$) & 0.0 & 0.0 & 0.0 & 0.1 & 0.3 & 0.1 & 0.5 & 0.6 & 0.8 & 0.7 & 1.7 \\
& Online ($\Kmem=17$) & 1.0 & 0.2 & 10.8 & 73.1 & 84.6 & 74.7 & 82.4 & 56.6 & 73.8 & 60.5 & 50.2 \\ \midrule
\multirow{3}{*}{$0.3(u^2)_{xx}$} 
& Offline & 0.0 & 0.0 & 0.0 & 0.1 & 0.1 & 0.2 & 0.3 & 0.4 & 0.3 & 0.4 & 0.8 \\
& Streaming ($k=100$) & 0.0 & 0.0 & 0.0 & 0.0 & 0.2 & 0.1 & 0.3 & 0.4 & 0.1 & 0.2 & 1.0 \\
& Online ($\Kmem=17$) & 2.0 & 8.9 & 0.9 & 4.6 & 34.7 & 31.6 & 0.8 & 5.2 & 13.0 & 14.1 & 17.4 \\ \bottomrule
\end{tabular}
}
\end{table}

\subsubsection{2D Navier-Stokes Equation}

Of the true terms in Tables~\ref{tab:eb_recovery_error_rates}--\ref{tab:ns_recovery_error_rates_full_updated}, the two NS diffusion terms are the most difficult to identify at high noise levels. Each diffusion coefficient is $1/\mathrm{Re}=0.01$, just $1\%$ of the magnitude of either convection coefficient ($-1.0$).  The representative pair is Streaming with $k=100$ and Online with $\Kmem=35$. Both use $3.5\%$ of the Offline memory, as shown in Table~\ref{tab:memory_summary}.

Table~\ref{tab:ns_recovery_error_rates_full_updated} shows that all three methods recover both convection terms at every tested noise level. For Offline and Streaming, the relative errors in the mean coefficients of $(\omega u)_x$ and $(\omega v)_y$ remain below $6\%$ throughout. At $\mathrm{NR}=1.0$, the corresponding errors for Online are $1.0\%$ and $5.8\%$, respectively.

\begin{figure}[pos=!htbp]
    \centering

    \begin{subfigure}[b]{0.48\textwidth}
        \centering
        \includegraphics[width=\textwidth]{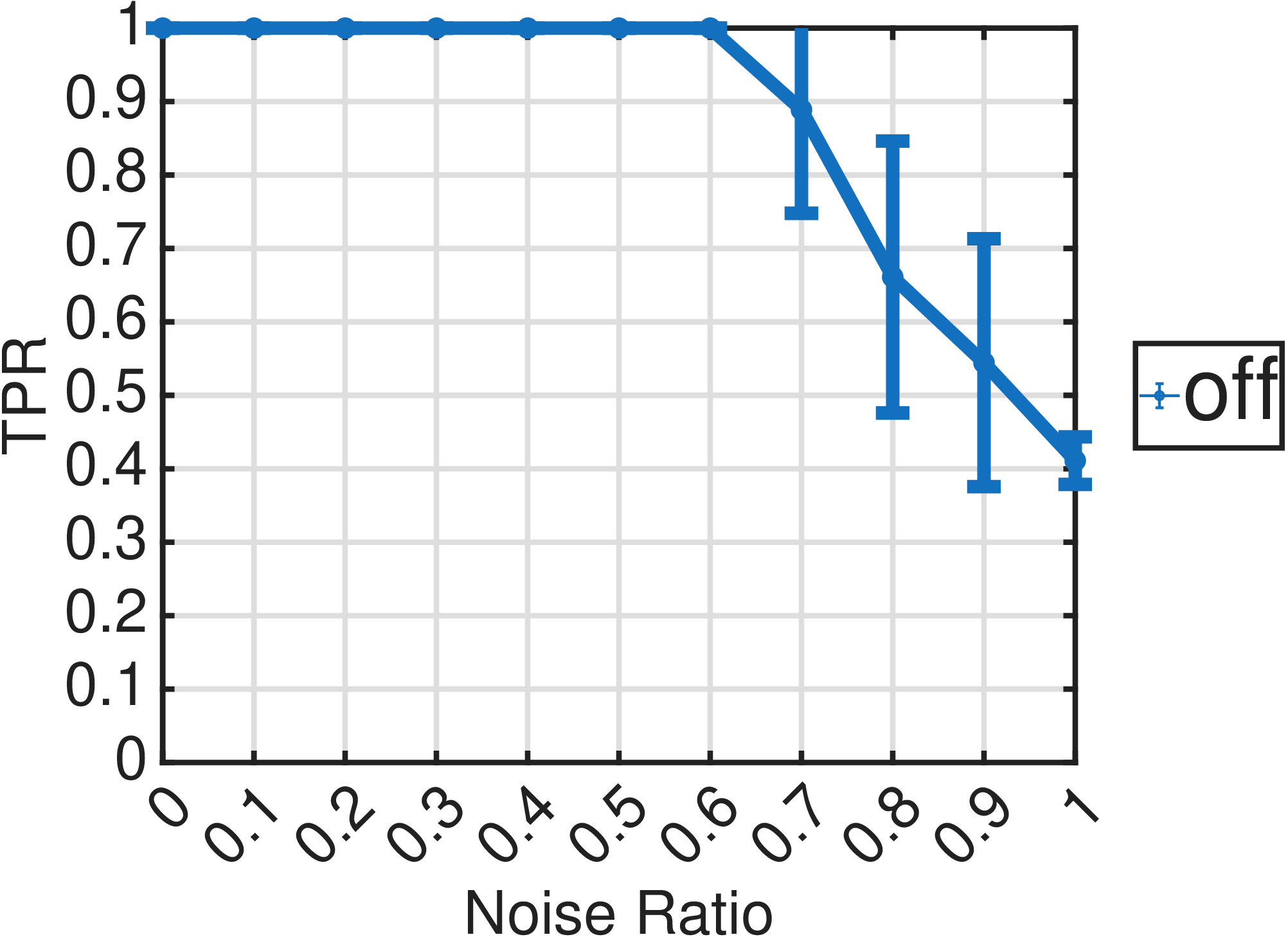}
        \caption{Offline: TPR}
        \label{fig:ns_offline_tpr}
    \end{subfigure}
    \hfill
    \begin{subfigure}[b]{0.48\textwidth}
        \centering
        \includegraphics[width=\textwidth]{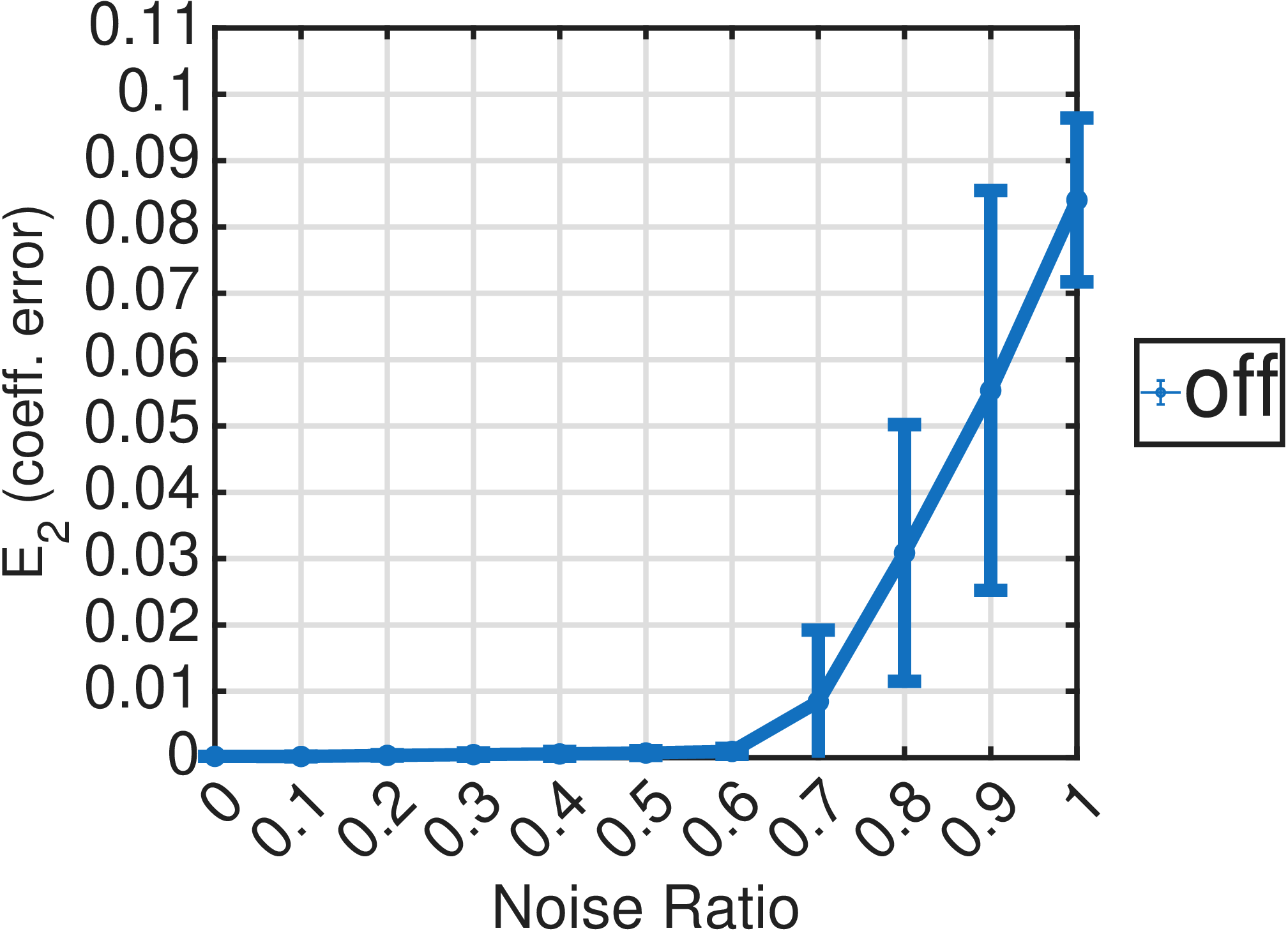}
        \caption{Offline: $E_2$}
        \label{fig:ns_offline_e2}
    \end{subfigure}

    \vspace{0.4cm}

    \begin{subfigure}[b]{0.48\textwidth}
        \centering
        \includegraphics[width=\textwidth]{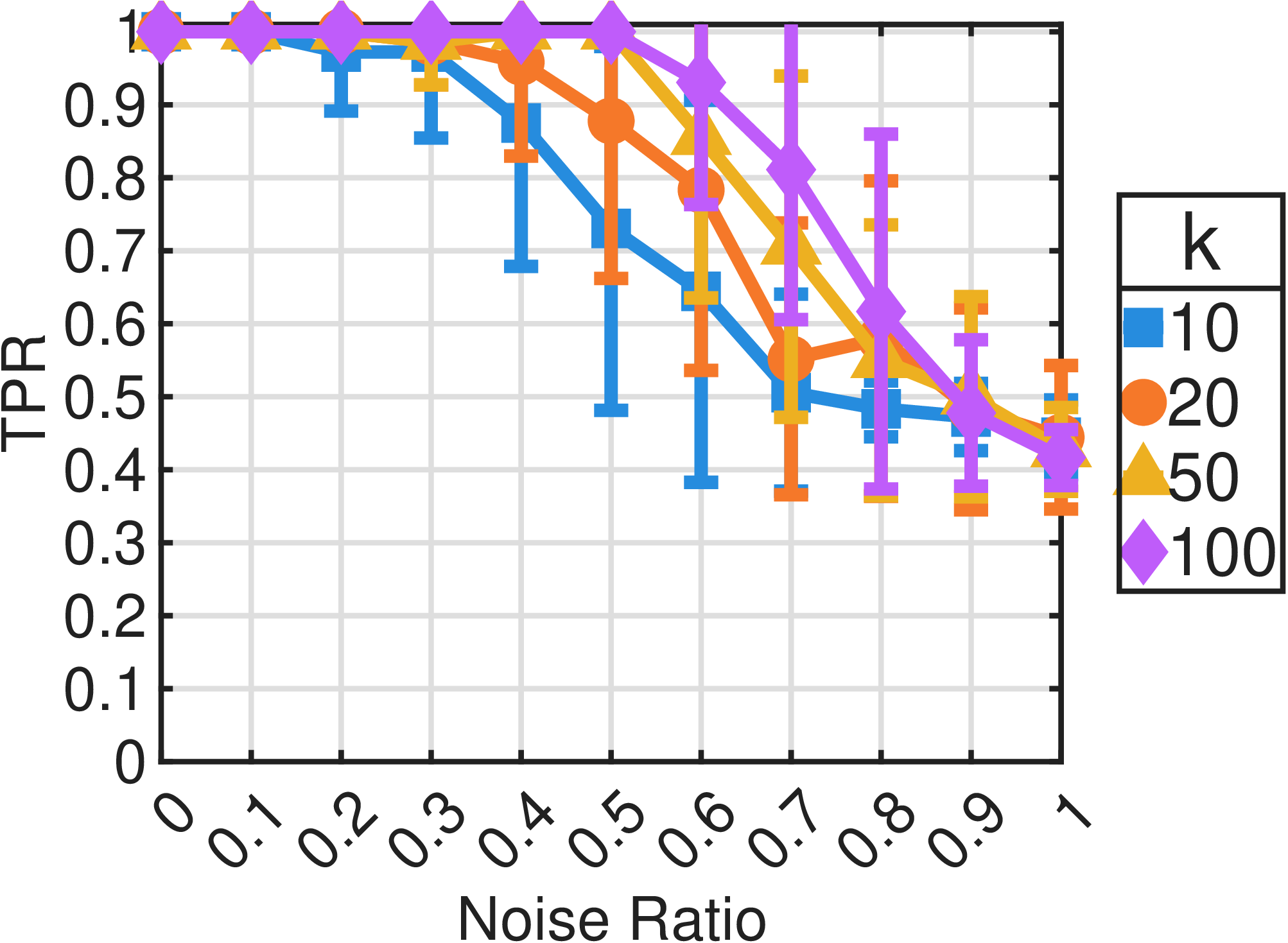}
        \caption{Streaming: TPR}
        \label{fig:ns_streaming_tpr}
    \end{subfigure}
    \hfill
    \begin{subfigure}[b]{0.48\textwidth}
        \centering
        \includegraphics[width=\textwidth]{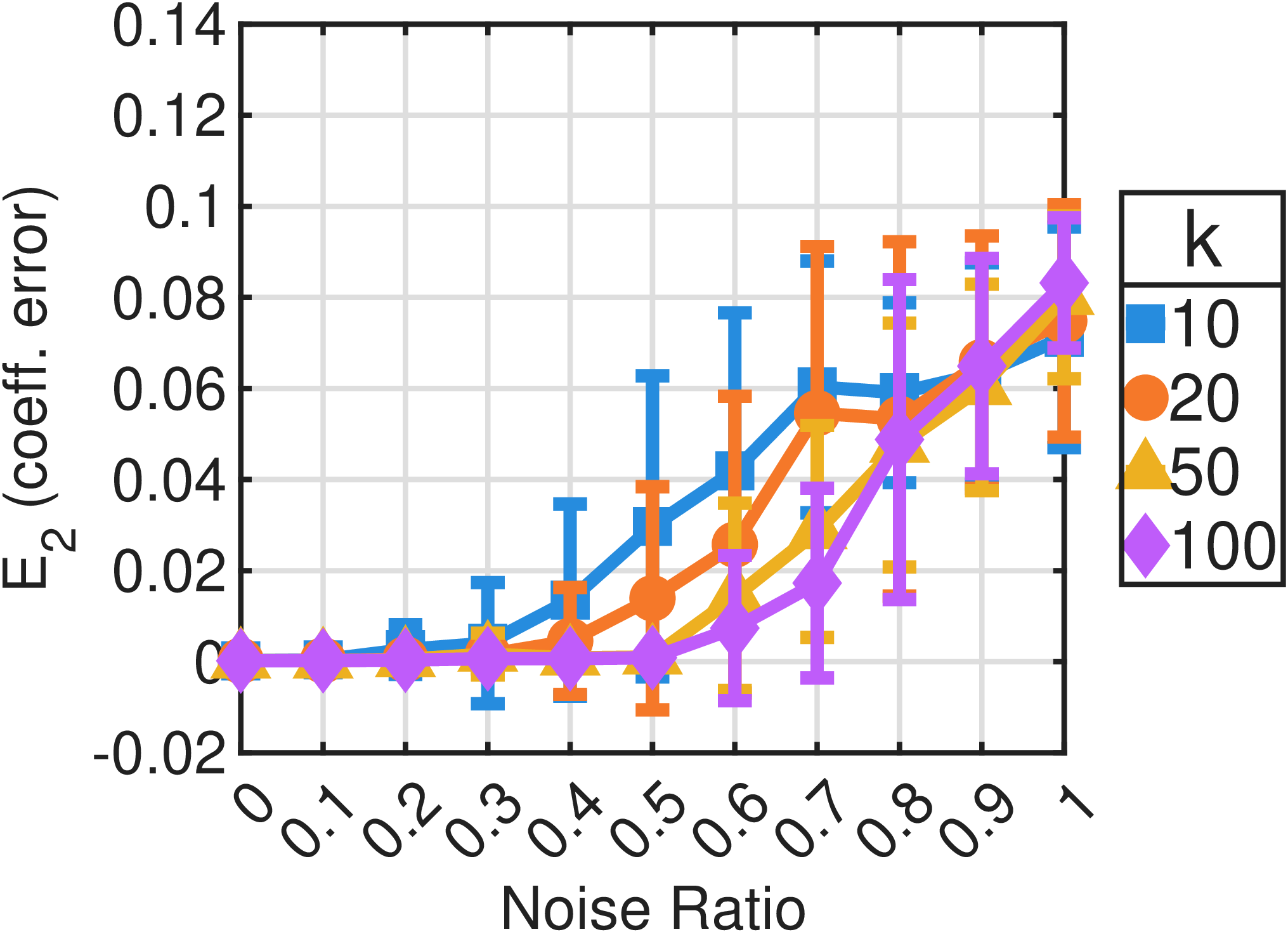}
        \caption{Streaming: $E_2$}
        \label{fig:ns_streaming_e2}
    \end{subfigure}

    \vspace{0.4cm}

    \begin{subfigure}[b]{0.48\textwidth}
        \centering
        \includegraphics[width=\textwidth]{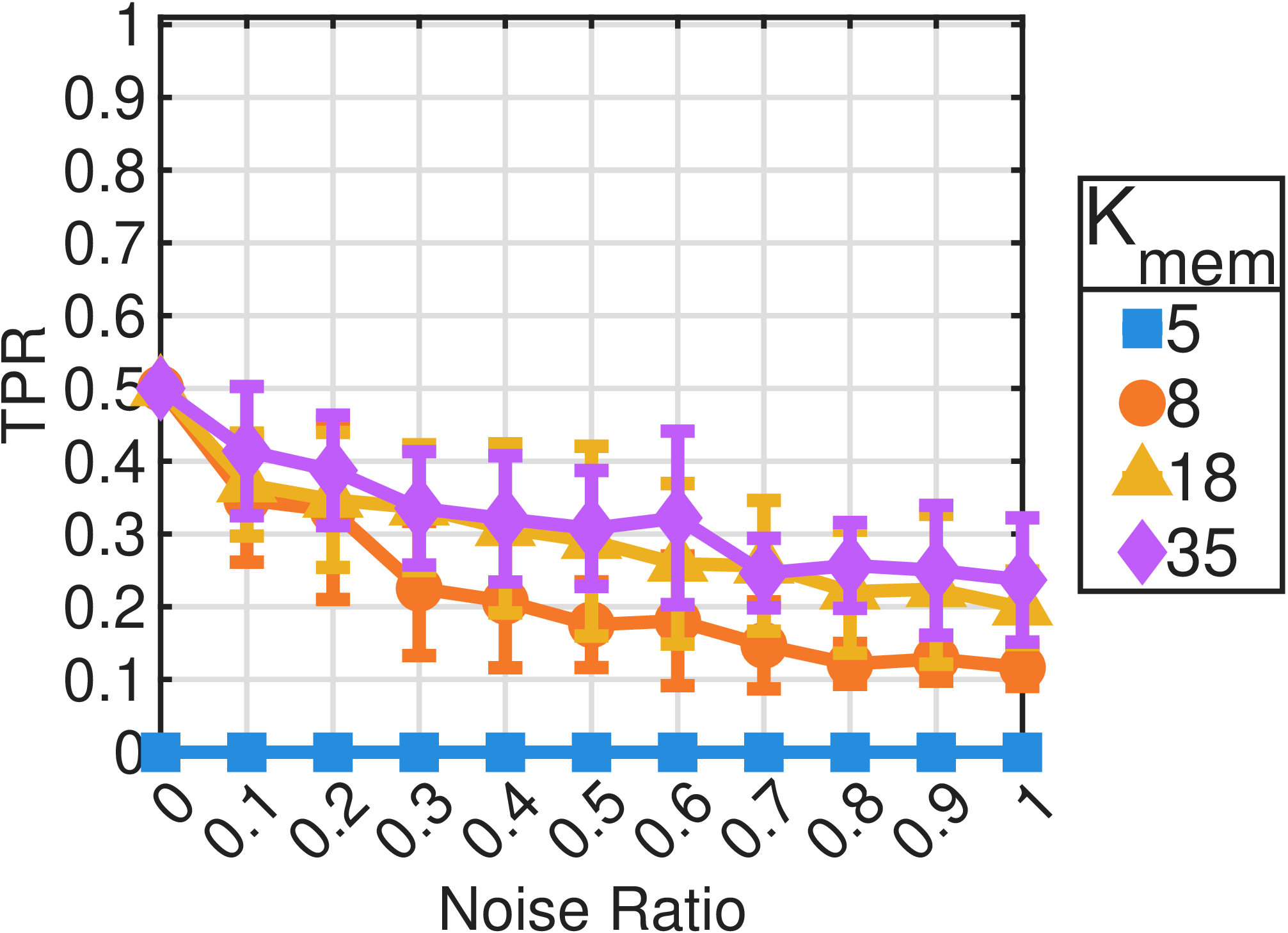}
        \caption{Online: TPR}
        \label{fig:ns_online_tpr}
    \end{subfigure}
    \hfill
    \begin{subfigure}[b]{0.48\textwidth}
        \centering
        \includegraphics[width=\textwidth]{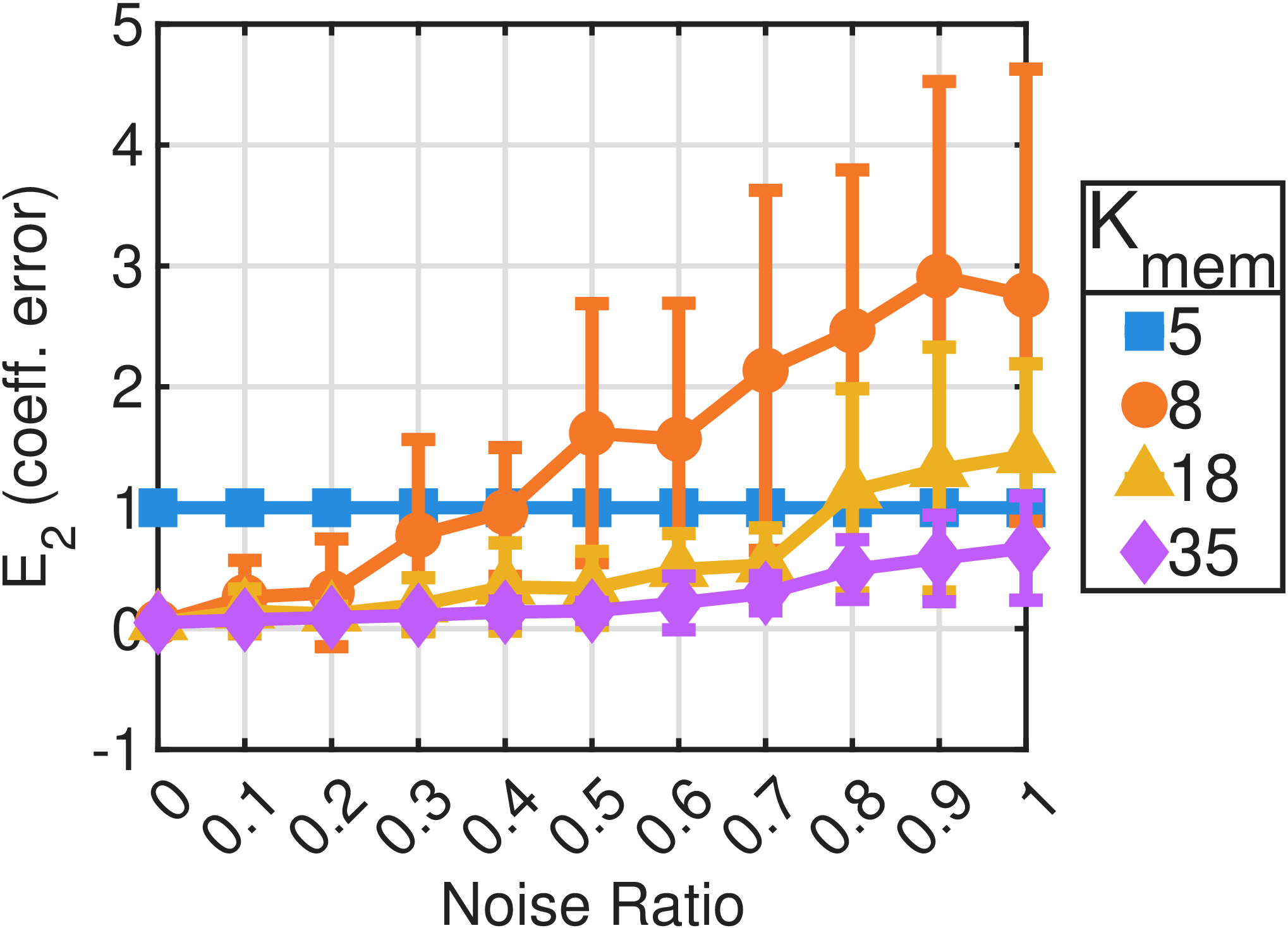}
        \caption{Online: $E_2$}
        \label{fig:ns_online_e2}
    \end{subfigure}

    \caption{Identification performance for the 2D Navier--Stokes equation. The top, middle, and bottom rows show Offline, Streaming, and Online results. Left column: true positivity ratio $\mathrm{TPR}(\widehat{\w})$ (equation~\eqref{eq:TPR}). Right column: overall relative coefficient error $E_2(\widehat{\w})$ (equation~\eqref{eq:E2}). Curves correspond to different $k$ (Streaming) or $\Kmem$ (Online). Points show means over 18 realizations with error bars of $\pm1$ standard deviation. Online with $\Kmem=5$ has $E_2=1$ and $\mathrm{TPR}=0$ at all tested noise levels because all coefficients are zero.}
    \label{fig:TPR_E2_NS}
\end{figure}

Through $\mathrm{NR}=0.5$, Offline and Streaming with $k=100$ recover exactly the four true terms in every run, giving the mean TPR of $1$ shown in Figure~\ref{fig:TPR_E2_NS}. The relative errors in the mean coefficients of $\omega_{xx}$ and $\omega_{yy}$ remain at or below $0.4\%$ through $\mathrm{NR}=0.5$ for Streaming and $\mathrm{NR}=0.6$ for Offline. Online with $\Kmem=35$ omits both diffusion terms in every run, even without added noise. Each omission contributes a relative error of $100\%$, so $\etrue\ge\sqrt{2}$. Table~\ref{tab:ns_recovery_results_full_updated} in Appendix~\ref{sec:appendix_coefficient_recovery} reports the mean coefficients for all tested Online windows. As discussed in Section~\ref{sec:disc_mechanism}, the sampled temporal derivative weights vanish for $\Kmem=5$. At $\mathrm{NR}=0.8$, $0.9$, and $1.0$, the resulting zero vector gives $E_2=1$, below the mean $E_2$ for both $\Kmem=8$ and $18$, even though no terms are recovered.

\begin{figure}[pos=!htbp]
    \centering
    \includegraphics[width=0.4\textwidth]{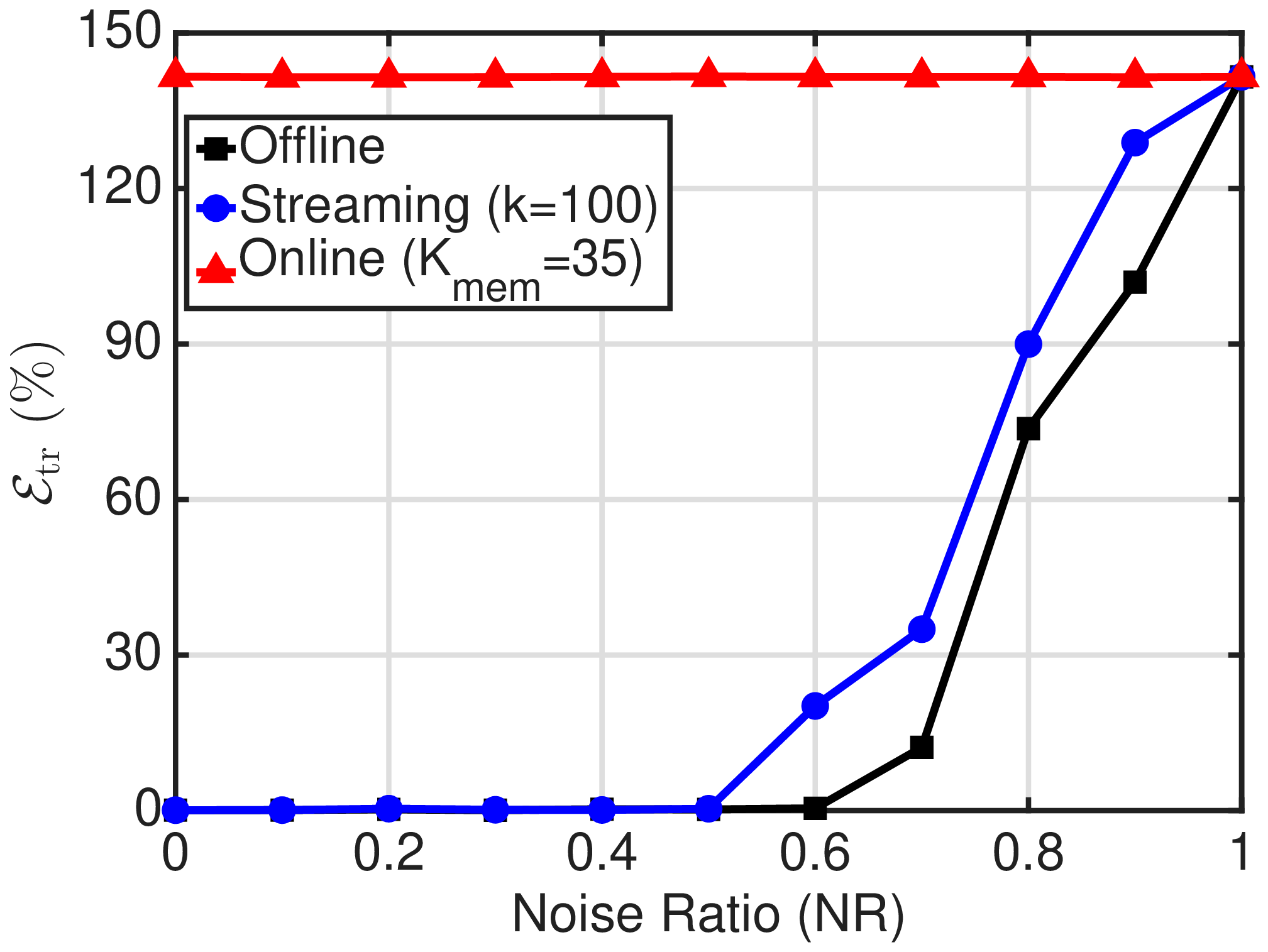}
    \caption{Coefficient error $\etrue(\widehat{\w})$ (equation~\eqref{eq:etp}) for the 2D Navier--Stokes equation. Streaming and Online are at their representative memory-matched configurations.}
    \label{fig:l2_norm_ns}
\end{figure}

Table~\ref{tab:ns_recovery_error_rates_full_updated} shows a sharp rise in diffusion-coefficient errors at $\mathrm{NR}=0.6$ for Streaming and at $\mathrm{NR}=0.7$ for Offline. At $\mathrm{NR}=0.6$, Offline retains both diffusion terms in all 18 runs, whereas Streaming retains $\omega_{xx}$ in 15 runs and $\omega_{yy}$ in 16. With zeros included for missed terms, the relative errors in the two mean Streaming coefficients are $17.2\%$ and $10.5\%$, respectively. If we average each coefficient only over runs that retain its term, the corresponding errors are $0.64\%$ and $0.66\%$. Missed diffusion terms thus explain most of the gap in $\etrue$ shown in Figure~\ref{fig:l2_norm_ns} at $\mathrm{NR}=0.6$. For both methods, relative errors increase more sharply with noise for diffusion than for convection. At $\mathrm{NR}=0.8$, the reported errors range from $47.7\%$ to $67.2\%$ for diffusion and are at most $4.0\%$ for convection. At $\mathrm{NR}=1.0$, both methods retain the two convection terms but omit both diffusion terms in every run.

\begin{table}[pos=!htbp]
\centering
\caption{Relative errors for the nonzero true coefficients (equation~\eqref{eq:error_rate}) for the 2D Navier--Stokes equation at the representative setting. Streaming and Online use matched memory. Values are percentages. ``Fail'' denotes a true coefficient recovered as zero.}
\label{tab:ns_recovery_error_rates_full_updated}
\resizebox{\textwidth}{!}{
\begin{tabular}{clccccccccccc}
\toprule
 & & \multicolumn{11}{c}{\textbf{Noise Ratio}} \\ \cmidrule(lr){3-13}
\textbf{Term} & \textbf{Method} & \textbf{0.0} & \textbf{0.1} & \textbf{0.2} & \textbf{0.3} & \textbf{0.4} & \textbf{0.5} & \textbf{0.6} & \textbf{0.7} & \textbf{0.8} & \textbf{0.9} & \textbf{1.0} \\ \midrule
\multirow{3}{*}{$0.01\omega_{xx}$} 
& Offline & 0.1 & 0.1 & 0.2 & 0.0 & 0.2 & 0.2 & 0.4 & 11.7 & 56.1 & 72.9 & Fail \\
& Streaming ($k=100$) & 0.1 & 0.1 & 0.4 & 0.1 & 0.1 & 0.1 & 17.2 & 28.5 & 67.2 & 94.6 & Fail \\
& Online ($\Kmem=35$) & Fail & Fail & Fail & Fail & Fail & Fail & Fail & Fail & Fail & Fail & Fail \\ \midrule
\multirow{3}{*}{$0.01\omega_{yy}$} 
& Offline & 0.0 & 0.0 & 0.0 & 0.0 & 0.2 & 0.1 & 0.2 & 3.3 & 47.7 & 71.1 & Fail \\
& Streaming ($k=100$) & 0.0 & 0.0 & 0.1 & 0.1 & 0.0 & 0.3 & 10.5 & 20.2 & 59.7 & 87.3 & Fail \\
& Online ($\Kmem=35$) & Fail & Fail & Fail & Fail & Fail & Fail & Fail & Fail & Fail & Fail & Fail \\ \midrule
\multirow{3}{*}{$-1.0(\omega u)_x$} 
& Offline & 0.0 & 0.0 & 0.0 & 0.0 & 0.0 & 0.1 & 0.1 & 0.7 & 0.8 & 0.8 & 0.4 \\
& Streaming ($k=100$) & 0.0 & 0.0 & 0.0 & 0.0 & 0.0 & 0.0 & 0.1 & 0.6 & 0.6 & 0.8 & 0.5 \\
& Online ($\Kmem=35$) & 0.3 & 0.4 & 2.6 & 4.1 & 5.8 & 7.0 & 4.8 & 4.9 & 0.3 & 0.6 & 1.0 \\ \midrule
\multirow{3}{*}{$-1.0(\omega v)_y$} 
& Offline & 0.0 & 0.0 & 0.0 & 0.0 & 0.1 & 0.0 & 0.1 & 0.7 & 3.8 & 4.7 & 5.7 \\
& Streaming ($k=100$) & 0.0 & 0.0 & 0.0 & 0.0 & 0.0 & 0.0 & 1.0 & 2.0 & 4.0 & 5.8 & 5.8 \\
& Online ($\Kmem=35$) & 6.7 & 3.8 & 3.1 & 1.2 & 0.5 & 0.1 & 3.4 & 1.8 & 5.8 & 3.6 & 5.8 \\ \bottomrule
\end{tabular}
}
\end{table}

\subsection{Effects of Resolution, Noise Level, and Library Size on the Empirical $k^{-1/2}$ Scaling}
\label{sec:results_offset_scaling}

Section~\ref{sec:method_theory} gives a conservative sufficient sketch dimension for OLS. The actual implemented estimator is the MSTLS solver, whose iterative thresholding can change the required sketch dimension. We study how sketch dimension, spatial resolution, noise level, and library size affect the difference between sketched and unsketched MSTLS estimates on the Euler--Bernoulli beam. For the MSTLS scaling study, each configuration uses 200 independent noise realizations, compared with 18 runs per configuration in Section~\ref{sec:results_identification}.

\paragraph{Diagnostics.}
The three metrics of Section~\ref{sec:results_metrics} compare recovery with the true coefficients. To isolate the effect of sketching, we instead compare sketched and unsketched recovery on identical observation data. For noise realization $r$, let $\w_{\mathrm{off}}^{(r)}$ be the unsketched MSTLS estimate. Let $\w_S^{(r)}(k)$ be the estimate from the same noisy data using a Gaussian sketch $\Smat^{(r)}\in\R^{k\times K_x}$ with sketch dimension $k$. Within each MSTLS solve, the sketch is shared across all snapshots. We define the difference for each realization and its geometric mean over the 200 realizations by
\begin{equation}
\label{eq:rel_k}
\begin{aligned}
\mathrm{rel}_r(k)
&=\frac{\big\|\w_S^{(r)}(k)-\w_{\mathrm{off}}^{(r)}\big\|_2} {\big\|\w_{\mathrm{off}}^{(r)}\big\|_2}, \qquad r=1,\dots,200,\\
\mathrm{rel}(k)&=\exp\!\left(\frac{1}{200}\sum_{r=1}^{200}\log\mathrm{rel}_r(k)\right).
\end{aligned}
\end{equation}
For each realization, we compute the unsketched and sketched MSTLS solutions using the same settings and threshold grid. We select the threshold separately for each system. Both $\w_{\mathrm{off}}^{(r)}$ and $\w_S^{(r)}(k)$ contain all $d$ candidate coefficients, including entries set to zero by thresholding. A smaller coefficient difference does not guarantee identical sets of retained terms. The input data and fitting procedure are shared, while sketching changes the target vector and library matrix. In the tested configurations, $\mathrm{rel}(k)$ decreases toward zero as $k$ grows. The geometric mean averages the errors on the log scale used for the empirical scaling fits.

\paragraph{Setup.}
We use the analytic Euler--Bernoulli field \eqref{eq:eb_solution} with $L_x=1$, $T=0.2$, $\alpha=10$, and $N_t=1001$. The field contains the first six modes with amplitudes $a_i=0.05\,i^{-0.8}$. This field contains more spatial modes than the three-mode field used in Section~\ref{sec:results_identification} for the Euler--Bernoulli identification test. Appendix~\ref{sec:appendix_eb_setup} gives the field construction. The target is $u_{tt}$, and the true governing term is $-10\,u_{xxxx}$.

We hold the physical support and spacing of the spatial test functions fixed to vary spatial resolution without changing the spatial-query count. The EB grid includes both endpoints of $[0,L_x]$, so $\Delta x=L_x/(N_x-1)$. At the reference resolution $N_x=2001$ with $L_x=1$, the spacing is $\Delta x=5\times10^{-4}$. The choice $m_x=800$ gives a physical support half-width of $0.4$ and full width of $0.8$. The reference stride $s_x=1$ gives a query-point spacing of $s_x\Delta x=5\times10^{-4}$. With higher spatial resolution $N_x$, we increase $m_x$ and $s_x$ in inverse proportion to the grid spacing $\Delta x$. This keeps $m_x\Delta x$ and stride $s_x\Delta x$ unchanged and gives $K_x=401$ spatial query points. The query centers and the ratio $k/K_x$, therefore, remain unchanged at each fixed $k$. We use $(p_x,p_t)=(6,6)$, $m_t=108$, and $s_t=1$.

The tested sketch dimensions form the grid $\Kgrid=\{\operatorname{round}(4\cdot100^{j/13}):j=0,\dots,13\}$. It contains 14 integer values from 4 to 400, obtained by rounding a logarithmically spaced grid. The MSTLS threshold is swept over $\lambda\in\{10^{-4+4j/49}:j=0,\dots,49\}$, a 50-point threshold grid. Each noise realization requires one unsketched MSTLS solve. A separate sketched solve is performed for each tested $k$. Each solve evaluates the candidate thresholds. Using 50 threshold values instead of the 100 used in Section~\ref{sec:results_parameters} reduces the cost of this parameter sweep. The search range remains $[10^{-4},1]$.

We first study the effects of resolution and noise. We use $N_x\in\{2001,4001,8001,16001\}$ and $\mathrm{NR}\in\{0.25,0.5,0.75,1.0\}$. The candidate functions are $\{u,u^2\}$ with spatial derivative orders $0,1,2,3,4$. In both studies, each noise realization uses one standard Gaussian matrix with 400 rows. For dimension $k$, we take its first $k$ rows and divide by $\sqrt{k}$. Each resulting sketch is reused across all snapshots. We then study the effect of library size. We use $\{u\},\{u,u^2\},\dots,\{u,\dots,u^5\}$ with the same five derivative orders. Thus $d\in\{5,10,15,20,25\}$. We test $N_x\in\{2001,4001,8001\}$ and $\mathrm{NR}\in\{0.5,1.0\}$. For this comparison, we use the grid values of $k$ nearest to $10,30,80,200$.

We used Claude Fable 5 (Anthropic) to help implement the MSTLS scaling experiments in this section. We also used ChatGPT (OpenAI, GPT-6.2 Astra) to help write MATLAB code for the OLS comparison below and the KS comparison in Figure~\ref{fig:ks_ols_mstls}.

\paragraph{Comparison with the OLS Bound.}
To illustrate \eqref{eq:sketch_bound}, we fix the rescaled system $(\G,\bvec)$ from the first noise realization in the resolution and noise study at $N_x=2001$, $\mathrm{NR}=0.5$, and $d=10$. We obtain $\kappa(\G)=124.90$ and $\gamma=0.9994246$. For $\epsilon_w=0.1$ and $\delta=0.05$, the right-hand side of \eqref{eq:sketch_bound} is approximately $2.34\times10^4\,c'$. For this system, $\col([\,\G\;\;\bvec\,])$ has dimension $d_{\Wsub}=11$. The choices of $\epsilon$ and $\epsilon_0$ in Appendix~\ref{sec:appendix_dimension} give $\epsilon_0\approx0.0117926$. Substituting these values into \eqref{eq:se_rowcount_explicit} gives a sufficient row count of approximately $8.73\times10^8$ per block, far exceeding $K_x=401$.

Holding the system fixed, we reuse the 200 Gaussian sketch seeds from this configuration and compare the sketched and unsketched OLS solutions before thresholding. The relative OLS coefficient difference is at most $10\%$ in 196 of the 200 draws at $k=4$, in 199 at $k=6$, and in all 200 at each tested $k\ge 8$. The sufficient condition is thus conservative for this fixed OLS problem.

\paragraph{The $k^{-1/2}$ Empirical Scaling and Its Offset.}
In the tested configurations, \eqref{eq:rel_k} approximately follows $\mathrm{rel}(k)\approx C\,k^{-1/2}$. We summarize each $(N_x,\mathrm{NR})$ configuration by the offset $C$. Under this empirical scaling, $\mathrm{rel}(k)\sqrt{k}$ is constant in $k$. We estimate $C$ by its geometric mean over the probed sketch dimensions:
\begin{equation}
\label{eq:collapse_C}
C=\Bigg(\prod_{k\in\mathcal{K}}\mathrm{rel}(k)\sqrt{k}\Bigg)^{1/|\mathcal{K}|},
\qquad
\mathcal{K}=\{k\in\Kgrid:0<\mathrm{rel}(k)<\infty\}.
\end{equation}
A least squares line fitted to $\log\mathrm{rel}(k)$ against $\log k$ estimates the exponent of $k$. Its fitted slope is used to check the $-1/2$ trend. Equation~\eqref{eq:collapse_C} fixes this exponent at $-1/2$ when computing $C$. For MSTLS, $\epsilon_{\mathrm{rel}}$ denotes a target value of the geometric-mean difference $\mathrm{rel}(k)$. The empirical scaling gives $k^*\approx(C/\epsilon_{\mathrm{rel}})^2$. This estimate does not guarantee that every realization meets the tolerance.

\begin{figure}[pos=!htbp]
  \centering
  \begin{subfigure}[t]{0.60\textwidth}
    \centering
    \includegraphics[width=\textwidth]{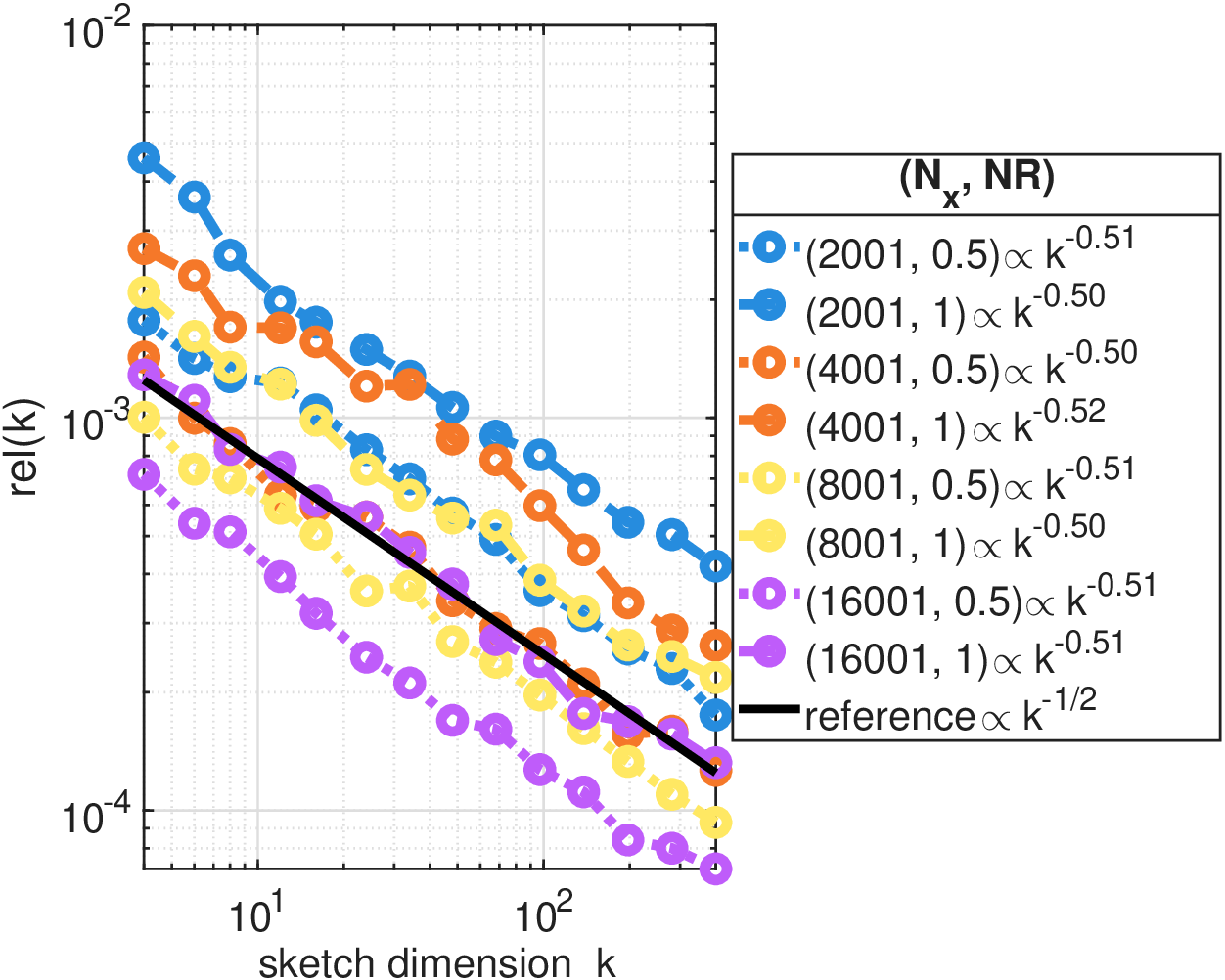}
    \caption{$\mathrm{rel}(k)$ vs.\ $k$}
    \label{fig:mstls_relk_a}
  \end{subfigure}
  \hfill
  \begin{subfigure}[t]{0.38\textwidth}
    \centering
    \includegraphics[width=\textwidth]{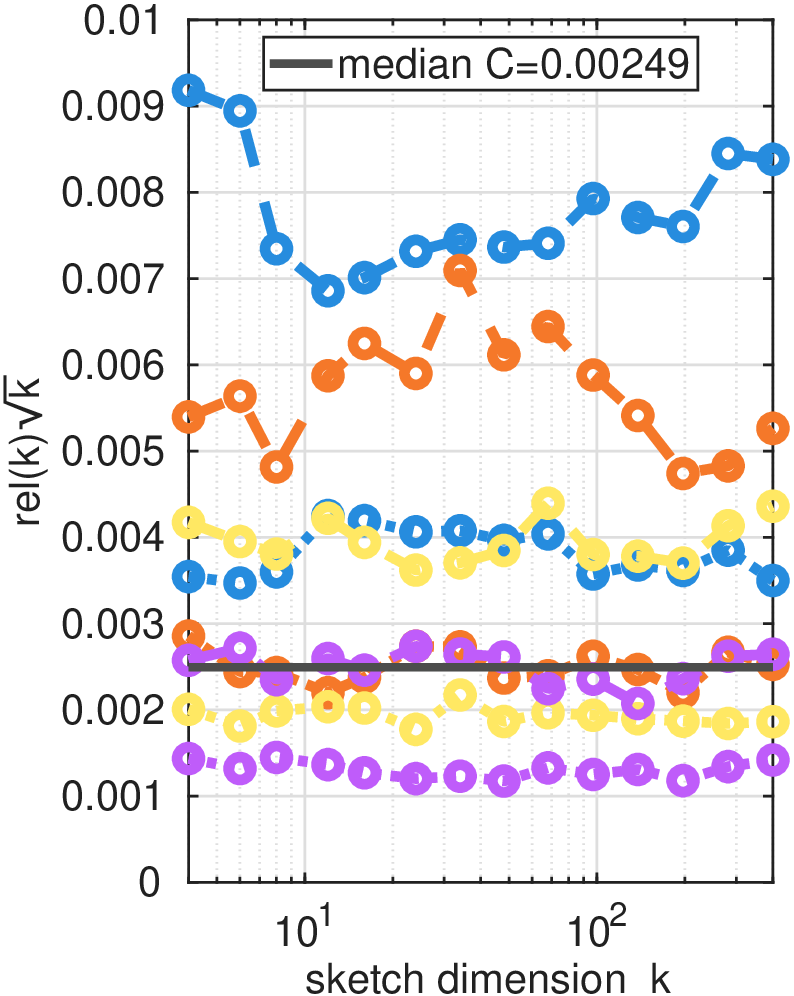}
    \caption{$\mathrm{rel}(k)\sqrt{k}$ collapse}
    \label{fig:mstls_relk_b}
  \end{subfigure}
  \caption{Sketch-induced recovery error for MSTLS on the Euler--Bernoulli beam. Panel (a) plots $\mathrm{rel}(k)$ against $k$ on log--log axes for representative $(N_x,\mathrm{NR})$ pairs. Equation~\eqref{eq:rel_k} defines the metric. The solid line shows the $k^{-1/2}$ reference, and the fitted slopes are given in the legend. Panel (b) plots $\mathrm{rel}(k)\sqrt{k}$. Its geometric mean over $k$ defines the offset $C$ in \eqref{eq:collapse_C}.}
  \label{fig:mstls_relk}
\end{figure}

The log--log slopes tightly cluster near $-1/2$. The median slope is $-0.505$ across all sixteen $(N_x,\mathrm{NR})$ configurations in the resolution and noise study. Figure~\ref{fig:mstls_relk_a} shows the eight configurations with $\mathrm{NR}=0.5$ and $1.0$. The rescaled quantity $\mathrm{rel}(k)\sqrt{k}$ is nearly constant in $k$, as shown in Figure~\ref{fig:mstls_relk_b}. Halving $\mathrm{rel}(k)$ therefore requires about four times as many sketch rows. The curves have similar slopes but different offsets. Resolution and noise affect the offset $C$ in \eqref{eq:collapse_C}. Table~\ref{tab:eb_offset_C} lists the corresponding offsets.

The observed $k^{-1/2}$ trend is consistent with the OLS bound in \eqref{eq:sketch_bound}, which for a fixed system and failure probability permits a relative coefficient difference of order $k^{-1/2}$ once $k$ is sufficiently large. A related inverse-square-root dependence on sketch size arises in Gaussian sketch-and-solve for OLS~\cite{dobriban2019asymptotics}. If the two MSTLS solutions retain the same candidate terms, their final OLS refits use the original and sketched versions of the same restricted library. The OLS analysis applies to these refits when the restricted library has full column rank and the sketch satisfies the required conditions. Its conditioning and residual also affect the resulting coefficient bound. This gives a conditional explanation for the EB trend. The reported coefficient differences do not establish how often the retained terms agree.

\begin{figure}[pos=!htbp]
  \centering
  \begin{subfigure}[t]{0.49\textwidth}
    \centering
    \includegraphics[width=\textwidth]{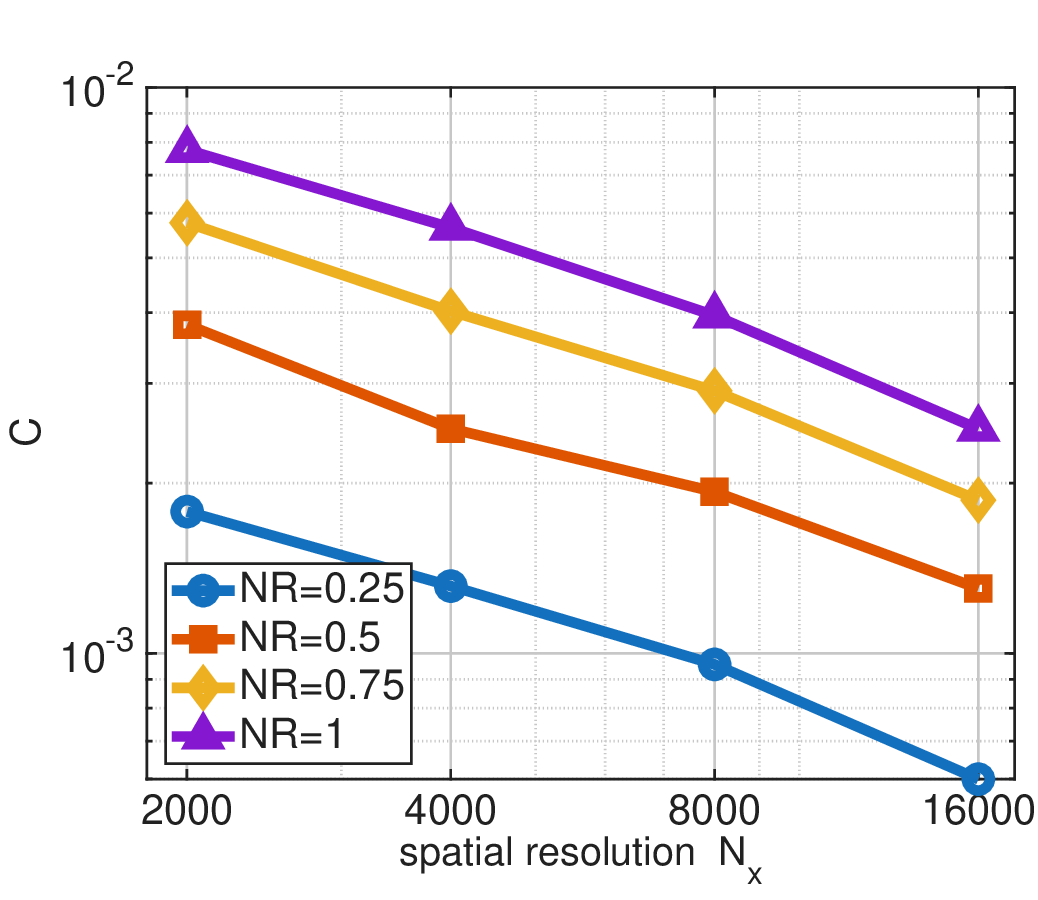}
    \caption{$C$ vs.\ $N_x$}
    \label{fig:C_vs_Nx}
  \end{subfigure}
  \hfill
  \begin{subfigure}[t]{0.49\textwidth}
    \centering
    \includegraphics[width=\textwidth]{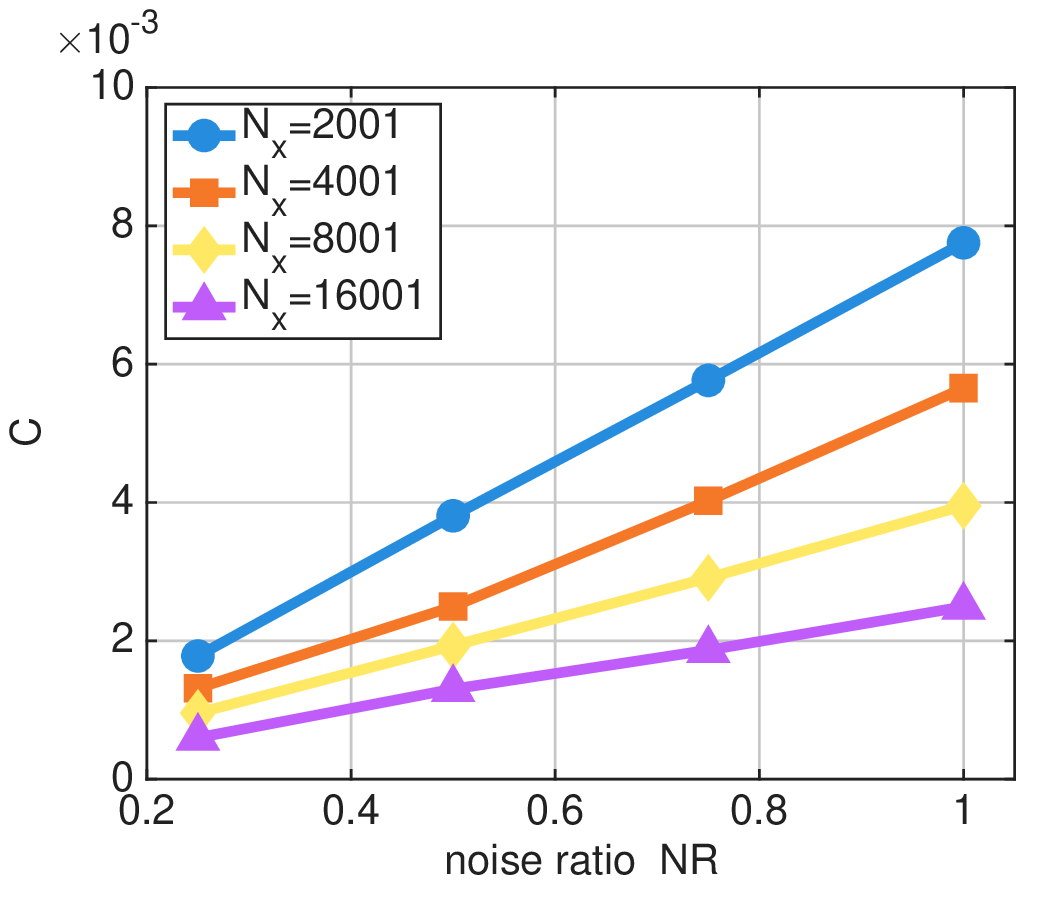}
    \caption{$C$ vs.\ $\mathrm{NR}$}
    \label{fig:C_vs_NR}
  \end{subfigure}
  \caption{Dependence of the offset $C$ on resolution and noise for streaming MSTLS on the Euler--Bernoulli beam equation. Equation~\eqref{eq:collapse_C} defines $C$. Panel (a) plots $C$ against $N_x$ on log--log axes. Each curve has fixed $\mathrm{NR}$ and a slope close to $-1/2$. Panel (b) plots $C$ against $\mathrm{NR}$ for fixed $N_x$ with linear scales on both axes.}
  \label{fig:C_offsets}
\end{figure}

\paragraph{Resolution Lowers the Offset as $N_x^{-1/2}$.}
At fixed NR, the offset $C$ decreases under grid refinement, as shown in Figure~\ref{fig:C_vs_Nx}. Doubling $N_x$ reduces $C$ to about $1/\sqrt{2}$ of its previous value. The fitted exponents are $-0.52,-0.50,-0.54,-0.54$ at $\mathrm{NR}=0.25,0.5,0.75,1.0$, respectively. Table~\ref{tab:eb_offset_C} gives these fits. Thus, $C\propto N_x^{-1/2}$ holds approximately with similar exponents across the tested noise levels. The fixed physical support and stride keep $K_x=401$ at every resolution. Then, grid refinement samples the same weak-form integrals more densely. On this dataset, the fitted empirical scaling predicts a smaller sketch dimension required for the same target $\mathrm{rel}(k)\le\epsilon_{\mathrm{rel}}$.

\paragraph{Noise Raises the Offset, Approximately Linearly.}
At fixed $N_x$, $C$ increases with NR over the tested range, as shown in Figure~\ref{fig:C_vs_NR}. The fitted exponents are $+1.06,+1.05,+1.02,+1.02$ at $N_x=2001,4001,8001,16001$, respectively. Table~\ref{tab:eb_offset_C} gives these fits. Thus, $C$ is approximately linear in NR, with similar exponents across resolutions. The fitted empirical scaling predicts a larger sketch dimension at higher noise for the same target $\mathrm{rel}(k)\le\epsilon_{\mathrm{rel}}$. The noiseless case is excluded from this study.

\begin{figure}[pos=!htbp]
  \centering
  \includegraphics[width=0.75\textwidth]{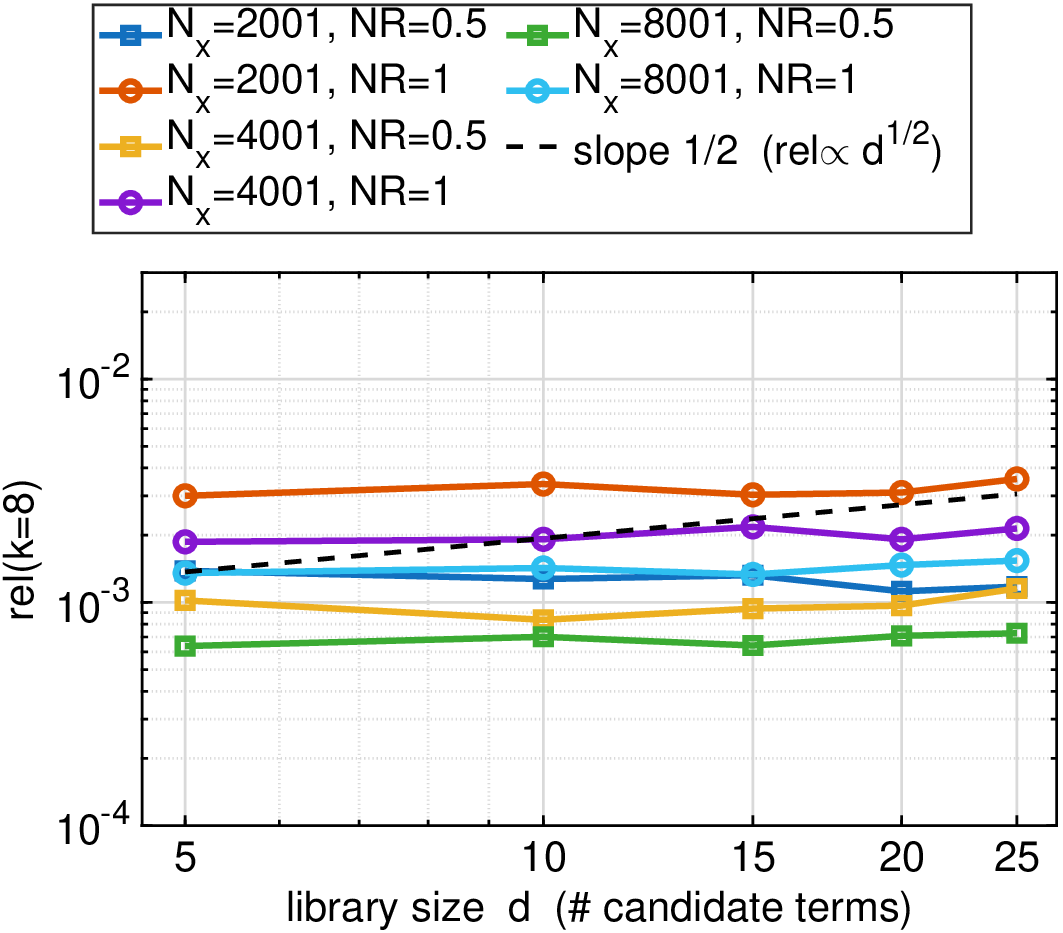}
  \caption{Sketch-induced error versus library size for streaming MSTLS on the Euler--Bernoulli beam equation. The sketch dimension is fixed at $k=8$, and $d$ is the number of candidate terms.}
  \label{fig:rel_vs_d}
\end{figure}

\paragraph{Library Size: The Offset Is Flat in $d$.}
In the library-size study, enlarging the library has little effect on $\mathrm{rel}(k)$. Figure~\ref{fig:rel_vs_d}, tracking $\mathrm{rel}(k)$ at $k=8$ against the number of candidate terms $d$, shows the weak dependence on $d$. The fitted exponents with respect to $d$ are $0.04,0.00,-0.01,0.07$ at $k=8,34,68,197$, respectively. For each fixed $k$, we combine the geometric-mean errors from all six $(N_x,\mathrm{NR})$ configurations. We then fit one log--log slope with respect to $d$. The OLS bound \eqref{eq:sketch_bound} scales with the full regression dimension $d$. It gives a sufficient requirement rather than a prediction that the measured error must increase with $d$. In particular, $k=8<d$ for $d\in\{10,15,20,25\}$. The observed accuracy in these cases does not contradict \eqref{eq:sketch_bound}, which gives a sufficient condition. MSTLS repeatedly thresholds coefficients and refits the retained library columns. Additional candidate terms can be removed during these iterations. Increasing the initial library size, therefore, does not need to increase the number of retained terms. This may help explain the weak dependence on the nominal library size. The sketch is still applied to the full candidate library before thresholding. These observations do not establish a general sketch-dimension guarantee based only on the number of true governing terms.

\paragraph{Scope.}
This study finds an approximate $k^{-1/2}$ empirical scaling of the coefficient difference on the Euler--Bernoulli beam equation using MSTLS. Its offset decreases approximately as $N_x^{-1/2}$, grows approximately linearly with NR, and changes little with library size $d$. These are empirical observations for the tested setup. Combining these approximate trends gives $\mathrm{rel}(k)\propto\mathrm{NR}/\sqrt{N_x k}$. The corresponding dimension estimate scales as $k^*\propto\mathrm{NR}^2/(\epsilon_{\mathrm{rel}}^2N_x)$. Verification on other equations and sparse solvers remains future work.

\begin{table}[pos=!htbp]
\centering
\caption{Dependence of the offset $C$ on spatial resolution and noise for streaming MSTLS on the Euler--Bernoulli beam equation. Equation~\eqref{eq:collapse_C} defines $C$.}
\label{tab:eb_offset_C}
\begin{tabular*}{\textwidth}{@{\extracolsep{\fill}} l ccccc @{}}
\toprule
& \multicolumn{4}{c}{\textbf{Noise ratio} $\mathrm{NR}$} & \\ \cmidrule(lr){2-5}
\textbf{Resolution} $N_x$ & \textbf{0.25} & \textbf{0.5} & \textbf{0.75} & \textbf{1.0}
 & \textbf{slope ($C\!\propto\!\mathrm{NR}^{p}$)} \\ \midrule
$2001$  & $0.00178$ & $0.00381$ & $0.00577$ & $0.00775$ & $+1.06$ \\
$4001$  & $0.00132$ & $0.00249$ & $0.00402$ & $0.00565$ & $+1.05$ \\
$8001$  & $0.000956$ & $0.00193$ & $0.00291$ & $0.00395$ & $+1.02$ \\
$16001$ & $0.000599$ & $0.00130$ & $0.00187$ & $0.00249$ & $+1.02$ \\ \midrule
slope ($C\!\propto\! N_x^{p}$) & $-0.52$ & $-0.50$ & $-0.54$ & $-0.54$ & \\
\bottomrule
\end{tabular*}
\end{table}


\section{Discussion}
\label{sec:discussion}

\subsection{Temporal Support and Coefficient Updates}
\label{sec:disc_mechanism}

Section~\ref{sec:results_identification} compares Streaming and Online at matched memory budgets, with Offline as a reference. The results suggest benefits from retaining a longer temporal history, particularly in the two-dimensional tests. Two mechanisms may contribute to these differences. The experiments do not isolate their individual effects.

\paragraph{Loss of Temporal Filtering.}
Temporal integration against $\vartheta$ suppresses high-frequency noise. The suppression depends on the test function and its half support width $m_t$. Let $m_t^*$ denote the offline half-support selected for each problem in Table~\ref{tab:hyperparameters}. A window of $\Kmem$ snapshots caps the support through~\eqref{eq:online_mt_cap}. If the cap forces $m_t < m_t^*$, the shorter filter can admit more high-frequency noise into the regression. This can increase false positives and coefficient error. At a fixed memory budget, larger snapshots allow fewer snapshots in the Online window. For the porous medium equation, windows of $4,9,17$ snapshots give $m_t=1,3,7$, respectively, compared with $m_t^*=20$. For Navier--Stokes, windows of $5,8,18,35$ snapshots give $m_t=1,3,8,16$, respectively, compared with $m_t^*=50$. The smallest window in each case gives $m_t=1$. Both equations use a first-order time derivative. By symmetry and the vanishing boundary conditions in \eqref{eq:bump}, $\vartheta'$ vanishes at all three sampled offsets $-\Delta t,0,\Delta t$. Hence $\bvec^{(t)}=\bm{0}$ in every window, and the Online coefficients remain zero at all noise levels. At the representative window sizes of 17 and 35 snapshots, the derivative weights are nonzero at interior offsets away from the center. Online still has larger errors than Streaming for the porous-medium cross-derivative and the Navier--Stokes diffusion terms at most noise levels.

\paragraph{One Coefficient Update per Window.}
Even when the selected offline support fits inside the window, Online WSINDy updates the sparse coefficients incrementally. Following Messenger~et~al.~\cite{messenger2022online}, our Online WSINDy implementation takes one gradient step on each windowed regression and then applies hard thresholding. The resulting coefficient estimate is carried into the next window. The regression system changes as the window advances, without further iterations on the previous window. The available sequence of updates may end before the coefficient estimates stabilize or false terms are removed. This can reduce TPR even when temporal filtering is adequate. In the Kuramoto--Sivashinsky experiment, the smallest tested window admits the selected offline support. At $\mathrm{NR}=1.0$, the mean TPR is about $0.29$ for Online with $\Kmem=49$. The mean TPR for Offline is $1$ in Figure~\ref{fig:TPR_E2_KS}. Thus, the temporal-support cap alone does not explain the lower mean TPR for Online with $\Kmem=49$. At the same noise level, Online with $\Kmem=228$ has a lower $\etrue$ than Streaming with $k=10$ in Figure~\ref{fig:l2_norm_ks}. For this pair, Figure~\ref{fig:TPR_E2_KS} shows a lower mean TPR and a higher mean $E_2$ for Online. The proposed method retains spatially integrated library and target blocks after sketching. This reduces the storage required for the observed history. When that history fits the memory budget, the temporal support can retain its offline value without a rolling-window cap. Finalization then solves one global MSTLS problem over the compressed history.

\subsection{Comparison with Other Streaming Approaches}
\label{sec:disc_related}

We compare the retained data in windowed Online WSINDy, POD-based streaming compression, and the proposed method. The raw snapshots require $\mathcal{O}(N_tN_x\nvar)$ storage in Offline and $\mathcal{O}(\Kmem N_x\nvar)$ in Online. If each observed state component retains $\kmodes$ spatial POD modes, storing these modes requires $\mathcal{O}(\kmodes N_x\nvar)$ entries. For one target equation, the proposed method stores $N_tk(\Nlib+1)$ history entries and $2\nvar$ running power sums. Its retained-history cost therefore scales as $\mathcal{O}(N_tk\Nlib+\nvar)$. These counts concern the retained snapshots, modes, or weak-form blocks. Section~\ref{sec:results_memory} also counts the transient arrays for the proposed method. For the tested Euler--Bernoulli setup, Section~\ref{sec:results_offset_scaling} gives the empirical estimate $k^*\propto\mathrm{NR}^2/(\epsilon_{\mathrm{rel}}^2N_x)$. Substituting $k$ with this estimate gives retained-history storage proportional to $N_t(\Nlib+1)\mathrm{NR}^2/(\epsilon_{\mathrm{rel}}^2N_x)$. This suggests that refinement can reduce the memory requirement of history needed for a fixed tolerance, while transient storage still includes the full snapshot.

Russo~et~al.~\cite{russo2025streaming} use streaming POD to retain spatial modes for reconstruction and WSINDy to model their temporal coefficients. They project each incoming snapshot onto these modes. Each mode is stored on the spatial grid of the observed data. The number of modes needed for reconstruction depends on the approximation tolerance and the spatial structure of the data. Retaining more modes increases storage. Our method instead retains sketched weak-form blocks and estimates coefficients of candidate PDE terms in physical coordinates. It does not reconstruct the observed field from spatial modes. The storage comparison, therefore, reflects two different objectives, namely, field reconstruction with streaming POD and identification of the governing PDE terms with our method.

\subsection{Limitations}
\label{sec:disc_limitations}

Several limitations remain. The sketch-dimension bound \eqref{eq:sketch_bound} applies to Gaussian sketches and controls the difference between the sketched and unsketched OLS solutions. MSTLS also uses least squares refits, but its thresholding can select different terms after sketching. The bound, therefore, guides the study of sketch dimension without guaranteeing the final MSTLS estimate. The concentration constants in the bound are loose. The bound also depends on $\kappa(\G)$ and $\gamma$, which are properties of the assembled problem. In practice, $k$ is therefore chosen empirically, guided by the scaling study of Section~\ref{sec:results_offset_scaling}. Persistent storage grows linearly with $N_t$, and a single global fit cannot track time-varying coefficients. In our experiments, we identify one target equation at a time.

\subsection{Conclusion and Future Work}
\label{sec:disc_conclusion}

We introduced a streaming WSINDy formulation based on separable space--time test functions. Separability allows spatial integration to be completed when each snapshot arrives, followed by temporal integration of the retained compressed blocks. A fixed Gaussian sketch reduces the spatial row dimension of the resulting library and target blocks. This lowers the storage cost of the accumulated regression data. The proposed streaming construction is exactly equivalent to applying a block-diagonal sketch to the assembled offline system. This equivalence allows us to derive a sufficient sketch-dimension condition for controlling the relative difference between the sketched and offline OLS coefficients. Experiments on four PDEs show recovery broadly comparable to Offline WSINDy. At matched memory budgets, Streaming generally recovers the set of governing terms more reliably than Online WSINDy. In the representative KS comparison in Figure~\ref{fig:l2_norm_ks}, Online achieves a lower $\etrue$ than Streaming at every nonzero noise ratio tested. Among the four systems we tested, NS shows the largest relative memory savings, while savings can be small for compact datasets such as KS. Retained-history storage scales as $\mathcal{O}(N_tk\Nlib)$, with no explicit factor of $N_x$. In the Euler--Bernoulli study, the fitted scaling suggests that refinement can reduce the history needed for a fixed tolerance on the geometric-mean coefficient difference.

A future implementation could integrate the sketched blocks in time as snapshots arrive. Sequential QR updates of the augmented regression matrix could then preserve the global least squares objective without retaining the full sketched history. Further MSTLS experiments should measure $\kappa(\G)$ and $\gamma$ alongside the coefficient difference caused by sketching. Repeating these measurements under grid refinement would test whether the dependence suggested by the OLS bound also describes the empirical MSTLS results. One could retain $k_{\max}$ rows per block and compare MSTLS fits using the first $k_{\max}/2$ rows and all $k_{\max}$ rows, normalizing each sketch by the square root of its row count. Disagreement in coefficients or selected terms could flag sensitivity to sketch size. Future benchmarks should compare the runtime and coefficient accuracy of Gaussian sketches with established structured sketches such as the subsampled randomized Hadamard transform~\cite{woodruff2014sketching} and CountSketch~\cite{clarkson2013low}. Three-dimensional turbulent flows would provide a demanding test of memory savings at high spatial resolution. These tests could examine whether viscous diffusion terms remain identifiable under stronger sketching. A separate study could examine how the required $k$ varies with Reynolds number in 2D and 3D flows.

\section*{Declaration of generative AI and AI-assisted technologies in the manuscript preparation process}

During the preparation of this work, the authors used ChatGPT (OpenAI) to assist with translation, reference and nomenclature preparation, and improving the clarity and readability of the manuscript. They also used ChatGPT to generate an initial draft of the schematic in Figure~\ref{fig:streaming_flow}. The authors used Claude (Anthropic) to assist with the implementation of the scaling study in Section~\ref{sec:results_offset_scaling} and reviewing the mathematical proofs. During revision, they used ChatGPT to help write the MATLAB code for comparing OLS and MSTLS at matched query strides in the Kuramoto--Sivashinsky example (Figure~\ref{fig:ks_ols_mstls}). The authors reviewed and edited the content as needed and take full responsibility for the content of the published article.

\section*{Acknowledgments}
This work was supported in part by the U.S. Department of Energy (DOE), Office of Science, Advanced Scientific Computing Research (ASCR) program through the Scientific Discovery through Advanced Computing (SciDAC) Institute for LEarning-Accelerated Domain Science (LEADS), as well as DOE's ASCR program through grant DE-SC0025705. KL was supported through a grant from the National Laboratories of the Rockies.

\bibliographystyle{cas-model2-names}

\bibliography{references}

\counterwithin{equation}{section}
\counterwithin{table}{section}
\counterwithin{figure}{section}

\appendix

\section{Dataset Generation}
\label{sec:appendix_data_generation}

This appendix describes the two datasets generated for this study. They are the 2D Navier--Stokes cylinder flow and the Euler--Bernoulli beam. The cylinder-flow geometry and sampling region follow the Navier--Stokes example of Messenger and Bortz~\cite[Appendix~B.8]{messenger2021weak}. We generate the flow data using COMSOL. The KS and PM datasets are taken unchanged from the public WSINDy repository~\cite{messenger2021weak}.

\subsection{2D Navier--Stokes: Flow past a Cylinder}
\label{sec:appendix_ns_setup}

The flow obeys the incompressible Navier--Stokes equations,
\begin{equation}
\label{eq:ns_primitive}
\rho\big(\partial_t \vvec + (\vvec\cdot\nabla)\vvec\big) = -\nabla p + \mu\,\nabla^2\vvec,
\qquad \nabla\cdot\vvec=0.
\end{equation}
Here $\vvec=(u,v)$ is velocity, and $p$ is pressure. We solve \eqref{eq:ns_primitive} using the laminar-flow interface of COMSOL Multiphysics~6.1. Taking the curl and using $\nabla\cdot\vvec=0$ gives the scalar equation in $\omega=\partial_x v-\partial_y u$. We non-dimensionalize it with characteristic length $D$ and speed $U$. WSINDy targets the resulting equation:
\begin{equation}
\label{eq:ns_vorticity}
\partial_t\omega = -(\omega u)_x-(\omega v)_y + \frac{1}{\mathrm{Re}}\,(\omega_{xx}+\omega_{yy}),
\qquad \mathrm{Re}=\frac{\rho U D}{\mu},
\end{equation}
so the true diffusion coefficient is $1/\mathrm{Re}=0.01$ at $\mathrm{Re}=100$. Because the simulation takes $U=1\,\mathrm{m/s}$ and $D=1\,\mathrm{m}$, the exported fields coincide numerically with their non-dimensional form, and WSINDy reads this coefficient directly.

\paragraph{Geometry and Boundary Conditions.}
The domain is a $9\,\mathrm{m}\times4\,\mathrm{m}$ rectangle with $x\in[-1,8]$ and $y\in[-2,2]$. A circular cylinder of diameter $D=1\,\mathrm{m}$ is centered at the origin. The left boundary is a velocity inlet and the right boundary a zero-pressure outlet. The top and bottom boundaries and the cylinder surface are no-slip walls. To avoid an impulsive start, the inlet speed is ramped smoothly:
\begin{equation}
\label{eq:ns_inlet}
U_{\mathrm{in}}(t) =
\begin{cases}
\dfrac{U}{2}\big[1-\cos(\pi t/\Tstart)\big], & t<\Tstart,\\[2pt]
U, & t\ge \Tstart.
\end{cases}
\end{equation}
Here $U=1\,\mathrm{m/s}$ is the free-stream speed, and $\Tstart=4\,\mathrm{s}$ is the startup time. The fluid density is $\rho=1\,\mathrm{kg/m^3}$, and its dynamic viscosity is $\mu=0.01\,\mathrm{Pa\,s}$. These values give $\mathrm{Re}=100$, a regime with periodic K\'arm\'an vortex shedding behind the cylinder.

\paragraph{Discretization and Solver.}
We discretize the fluid domain on an unstructured triangular mesh using continuous quadratic elements for velocity and continuous linear elements for pressure ($P_2$--$P_1$). We use COMSOL's consistent streamline and crosswind diffusion stabilization with isotropic artificial diffusion disabled. The maximum and minimum element size settings are $0.03\,\mathrm{m}$ and $0.0299\,\mathrm{m}$. Equation~\eqref{eq:ns_primitive} is advanced using an adaptive backward differentiation formula of order at most two with a maximum time step of $0.01\,\mathrm{s}$. With COMSOL's strict time-stepping option, the solver ends a time step at each requested output time. The linear systems are solved with PARDISO in a fully coupled formulation. The relative tolerance is $5\times10^{-3}$. The simulation runs to $t=100\,\mathrm{s}$.

\paragraph{Data Extraction.}
We sample the velocity and vorticity fields over $t\in[80,100]\,\mathrm{s}$. The sampling interval is $\Delta t=0.02\,\mathrm{s}$, giving $1001$ snapshots. We evaluate the velocity and vorticity fields on a uniform Cartesian grid using COMSOL's finite-element representation. The grid spacing is $\Delta x=\Delta y=0.02\,\mathrm{m}$. The sampled subdomain is $x\in[1,7.5]$, $y\in[-1.5,1.5]$. This $6.5\,\mathrm{m}\times3\,\mathrm{m}$ rectangle lies entirely downstream of the cylinder and contains $326\times151$ grid points. This uniform grid enables the FFT-based weak form in Section~\ref{sec:tb_weakform}. We retain $\omega$, $u$, and $v$. The dataset therefore has size $\nvar\times N_1\times N_2\times N_t=3\times326\times151\times1001$, as listed in Table~\ref{tab:pde_verification}.

At $\mathrm{NR}=0$, Offline WSINDy estimates both diffusion coefficients to within $0.1\%$ of their common true value of $0.01$. The final OLS fit estimates the coefficients separately, so a small residual in the discrete weak form of~\eqref{eq:ns_vorticity} can affect them differently.

\subsection{Euler--Bernoulli Beam}
\label{sec:appendix_eb_setup}
The beam dataset is generated analytically so that it satisfies the governing equation exactly. The displacement $u(x,t)$ is measured perpendicular to the undeformed beam axis. It obeys
\begin{equation}
\label{eq:eb_pde}
\partial_{tt} u = -\alpha\,\partial_{xxxx} u,
\qquad \alpha = EI/(\rho A) = 10.
\end{equation}
The domain is $x\in[0,L]$ with $L=1\,\mathrm{m}$. We impose simply supported conditions at both ends, so $u=\partial_{xx}u=0$. The associated eigenfunctions are $\sin(m_i\pi x/L)$, where $m_i$ is the mode number of the $i$-th term. Superposing them with time-harmonic factors gives
\begin{equation}
\label{eq:eb_solution}
u(x,t) = \sum_{i} a_i\,\sin\!\Big(\frac{m_i\pi x}{L}\Big)\cos(\omega_i t),
\qquad
\omega_i = \sqrt{\alpha}\,\Big(\frac{m_i\pi}{L}\Big)^{2}.
\end{equation}
Each term satisfies \eqref{eq:eb_pde} exactly; by linearity, so does their sum. The identification experiments in Section~\ref{sec:results_identification} use three modes $m_i\in\{1,2,3\}$ with corresponding amplitudes $a_i\in\{0.05,0.02,0.005\}$. The higher modes are deliberately weaker. The sketch-dimension study in Section~\ref{sec:results_offset_scaling} uses $m_i=i$ and $a_i=0.05\,i^{-0.8}$ for $i=1,\dots,6$. The base grid contains $N_x=2001$ spatial points and $N_t=1001$ sampling times over $t\in[0,0.2]\,\mathrm{s}$. The spacings are $\Delta x=5\times10^{-4}\,\mathrm{m}$ and $\Delta t=2\times10^{-4}\,\mathrm{s}$. The resulting data tensor has size $1\times2001\times1\times1001$, as listed in Table~\ref{tab:pde_verification}. Its dynamics satisfy $u_{tt}=-10\,u_{xxxx}$. The sketch-dimension study also uses $N_x\in\{4001,8001,16001\}$ at the same $N_t$.

\section{Detailed Memory Requirements}
\label{sec:appendix_memory_breakdown}

\begin{table}[pos=!htbp]
\centering
\caption{Detailed memory requirements for Streaming WSINDy applied to the Euler--Bernoulli Beam equation. Values are numbers of double-precision entries.}
\label{tab:streaming_memory_breakdown_eb_transposed}
\begin{tabular*}{\textwidth}{@{\extracolsep{\fill}} c l r r r r r @{}}
\toprule
& & \multicolumn{5}{c}{\textbf{Sketch Dimension ($k$)}} \\ \cmidrule(l){3-7}
\textbf{Category} & \textbf{Memory component (complexity)} & \textbf{5} & \textbf{10} & \textbf{20} & \textbf{50} & \textbf{100} \\ \midrule
\multirow{4}{*}{\textbf{\shortstack{Transient\\Memory}}}
& \begin{tabular}{@{}l@{}}(1) Raw snapshot $\uvec(\cdot,t_l)$ \\ \hspace{1em}($N_x$)\end{tabular} & 2{,}001 & 2{,}001 & 2{,}001 & 2{,}001 & 2{,}001 \\
& \begin{tabular}{@{}l@{}}(2) Spatial block $\check{\T}_l$ (with $\check{\uvec}_l$) \\ \hspace{1em}($K_x(\Nlib+1)$)\end{tabular} & 5{,}213 & 5{,}213 & 5{,}213 & 5{,}213 & 5{,}213 \\
& \begin{tabular}{@{}l@{}}(3) Regenerated sketch row $\Smat_{h,:}$ \\ \hspace{1em}($1\times K_x$)\end{tabular} & 401 & 401 & 401 & 401 & 401 \\
& \begin{tabular}{@{}l@{}}(4) Sketched block $\Smat\check{\T}_l$ (with $\Smat\check{\uvec}_l$) \\ \hspace{1em}($k(\Nlib+1)$)\end{tabular} & 65 & 130 & 260 & 650 & 1{,}300 \\ \midrule
\multirow{2}{*}{\textbf{\shortstack{Persistent\\Memory}}}
& \begin{tabular}{@{}l@{}}(5) Sketched histories $\mathcal{H}_{\T}$ and $\mathcal{H}_u$ \\ \hspace{1em}($k\times N_t\times(\Nlib+1)$)\end{tabular} & 65{,}065 & 130{,}130 & 260{,}260 & 650{,}650 & 1{,}301{,}300 \\
& \begin{tabular}{@{}l@{}}(6) Running power sums $P^{(m)}_{2},P^{(m)}_{2\beta}$ \\ \hspace{1em}($2\nvar$)\end{tabular} & 2 & 2 & 2 & 2 & 2 \\ \midrule
\multicolumn{2}{l}{\textbf{Total Memory Requirement}} & \textbf{72{,}747} & \textbf{137{,}877} & \textbf{268{,}137} & \textbf{658{,}917} & \textbf{1{,}310{,}217} \\ \bottomrule
\end{tabular*}
\end{table}
 
\begin{table}[pos=!htbp]
\centering
\caption{Detailed memory requirements for Streaming WSINDy applied to the Kuramoto--Sivashinsky equation. Values are numbers of double-precision entries.}
\label{tab:streaming_memory_breakdown_ks}
\begin{tabular*}{\textwidth}{@{\extracolsep{\fill}} c l r r r @{}}
\toprule
& & \multicolumn{3}{c}{\textbf{Sketch Dimension ($k$)}} \\ \cmidrule(l){3-5}
\textbf{Category} & \textbf{Memory component (complexity)} & \textbf{2} & \textbf{5} & \textbf{10} \\ \midrule
\multirow{4}{*}{\textbf{\shortstack{Transient\\Memory}}}
& \begin{tabular}{@{}l@{}}(1) Raw snapshot $\uvec(\cdot,t_l)$ \\ \hspace{1em}($N_x$)\end{tabular} & 256 & 256 & 256 \\
& \begin{tabular}{@{}l@{}}(2) Spatial block $\check{\T}_l$ (with $\check{\uvec}_l$) \\ \hspace{1em}($K_x(\Nlib+1)$)\end{tabular} & 798 & 798 & 798 \\
& \begin{tabular}{@{}l@{}}(3) Regenerated sketch row $\Smat_{h,:}$ \\ \hspace{1em}($1\times K_x$)\end{tabular} & 42 & 42 & 42 \\
& \begin{tabular}{@{}l@{}}(4) Sketched block $\Smat\check{\T}_l$ (with $\Smat\check{\uvec}_l$) \\ \hspace{1em}($k(\Nlib+1)$)\end{tabular} & 38 & 95 & 190 \\ \midrule
\multirow{2}{*}{\textbf{\shortstack{Persistent\\Memory}}}
& \begin{tabular}{@{}l@{}}(5) Sketched histories $\mathcal{H}_{\T}$ and $\mathcal{H}_u$ \\ \hspace{1em}($k\times N_t\times(\Nlib+1)$)\end{tabular} & 11{,}438 & 28{,}595 & 57{,}190 \\
& \begin{tabular}{@{}l@{}}(6) Running power sums $P^{(m)}_{2},P^{(m)}_{2\beta}$ \\ \hspace{1em}($2\nvar$)\end{tabular} & 2 & 2 & 2 \\ \midrule
\multicolumn{2}{l}{\textbf{Total Memory Requirement}} & \textbf{12{,}574} & \textbf{29{,}788} & \textbf{58{,}478} \\ \bottomrule
\end{tabular*}
\end{table}
 
\begin{table}[pos=!htbp]
\centering
\caption{Detailed memory requirements for Streaming WSINDy applied to the Anisotropic Porous Medium equation. Values are numbers of double-precision entries.}
\label{tab:streaming_memory_breakdown_porous}
\begin{tabular*}{\textwidth}{@{\extracolsep{\fill}} c l r r r @{}}
\toprule
& & \multicolumn{3}{c}{\textbf{Sketch Dimension ($k$)}} \\ \cmidrule(l){3-5}
\textbf{Category} & \textbf{Memory component (complexity)} & \textbf{20} & \textbf{50} & \textbf{100} \\ \midrule
\multirow{4}{*}{\textbf{\shortstack{Transient\\Memory}}}
& \begin{tabular}{@{}l@{}}(1) Raw snapshot $\uvec(\cdot,t_l)$ \\ \hspace{1em}($N_x$)\end{tabular} & 40{,}000 & 40{,}000 & 40{,}000 \\
& \begin{tabular}{@{}l@{}}(2) Spatial block $\check{\T}_l$ (with $\check{\uvec}_l$) \\ \hspace{1em}($K_x(\Nlib+1)$)\end{tabular} & 12{,}544 & 12{,}544 & 12{,}544 \\
& \begin{tabular}{@{}l@{}}(3) Regenerated sketch row $\Smat_{h,:}$ \\ \hspace{1em}($1\times K_x$)\end{tabular} & 256 & 256 & 256 \\
& \begin{tabular}{@{}l@{}}(4) Sketched block $\Smat\check{\T}_l$ (with $\Smat\check{\uvec}_l$) \\ \hspace{1em}($k(\Nlib+1)$)\end{tabular} & 980 & 2{,}450 & 4{,}900 \\ \midrule
\multirow{2}{*}{\textbf{\shortstack{Persistent\\Memory}}}
& \begin{tabular}{@{}l@{}}(5) Sketched histories $\mathcal{H}_{\T}$ and $\mathcal{H}_u$ \\ \hspace{1em}($k\times N_t\times(\Nlib+1)$)\end{tabular} & 125{,}440 & 313{,}600 & 627{,}200 \\
& \begin{tabular}{@{}l@{}}(6) Running power sums $P^{(m)}_{2},P^{(m)}_{2\beta}$ \\ \hspace{1em}($2\nvar$)\end{tabular} & 2 & 2 & 2 \\ \midrule
\multicolumn{2}{l}{\textbf{Total Memory Requirement}} & \textbf{179{,}222} & \textbf{368{,}852} & \textbf{684{,}902} \\ \bottomrule
\end{tabular*}
\end{table}
 
\begin{table}[pos=!htbp]
\centering
\caption{Detailed memory requirements for Streaming WSINDy applied to the 2D Navier--Stokes equation. Values are numbers of double-precision entries.}
\label{tab:streaming_memory_breakdown_ns}
\begin{tabular*}{\textwidth}{@{\extracolsep{\fill}} c l r r r r @{}}
\toprule
& & \multicolumn{4}{c}{\textbf{Sketch Dimension ($k$)}} \\ \cmidrule(l){3-6}
\textbf{Category} & \textbf{Memory component (complexity)} & \textbf{10} & \textbf{20} & \textbf{50} & \textbf{100} \\ \midrule
\multirow{4}{*}{\textbf{\shortstack{Transient\\Memory}}}
& \begin{tabular}{@{}l@{}}(1) Raw snapshot $\uvec(\cdot,t_l)$ \\ \hspace{1em}($\nvar\times N_x$)\end{tabular} & 147{,}678 & 147{,}678 & 147{,}678 & 147{,}678 \\
& \begin{tabular}{@{}l@{}}(2) Spatial block $\check{\T}_l$ (with $\check{\uvec}_l$) \\ \hspace{1em}($K_x(\Nlib+1)$)\end{tabular} & 72{,}600 & 72{,}600 & 72{,}600 & 72{,}600 \\
& \begin{tabular}{@{}l@{}}(3) Regenerated sketch row $\Smat_{h,:}$ \\ \hspace{1em}($1\times K_x$)\end{tabular} & 1{,}452 & 1{,}452 & 1{,}452 & 1{,}452 \\
& \begin{tabular}{@{}l@{}}(4) Sketched block $\Smat\check{\T}_l$ (with $\Smat\check{\uvec}_l$) \\ \hspace{1em}($k(\Nlib+1)$)\end{tabular} & 500 & 1{,}000 & 2{,}500 & 5{,}000 \\ \midrule
\multirow{2}{*}{\textbf{\shortstack{Persistent\\Memory}}}
& \begin{tabular}{@{}l@{}}(5) Sketched histories $\mathcal{H}_{\T}$ and $\mathcal{H}_u$ \\ \hspace{1em}($k\times N_t\times(\Nlib+1)$)\end{tabular} & 500{,}500 & 1{,}001{,}000 & 2{,}502{,}500 & 5{,}005{,}000 \\
& \begin{tabular}{@{}l@{}}(6) Running power sums $P^{(m)}_{2},P^{(m)}_{2\beta}$ \\ \hspace{1em}($2\nvar$)\end{tabular} & 6 & 6 & 6 & 6 \\ \midrule
\multicolumn{2}{l}{\textbf{Total Memory Requirement}} & \textbf{722{,}736} & \textbf{1{,}223{,}736} & \textbf{2{,}726{,}736} & \textbf{5{,}231{,}736} \\ \bottomrule
\end{tabular*}
\end{table}

\FloatBarrier

\section{Coefficient Recovery Results}
\label{sec:appendix_coefficient_recovery}

\begin{table}[pos=!htbp]
\centering
\caption{Mean recovered coefficients over 18 realizations for the Euler--Bernoulli beam using Offline, Streaming, and Online WSINDy. NR ranges from $0.0$ to $1.0$ in steps of $0.1$.}
\label{tab:eb_recovery_coeffs_app}
\resizebox{\textwidth}{!}{
\begin{tabular}{clccccccccccc}
\toprule
 & & \multicolumn{11}{c}{\textbf{Noise Ratio}} \\ \cmidrule(lr){3-13}
\textbf{Term} & \textbf{Method} & \textbf{0.0} & \textbf{0.1} & \textbf{0.2} & \textbf{0.3} & \textbf{0.4} & \textbf{0.5} & \textbf{0.6} & \textbf{0.7} & \textbf{0.8} & \textbf{0.9} & \textbf{1.0} \\ \midrule
\multirow{11}{*}{$-10.0u_{xxxx}$} 
& Offline & -10.0000 & -10.0037 & -9.9497 & -9.9842 & -9.9000 & -9.9804 & -9.8648 & -9.8233 & -9.6693 & -9.6079 & -9.4339 \\
& Streaming ($k=5$) & -10.0000 & -10.0086 & -9.9427 & -9.9679 & -9.8708 & -10.0299 & -9.9044 & -9.7998 & -9.6942 & -9.5613 & -9.4135 \\
& Streaming ($k=10$) & -10.0000 & -10.0102 & -9.9609 & -10.0028 & -9.8756 & -9.9664 & -9.8400 & -9.8347 & -9.7036 & -9.5420 & -9.4942 \\
& Streaming ($k=20$) & -10.0000 & -10.0000 & -9.9554 & -9.9853 & -9.9024 & -9.9768 & -9.8482 & -9.8129 & -9.6650 & -9.5962 & -9.4039 \\
& Streaming ($k=50$) & -10.0000 & -10.0005 & -9.9452 & -9.9816 & -9.9034 & -9.9883 & -9.8748 & -9.8352 & -9.6656 & -9.6203 & -9.4190 \\
& Streaming ($k=100$) & -10.0000 & -10.0034 & -9.9496 & -9.9834 & -9.9008 & -9.9746 & -9.8494 & -9.8223 & -9.6629 & -9.6117 & -9.4438 \\
& Online ($\Kmem=36$) & -10.0000 & -9.6164 & -10.8690 & -8.7827 & -8.3746 & -9.9309 & -8.5509 & -9.4682 & -11.4426 & -8.6325 & -9.2997 \\
& Online ($\Kmem=68$) & -10.0000 & -10.0312 & -9.5070 & -9.8005 & -9.0474 & -10.5468 & -8.9842 & -8.5575 & -9.9225 & -8.2049 & -7.2391 \\
& Online ($\Kmem=134$) & -10.0000 & -9.9623 & -9.9252 & -9.1135 & -9.6367 & -9.7562 & -9.2615 & -9.1413 & -8.2234 & -8.2068 & -7.8042 \\
& Online ($\Kmem=329$) & -10.0000 & -10.0245 & -10.0567 & -10.0941 & -9.8952 & -10.1270 & -9.9654 & -9.8152 & -9.7688 & -9.5396 & -9.6708 \\
& Online ($\Kmem=654$) & -10.0000 & -10.0026 & -10.0006 & -9.9325 & -9.8929 & -9.8773 & -9.8891 & -9.8054 & -9.8113 & -9.5340 & -9.6344 \\ \bottomrule
\end{tabular}
}
\end{table}

\begin{table}[pos=!htbp]
\centering
\caption{Mean recovered coefficients over 18 realizations for the Kuramoto--Sivashinsky equation using Offline, Streaming, and Online WSINDy. NR ranges from $0.0$ to $1.0$ in steps of $0.1$.}
\label{tab:ks_recovery_coeffs_app}
\resizebox{\textwidth}{!}{
\begin{tabular}{clccccccccccc}
\toprule
 & & \multicolumn{11}{c}{\textbf{Noise Ratio}} \\ \cmidrule(lr){3-13}
\textbf{Term} & \textbf{Method} & \textbf{0.0} & \textbf{0.1} & \textbf{0.2} & \textbf{0.3} & \textbf{0.4} & \textbf{0.5} & \textbf{0.6} & \textbf{0.7} & \textbf{0.8} & \textbf{0.9} & \textbf{1.0} \\ \midrule
\multirow{7}{*}{$-1.0u_{xx}$} 
& Offline & -1.0000 & -0.9956 & -0.9906 & -0.9723 & -0.9558 & -0.9320 & -0.9065 & -0.8733 & -0.8256 & -0.7850 & -0.7284 \\
& Streaming ($k=2$) & -1.0000 & -0.9979 & -0.9815 & -0.9910 & -0.9563 & -0.9356 & -0.8967 & -0.8231 & -0.7230 & -0.7196 & -0.6030 \\
& Streaming ($k=5$) & -1.0000 & -0.9958 & -0.9882 & -0.9750 & -0.9518 & -0.9312 & -0.9122 & -0.8673 & -0.7927 & -0.7683 & -0.6313 \\
& Streaming ($k=10$) & -1.0000 & -0.9936 & -0.9892 & -0.9668 & -0.9562 & -0.9340 & -0.8960 & -0.8891 & -0.8129 & -0.7887 & -0.7278 \\
& Online ($\Kmem=49$) & -1.0000 & -1.1036 & -1.1046 & -1.0098 & -0.9692 & -0.9436 & -0.9991 & -0.9290 & -0.8364 & -0.8190 & -0.7638 \\
& Online ($\Kmem=116$) & -1.0000 & -0.9963 & -0.9866 & -0.9765 & -0.9690 & -0.9335 & -0.8735 & -0.8438 & -0.7507 & -0.7854 & -0.7608 \\
& Online ($\Kmem=228$) & -1.0000 & -0.9964 & -0.9908 & -0.9905 & -0.9722 & -0.9742 & -0.9215 & -0.8760 & -0.8545 & -0.7919 & -0.7667 \\ \midrule
\multirow{7}{*}{$-1.0u_{xxxx}$} 
& Offline & -1.0000 & -0.9949 & -0.9904 & -0.9700 & -0.9548 & -0.9299 & -0.9045 & -0.8704 & -0.8200 & -0.7764 & -0.7169 \\
& Streaming ($k=2$) & -1.0000 & -0.9986 & -0.9835 & -0.9891 & -0.9591 & -0.9550 & -0.8777 & -0.9013 & -0.7094 & -0.6574 & -0.5532 \\
& Streaming ($k=5$) & -1.0000 & -0.9958 & -0.9864 & -0.9740 & -0.9444 & -0.9314 & -0.9127 & -0.8731 & -0.7760 & -0.7571 & -0.6007 \\
& Streaming ($k=10$) & -1.0000 & -0.9923 & -0.9890 & -0.9604 & -0.9532 & -0.9343 & -0.8911 & -0.8860 & -0.8091 & -0.7856 & -0.7228 \\
& Online ($\Kmem=49$) & -1.0000 & -1.1797 & -1.1958 & -1.0265 & -0.9990 & -0.9632 & -0.9865 & -0.9572 & -0.8245 & -0.8049 & -0.7108 \\
& Online ($\Kmem=116$) & -1.0000 & -0.9966 & -0.9856 & -0.9817 & -0.9750 & -0.9433 & -0.8656 & -0.8444 & -0.7252 & -0.8081 & -0.8016 \\
& Online ($\Kmem=228$) & -1.0000 & -0.9963 & -0.9911 & -0.9990 & -0.9858 & -1.0126 & -0.9401 & -0.9199 & -0.9472 & -0.8998 & -0.8756 \\ \midrule
\multirow{7}{*}{$-0.5(u^2)_x$} 
& Offline & -0.5000 & -0.4981 & -0.4958 & -0.4876 & -0.4798 & -0.4674 & -0.4530 & -0.4380 & -0.4173 & -0.3923 & -0.3696 \\
& Streaming ($k=2$) & -0.5000 & -0.4983 & -0.4900 & -0.4935 & -0.4765 & -0.4753 & -0.4666 & -0.4344 & -0.4288 & -0.3830 & -0.3674 \\
& Streaming ($k=5$) & -0.5000 & -0.4985 & -0.4958 & -0.4886 & -0.4772 & -0.4650 & -0.4513 & -0.4341 & -0.4053 & -0.3960 & -0.3768 \\
& Streaming ($k=10$) & -0.5000 & -0.4971 & -0.4953 & -0.4868 & -0.4816 & -0.4690 & -0.4499 & -0.4443 & -0.4160 & -0.3914 & -0.3852 \\
& Online ($\Kmem=49$) & -0.5000 & -0.5058 & -0.5074 & -0.4958 & -0.4821 & -0.4593 & -0.4533 & -0.4308 & -0.4304 & -0.4175 & -0.4046 \\
& Online ($\Kmem=116$) & -0.5000 & -0.4983 & -0.4939 & -0.4943 & -0.4871 & -0.4766 & -0.4631 & -0.4489 & -0.4363 & -0.4164 & -0.4033 \\
& Online ($\Kmem=228$) & -0.5000 & -0.4987 & -0.4961 & -0.4911 & -0.4845 & -0.4779 & -0.4629 & -0.4524 & -0.4385 & -0.4250 & -0.3992 \\ \bottomrule
\end{tabular}
}
\end{table}

\begin{table}[pos=!htbp]
\centering
\caption{Mean recovered coefficients over 18 realizations for the anisotropic porous medium equation using Offline, Streaming, and Online WSINDy. NR ranges from $0.0$ to $1.0$ in steps of $0.1$.}
\label{tab:porous_recovery_coeffs_app}
\resizebox{\textwidth}{!}{
\begin{tabular}{clccccccccccc}
\toprule
 & & \multicolumn{11}{c}{\textbf{Noise Ratio}} \\ \cmidrule(lr){3-13}
\textbf{Term} & \textbf{Method} & \textbf{0.0} & \textbf{0.1} & \textbf{0.2} & \textbf{0.3} & \textbf{0.4} & \textbf{0.5} & \textbf{0.6} & \textbf{0.7} & \textbf{0.8} & \textbf{0.9} & \textbf{1.0} \\ \midrule
\multirow{7}{*}{$1.0(u^2)_{yy}$} 
& Offline & 1.0000 & 1.0002 & 0.9996 & 0.9992 & 1.0015 & 0.9992 & 0.9992 & 0.9951 & 0.9939 & 0.9937 & 0.9927 \\
& Streaming ($k=20$) & 1.0000 & 1.0007 & 0.9999 & 0.9981 & 1.0023 & 0.9937 & 0.9965 & 1.0286 & 0.9589 & 0.9898 & 0.9575 \\
& Streaming ($k=50$) & 1.0000 & 1.0003 & 0.9993 & 0.9994 & 1.0019 & 0.9980 & 1.0014 & 0.9949 & 0.9904 & 0.9948 & 0.9953 \\
& Streaming ($k=100$) & 1.0000 & 1.0000 & 1.0001 & 0.9990 & 1.0015 & 0.9990 & 0.9975 & 0.9941 & 0.9920 & 0.9937 & 0.9900 \\
& Online ($\Kmem=4$) & 0.0000 & 0.0000 & 0.0000 & 0.0000 & 0.0000 & 0.0000 & 0.0000 & 0.0000 & 0.0000 & 0.0000 & 0.0000 \\
& Online ($\Kmem=9$) & 1.1133 & 1.0714 & 0.9291 & 0.8436 & 1.0155 & 1.0010 & 0.5232 & 0.6199 & 1.0720 & 0.9263 & 0.9928 \\
& Online ($\Kmem=17$) & 1.0232 & 1.0859 & 0.9158 & 0.8600 & 1.1286 & 1.2032 & 1.0023 & 1.0187 & 0.9536 & 0.8720 & 1.0295 \\ \midrule
\multirow{7}{*}{$-0.8(u^2)_{xy}$} 
& Offline & -0.8000 & -0.8000 & -0.7997 & -0.7998 & -0.8017 & -0.7987 & -0.7969 & -0.7950 & -0.7941 & -0.7940 & -0.7896 \\
& Streaming ($k=20$) & -0.8000 & -0.8004 & -0.8005 & -0.7989 & -0.8010 & -0.7303 & -0.7428 & -0.7814 & -0.7090 & -0.7489 & -0.7500 \\
& Streaming ($k=50$) & -0.8000 & -0.8001 & -0.8003 & -0.8005 & -0.8017 & -0.7985 & -0.7990 & -0.7939 & -0.7908 & -0.7943 & -0.7908 \\
& Streaming ($k=100$) & -0.8000 & -0.7999 & -0.7996 & -0.7993 & -0.8025 & -0.7990 & -0.7964 & -0.7951 & -0.7938 & -0.7945 & -0.7864 \\
& Online ($\Kmem=4$) & 0.0000 & 0.0000 & 0.0000 & 0.0000 & 0.0000 & 0.0000 & 0.0000 & 0.0000 & 0.0000 & 0.0000 & 0.0000 \\
& Online ($\Kmem=9$) & -0.8730 & -1.3615 & -1.6316 & -0.7704 & -0.4632 & -1.0394 & -0.4011 & -2.5617 & -2.3380 & -2.2946 & -0.7727 \\
& Online ($\Kmem=17$) & -0.8081 & -0.8018 & -0.8865 & -1.3849 & -1.4768 & -1.3977 & -1.4588 & -1.2525 & -1.3902 & -0.3160 & -1.2013 \\ \midrule
\multirow{7}{*}{$0.3(u^2)_{xx}$} 
& Offline & 0.3000 & 0.2999 & 0.3000 & 0.3002 & 0.3002 & 0.2995 & 0.2991 & 0.2989 & 0.2991 & 0.2989 & 0.2977 \\
& Streaming ($k=20$) & 0.3000 & 0.3000 & 0.3001 & 0.2999 & 0.2994 & 0.2668 & 0.2818 & 0.2654 & 0.2969 & 0.2972 & 0.2803 \\
& Streaming ($k=50$) & 0.3000 & 0.2999 & 0.3004 & 0.3003 & 0.3004 & 0.2997 & 0.2994 & 0.2982 & 0.2988 & 0.2987 & 0.2979 \\
& Streaming ($k=100$) & 0.3000 & 0.2999 & 0.3000 & 0.3000 & 0.3006 & 0.2996 & 0.2991 & 0.2988 & 0.2997 & 0.2994 & 0.2969 \\
& Online ($\Kmem=4$) & 0.0000 & 0.0000 & 0.0000 & 0.0000 & 0.0000 & 0.0000 & 0.0000 & 0.0000 & 0.0000 & 0.0000 & 0.0000 \\
& Online ($\Kmem=9$) & 0.3326 & 0.2817 & 0.1902 & 0.2037 & 0.3851 & 0.4347 & 0.1744 & 0.4357 & 0.4059 & 0.4103 & 0.0422 \\
& Online ($\Kmem=17$) & 0.3061 & 0.3268 & 0.3027 & 0.2862 & 0.4040 & 0.3949 & 0.2975 & 0.3155 & 0.2610 & 0.2577 & 0.3521 \\ \bottomrule
\end{tabular}
}
\end{table}

\begin{table}[pos=!htbp]
\centering
\caption{Mean recovered coefficients over 18 realizations for the 2D Navier--Stokes equation using Offline, Streaming, and Online WSINDy. NR ranges from $0.0$ to $1.0$ in steps of $0.1$.}
\label{tab:ns_recovery_results_full_updated}
\resizebox{\textwidth}{!}{
\begin{tabular}{clccccccccccc}
\toprule
 & & \multicolumn{11}{c}{\textbf{Noise Ratio}} \\ \cmidrule(lr){3-13}
\textbf{Term} & \textbf{Method} & \textbf{0.0} & \textbf{0.1} & \textbf{0.2} & \textbf{0.3} & \textbf{0.4} & \textbf{0.5} & \textbf{0.6} & \textbf{0.7} & \textbf{0.8} & \textbf{0.9} & \textbf{1.0} \\ \midrule
\multirow{9}{*}{$0.01\omega_{xx}$} 
& Offline & 0.0100 & 0.0100 & 0.0100 & 0.0100 & 0.0100 & 0.0100 & 0.0100 & 0.0088 & 0.0044 & 0.0027 & 0.0000 \\
& Streaming ($k=10$) & 0.0100 & 0.0100 & 0.0088 & 0.0094 & 0.0066 & 0.0050 & 0.0034 & 0.0005 & 0.0000 & 0.0000 & 0.0000 \\
& Streaming ($k=20$) & 0.0100 & 0.0100 & 0.0100 & 0.0094 & 0.0089 & 0.0078 & 0.0055 & 0.0017 & 0.0021 & 0.0006 & 0.0006 \\
& Streaming ($k=50$) & 0.0100 & 0.0100 & 0.0100 & 0.0095 & 0.0100 & 0.0100 & 0.0072 & 0.0045 & 0.0017 & 0.0005 & 0.0000 \\
& Streaming ($k=100$) & 0.0100 & 0.0100 & 0.0100 & 0.0100 & 0.0100 & 0.0100 & 0.0083 & 0.0072 & 0.0033 & 0.0005 & 0.0000 \\
& Online ($\Kmem=5$) & 0.0000 & 0.0000 & 0.0000 & 0.0000 & 0.0000 & 0.0000 & 0.0000 & 0.0000 & 0.0000 & 0.0000 & 0.0000 \\
& Online ($\Kmem=8$) & 0.0000 & 0.0032 & 0.0000 & 0.0144 & 0.0073 & 0.0077 & 0.0061 & 0.0058 & 0.0000 & 0.0000 & 0.0034 \\
& Online ($\Kmem=18$) & 0.0000 & 0.0000 & 0.0000 & 0.0000 & 0.0031 & 0.0019 & 0.0000 & 0.0000 & 0.0000 & 0.0000 & 0.0000 \\
& Online ($\Kmem=35$) & 0.0000 & 0.0000 & 0.0000 & 0.0000 & 0.0000 & 0.0000 & 0.0000 & 0.0000 & 0.0000 & 0.0000 & 0.0000 \\ \midrule
\multirow{9}{*}{$0.01\omega_{yy}$} 
& Offline & 0.0100 & 0.0100 & 0.0100 & 0.0100 & 0.0100 & 0.0100 & 0.0100 & 0.0103 & 0.0052 & 0.0029 & 0.0000 \\
& Streaming ($k=10$) & 0.0100 & 0.0100 & 0.0102 & 0.0095 & 0.0087 & 0.0057 & 0.0033 & 0.0012 & 0.0000 & 0.0000 & 0.0000 \\
& Streaming ($k=20$) & 0.0100 & 0.0100 & 0.0100 & 0.0101 & 0.0095 & 0.0085 & 0.0068 & 0.0017 & 0.0030 & 0.0006 & 0.0006 \\
& Streaming ($k=50$) & 0.0100 & 0.0100 & 0.0100 & 0.0101 & 0.0100 & 0.0100 & 0.0079 & 0.0051 & 0.0017 & 0.0012 & 0.0007 \\
& Streaming ($k=100$) & 0.0100 & 0.0100 & 0.0100 & 0.0100 & 0.0100 & 0.0100 & 0.0089 & 0.0080 & 0.0040 & 0.0013 & 0.0000 \\
& Online ($\Kmem=5$) & 0.0000 & 0.0000 & 0.0000 & 0.0000 & 0.0000 & 0.0000 & 0.0000 & 0.0000 & 0.0000 & 0.0000 & 0.0000 \\
& Online ($\Kmem=8$) & 0.0000 & 0.0000 & 0.0000 & 0.0000 & 0.0000 & 0.0015 & 0.0000 & 0.0034 & 0.0012 & 0.0028 & 0.0061 \\
& Online ($\Kmem=18$) & 0.0000 & 0.0000 & 0.0000 & 0.0000 & 0.0000 & 0.0000 & 0.0000 & 0.0000 & 0.0000 & 0.0000 & 0.0000 \\
& Online ($\Kmem=35$) & 0.0000 & 0.0000 & 0.0000 & 0.0000 & 0.0000 & 0.0000 & 0.0000 & 0.0000 & 0.0000 & 0.0000 & 0.0000 \\ \midrule
\multirow{9}{*}{$-1.0(\omega u)_x$} 
& Offline & -0.9998 & -0.9998 & -0.9997 & -0.9997 & -0.9996 & -0.9995 & -0.9992 & -0.9935 & -0.9915 & -0.9921 & -0.9956 \\
& Streaming ($k=10$) & -0.9998 & -0.9998 & -0.9998 & -0.9996 & -0.9987 & -0.9966 & -0.9963 & -0.9962 & -0.9952 & -0.9931 & -0.9970 \\
& Streaming ($k=20$) & -0.9998 & -0.9998 & -0.9997 & -1.0000 & -0.9996 & -0.9969 & -0.9975 & -0.9946 & -0.9953 & -0.9939 & -0.9961 \\
& Streaming ($k=50$) & -0.9998 & -0.9998 & -0.9997 & -0.9999 & -0.9996 & -0.9996 & -0.9966 & -0.9952 & -0.9948 & -0.9940 & -0.9933 \\
& Streaming ($k=100$) & -0.9998 & -0.9998 & -0.9997 & -0.9997 & -0.9996 & -0.9996 & -0.9987 & -0.9942 & -0.9945 & -0.9919 & -0.9953 \\
& Online ($\Kmem=5$) & 0.0000 & 0.0000 & 0.0000 & 0.0000 & 0.0000 & 0.0000 & 0.0000 & 0.0000 & 0.0000 & 0.0000 & 0.0000 \\
& Online ($\Kmem=8$) & -0.9976 & -1.0171 & -1.0433 & -1.0647 & -1.0693 & -1.0510 & -0.9650 & -0.7928 & -0.8267 & -0.7049 & -0.7669 \\
& Online ($\Kmem=18$) & -0.9974 & -1.0264 & -1.0635 & -1.0208 & -1.0693 & -1.0579 & -1.0580 & -0.9728 & -0.9353 & -1.0280 & -0.9896 \\
& Online ($\Kmem=35$) & -0.9972 & -1.0036 & -1.0260 & -1.0412 & -1.0582 & -1.0699 & -1.0479 & -1.0490 & -0.9973 & -1.0062 & -0.9895 \\ \midrule
\multirow{9}{*}{$-1.0(\omega v)_y$} 
& Offline & -0.9998 & -0.9999 & -0.9997 & -0.9996 & -0.9994 & -0.9996 & -0.9991 & -0.9931 & -0.9619 & -0.9532 & -0.9434 \\
& Streaming ($k=10$) & -0.9998 & -0.9999 & -0.9974 & -0.9950 & -0.9823 & -0.9707 & -0.9608 & -0.9400 & -0.9310 & -0.9328 & -0.9446 \\
& Streaming ($k=20$) & -0.9998 & -1.0000 & -0.9996 & -0.9989 & -0.9941 & -0.9876 & -0.9747 & -0.9457 & -0.9511 & -0.9423 & -0.9518 \\
& Streaming ($k=50$) & -0.9998 & -1.0000 & -0.9996 & -0.9981 & -0.9992 & -1.0005 & -0.9821 & -0.9624 & -0.9508 & -0.9406 & -0.9418 \\
& Streaming ($k=100$) & -0.9998 & -0.9998 & -0.9997 & -0.9996 & -0.9995 & -0.9996 & -0.9902 & -0.9796 & -0.9602 & -0.9417 & -0.9419 \\
& Online ($\Kmem=5$) & 0.0000 & 0.0000 & 0.0000 & 0.0000 & 0.0000 & 0.0000 & 0.0000 & 0.0000 & 0.0000 & 0.0000 & 0.0000 \\
& Online ($\Kmem=8$) & -0.9308 & -0.9605 & -0.9647 & -0.9868 & -0.9930 & -0.9751 & -0.9533 & -0.9160 & -0.8943 & -0.8516 & -0.8280 \\
& Online ($\Kmem=18$) & -0.9319 & -0.9683 & -0.9850 & -0.9820 & -0.9865 & -0.9825 & -0.9714 & -0.9489 & -0.9319 & -0.9738 & -0.9466 \\
& Online ($\Kmem=35$) & -0.9331 & -0.9617 & -0.9689 & -0.9880 & -0.9953 & -1.0007 & -0.9665 & -0.9821 & -0.9423 & -0.9637 & -0.9422 \\ \bottomrule
\end{tabular}
}
\end{table}


\clearpage

\section{Derivation of the Sketch-Dimension Bound}
\label{sec:appendix_proof}

This appendix derives \eqref{eq:sketch_bound}. Section~\ref{sec:appendix_kron} uses the equivalence established in Section~\ref{sec:method_sketch_view} to formulate the sketched least squares problem and explain the role of the shared sketch. Section~\ref{sec:appendix_se} proves that $\Stil$ is an oblivious subspace embedding. The required number $k$ of rows per block has the same order as the row count of a dense Gaussian sketch. Section~\ref{sec:appendix_framework} reviews the two deterministic conditions of Drineas~et~al.~\cite{drineas2011faster} and verifies them for $\Stil$. Together, these conditions bound the error of the sketched least squares coefficients. The verification embeds $\col([\,\G\;\;\bvec\,])$, whose dimension is at most $d+1$. The min--max theorem gives \eqref{eq:cond8}, and polarization gives \eqref{eq:cond9}. Section~\ref{sec:appendix_dimension} derives a sufficient condition on $k$, stated as Theorem~\ref{thm:sketch_dim}. The analysis does not assume low spatial rank. The bound has no explicit dependence on $N_x$ or $N_t$.

\subsection{The Streaming Estimator Solves a Block-Diagonally Sketched Offline System}
\label{sec:appendix_kron}

Section~\ref{sec:method_sketch_view} establishes the equivalence between per-snapshot sketching and a block-diagonal sketch of the offline system. Equation~\eqref{eq:streaming_kron_identity} gives $\tilde{\G}=\Stil\G$ and $\tilde{\bvec}=\Stil\bvec$ for $\Stil=\Imat_{K_t}\otimes\Smat\in\R^{kK_t\times K_xK_t}$. The operator $\Stil$ therefore maps the offline residual to the residual of the streaming system for every coefficient vector $\w$. The analysis below studies the OLS solution of this compressed system. We denote this solution by $\wtil$. It provides the initial coefficient estimate for the MSTLS procedure of Section~\ref{sec:tb_mstls}. The coefficient bound below compares this solution with the offline least squares minimizer. The corresponding optimization problem is:
\begin{equation}
\label{eq:solved_system}
\begin{aligned}
\wtil
&= \argmin_{\w\in\R^{\Nlib}}
   \big\lVert\tilde{\G}\w-\tilde{\bvec}\big\rVert_2^2 \\
&= \argmin_{\w\in\R^{\Nlib}}
   \big\lVert\Stil(\G\w-\bvec)\big\rVert_2^2 .
\end{aligned}
\end{equation}

\begin{remark}[Why we reuse one sketch across snapshots]
\label{rem:shared-sketch}
Suppose snapshot $l$ uses a sketch $\Smat_l\in\R^{k\times K_x}$. For temporal query $j=1,\dots,K_t$, integration gives $\sum_{l=1}^{N_t}\Phi_{j,l}\Smat_l\check{\T}_l$. Let $\Smat'_j\in\R^{k\times K_x}$ sketch the assembled offline block. This gives $\Smat'_j\big(\sum_{l=1}^{N_t}\Phi_{j,l}\check{\T}_l\big)$. Equality for every input stack requires $\Smat_l=\Smat'_j$ whenever $\Phi_{j,l}\neq0$. From equation~\eqref{eq:bump}, $\Phi_{j,l}\ne0$ exactly when $|t_l-T_j|<m_t\Delta t$. Temporal blocks that share a snapshot with nonzero weights must use the same sketch. This equality propagates along any chain of such overlaps. The target imposes analogous constraints through $\Psimat$. For each temporal block, consider the snapshots with nonzero weights in $\Phimat$ or $\Psimat$. If every pair of blocks is linked through a chain of shared snapshots, all blocks must use the same sketch. Disconnected groups may use different sketches. The equivalent offline sketch is then $\operatorname{diag}(\Smat'_1,\dots,\Smat'_{K_t})$. Our construction sets $\Smat_l=\Smat'_j=\Smat$ for every $l$ and $j$. This makes the streamed library and target equal to their sketched offline counterparts. Independent per-snapshot sketches generally do not produce the repeated-block operator $\Stil=\Imat_{K_t}\otimes\Smat$. Theorem~\ref{thm:sketch_dim} therefore does not directly apply to independent per-snapshot sketches. The seed regeneration procedure of Section~\ref{sec:method_flow} allows the same sketch to be reused without storing the full matrix.
\end{remark}

\subsection{The Block-Diagonal Sketch Is an Oblivious Subspace Embedding}
\label{sec:appendix_se}

Throughout, $\Smat=\tfrac{1}{\sqrt{k}}\Rmat$ with $R_{iq}\overset{\text{i.i.d.}}{\sim}\mathcal{N}(0,1)$ as in \eqref{eq:sketch_def}, and $\bm{g}_i^{\top}\in\R^{1\times K_x}$ denotes the $i$-th row of $\Rmat$. We first establish concentration for a single fixed vector.

\begin{lemma}[Fixed-vector concentration]
\label{lem:fixed_vector}
Let $\bm{y}\in\R^{K_xK_t}$ be fixed independently of $\Smat$, and write its temporal blocks as $\bm{y}_j\in\R^{K_x}$. Form $\Ymat=[\,\bm{y}_1\ \cdots\ \bm{y}_{K_t}\,]\in\R^{K_x\times K_t}$. Then $\Fnorm{\Ymat}=\norm{\bm{y}}_2$, and
\begin{equation}
\label{eq:weighted_chisq}
\big\lVert\Stil\,\bm{y}\big\rVert_2^{2}
\;\overset{d}{=}\;
\sum_{i=1}^{k}\sum_{j=1}^{K_t}\frac{\lambda_j}{k}\,z_{ij}^{2},
\qquad
z_{ij}\overset{\text{i.i.d.}}{\sim}\mathcal{N}(0,1),
\end{equation}
where $\lambda_1,\dots,\lambda_{K_t}\ge0$ are the eigenvalues of $\Ymat^{\top}\Ymat$, with $\sum_j\lambda_j=\norm{\bm{y}}_2^{2}$. Here $\overset{d}{=}$ denotes equality in distribution. Consequently, for every $\varepsilon\in(0,1)$,
\begin{equation}
\label{eq:fixed_vector_tail}
\Pr\Big(\big|\,\norm{\Stil\bm{y}}_2^{2}-\norm{\bm{y}}_2^{2}\,\big|>\varepsilon\,\norm{\bm{y}}_2^{2}\Big)
\;\le\;2\exp\!\big(-k\,\varepsilon^{2}/16\big).
\end{equation}
\end{lemma}

\begin{proof}
The proof has four steps. Step~1 decomposes $\norm{\Stil\bm{y}}_2^{2}$ into contributions from the Gaussian sketch rows. Step~2 identifies each contribution as a weighted sum of independent $\chi^{2}$ variables and proves \eqref{eq:weighted_chisq}. Step~3 centers this sum and separates its upper and lower tails. Step~4 applies the Laurent--Massart tail bound with $\theta=k\varepsilon^{2}/16$.

\emph{Step 1. Decomposing the squared norm over temporal blocks.}
Because $\Stil=\Imat_{K_t}\otimes\Smat$ acts on each temporal block separately, and each summand $\bm{g}_i^{\top}\bm{y}_j$ is a scalar,
\begin{equation}
\label{eq:fv_blockwise}
\norm{\Stil\bm{y}}_2^{2}
=\sum_{j=1}^{K_t}\norm{\Smat\,\bm{y}_j}_2^{2}
=\frac{1}{k}\sum_{i=1}^{k}\sum_{j=1}^{K_t}\big(\bm{g}_i^{\top}\bm{y}_j\big)^{2}
=\frac{1}{k}\sum_{i=1}^{k}\norm{\Ymat^{\top}\bm{g}_i}_2^{2}.
\end{equation}
For each fixed $i$, the last equality collects the $K_t$ scalars $\bm{g}_i^\top\bm{y}_j$ into $\Ymat^\top\bm{g}_i\in\R^{K_t}$. The matrix $\Ymat$ accounts for the reuse of each sketch row across temporal blocks. The remaining sum is over the $k$ independent sketch rows.

\emph{Step 2. Identifying the distribution in \eqref{eq:weighted_chisq}.}
Fix a row index $i$ and set $\bm{h}_i:=\Ymat^{\top}\bm{g}_i\in\R^{K_t}$. As a fixed linear image of $\bm{g}_i\sim\mathcal{N}(\bm{0},\Imat_{K_x})$, the vector $\bm{h}_i$ is Gaussian with mean zero and covariance $\E\big[\Ymat^{\top}\bm{g}_i^{\vphantom{\top}}\bm{g}_i^{\top}\Ymat\big]=\Ymat^{\top}\Ymat$,
\begin{equation}
\label{eq:fv_hi}
\bm{h}_i\;\sim\;\mathcal{N}\big(\bm{0},\;\Ymat^{\top}\Ymat\big),
\qquad i=1,\dots,k \ \text{mutually independent}.
\end{equation}
Each $\bm{h}_i$ is a fixed function of the sketch row $\bm{g}_i$ alone. The independence of the sketch rows therefore implies the independence of $\bm{h}_1,\dots,\bm{h}_k$. The covariance matrix $\Ymat^\top\Ymat$ is symmetric positive semidefinite. Indeed, $\bm{v}^\top\Ymat^\top\Ymat\bm{v}=\norm{\Ymat\bm{v}}_2^2\ge0$ for every $\bm{v}$. Write $\Ymat^\top\Ymat=\Vmat\Lammat\Vmat^\top$, where $\Vmat$ is orthogonal and $\Lammat=\operatorname{diag}(\lambda_1,\dots,\lambda_{K_t})$ with $\lambda_j\ge0$. Then $\Vmat^\top\bm{h}_i\sim\mathcal{N}(\bm{0},\Lammat)$. Its components are jointly Gaussian with diagonal covariance and are therefore independent. They can be written as $\sqrt{\lambda_j}z_{ij}$ with independent standard normal variables $z_{ij}$. Orthogonality of $\Vmat$ gives
\begin{equation}
\label{eq:fv_quadform}
\norm{\Ymat^{\top}\bm{g}_i}_2^{2}
=\norm{\bm{h}_i}_2^{2}
=\norm{\Vmat^{\top}\bm{h}_i}_2^{2}
=\sum_{j=1}^{K_t}\lambda_j\,z_{ij}^{2}.
\end{equation}
Substituting \eqref{eq:fv_quadform} into \eqref{eq:fv_blockwise} gives \eqref{eq:weighted_chisq}. Its weights are the eigenvalues of $\Ymat^{\top}\Ymat$ divided by $k$. This representation places the temporal-block dependence in those weights. The spatial dimension $K_x$ no longer appears explicitly. The trace identity gives their sum:
\begin{equation}
\label{eq:fv_trace}
\sum_{j=1}^{K_t}\lambda_j
=\tr\big(\Ymat^{\top}\Ymat\big)
=\Fnorm{\Ymat}^{2}
=\sum_{j=1}^{K_t}\norm{\bm{y}_j}_2^{2}
=\norm{\bm{y}}_2^{2},
\end{equation}
which proves the first assertion of the lemma.

\emph{Step 3. Centering the weighted sum and separating its tails.}
If $\bm{y}=\bm{0}$, the event in \eqref{eq:fixed_vector_tail} is empty. For $\zeta\ne0$, replacing $\bm{y}$ by $\zeta\bm{y}$ multiplies both sides of the inequality defining the event in \eqref{eq:fixed_vector_tail} by $\zeta^2$. Dividing by this positive factor gives the same event. We may therefore normalize $\norm{\bm{y}}_2=1$. Equation~\eqref{eq:fv_trace} then gives $\sum_j\lambda_j=1$. Define the nonnegative weights
\begin{equation*}
a_{ij}:=\frac{\lambda_j}{k}\;\ge\;0,
\qquad
\sum_{i=1}^{k}\sum_{j=1}^{K_t}a_{ij}
=\sum_{i=1}^{k}\frac{1}{k}\sum_{j=1}^{K_t}\lambda_j
=1 ,
\end{equation*}
collected in the array $\bm{a}=(a_{ij})$. By \eqref{eq:weighted_chisq} and this normalization,
\begin{equation}
\label{eq:fv_Z}
\norm{\Stil\bm{y}}_2^{2}-1
\;\overset{d}{=}\;
\sum_{i=1}^{k}\sum_{j=1}^{K_t}a_{ij}\,z_{ij}^{2}-\sum_{i,j}a_{ij}
=\sum_{i=1}^{k}\sum_{j=1}^{K_t}a_{ij}\big(z_{ij}^{2}-1\big)
=:Z,
\end{equation}
a centered weighted-$\chi^{2}$ random variable, so the failure probability in \eqref{eq:fixed_vector_tail} equals $\Pr(|Z|>\varepsilon)$. The latter splits into two tails,
\begin{equation}
\label{eq:fv_split}
\Pr\big(|Z|>\varepsilon\big)
=\underbrace{\Pr\big(Z>\varepsilon\big)}_{\text{(i)}}
\;+\;
\underbrace{\Pr\big(Z<-\varepsilon\big)}_{\text{(ii)}},
\end{equation}
where equality holds because the two events are disjoint.

\emph{Step 4. Applying the Laurent--Massart bound.}
Let $\lamvec=(\lambda_1,\dots,\lambda_{K_t})^{\top}$ collect the normalized eigenvalues. The weights $a_{ij}=\lambda_j/k$ in \eqref{eq:fv_Z} satisfy
\begin{equation}
\label{eq:fv_norms}
\norm{\bm{a}}_2
=\Bigg(\sum_{i=1}^{k}\sum_{j=1}^{K_t}\frac{\lambda_j^{2}}{k^{2}}\Bigg)^{\!1/2}
=\frac{\norm{\lamvec}_2}{\sqrt{k}}
\;\le\;\frac{1}{\sqrt{k}},
\qquad
\norm{\bm{a}}_\infty
=\frac{\max_j\lambda_j}{k}
\;\le\;\frac{1}{k}.
\end{equation}
The upper bounds follow from $\lambda_j\ge0$ and $\sum_j\lambda_j=1$. These imply $\max_j\lambda_j\le1$ and $\norm{\lamvec}_2\le\norm{\lamvec}_1=1$. We apply the Laurent--Massart bound~\cite[Lemma~1]{laurent2000adaptive} for nonnegative weights. The dense Gaussian analysis in~\cite{woodruff2014sketching} uses its unweighted special case. For every $\theta>0$, it gives
\begin{equation}
\label{eq:fv_LM}
\Pr\Big(Z\ge 2\norm{\bm{a}}_2\sqrt{\theta}+2\norm{\bm{a}}_\infty\,\theta\Big)\le e^{-\theta},
\qquad
\Pr\Big(Z\le -2\norm{\bm{a}}_2\sqrt{\theta}\Big)\le e^{-\theta}.
\end{equation}
Choose $\theta=k\varepsilon^2/16$. Then $\sqrt{\theta}=\sqrt{k}\,\varepsilon/4$. By \eqref{eq:fv_norms}, the two deviation terms in \eqref{eq:fv_LM} are $2\norm{\bm{a}}_2\sqrt{\theta}=\norm{\lamvec}_2\varepsilon/2$ and $2\norm{\bm{a}}_\infty\theta=(\max_j\lambda_j)\varepsilon^2/8$. For the upper tail, this gives
\begin{equation}
\label{eq:fv_upper_chain}
e^{-k\varepsilon^{2}/16}
\;\ge\;
\Pr\Big(Z\ge\tfrac{\norm{\lamvec}_2}{2}\,\varepsilon+\tfrac{\max_j\lambda_j}{8}\,\varepsilon^{2}\Big)
\;\ge\;
\Pr\Big(Z\ge\tfrac{\varepsilon}{2}+\tfrac{\varepsilon^{2}}{8}\Big)
\;\ge\;
\Pr\big(Z>\varepsilon\big).
\end{equation}
The first inequality in \eqref{eq:fv_upper_chain} follows from \eqref{eq:fv_LM}. The second uses $\norm{\lamvec}_2\le1$ and $\max_j\lambda_j\le1$. Replacing these two factors by $1$ increases the threshold and reduces the tail probability. The third follows from $\varepsilon/2+\varepsilon^2/8\le\varepsilon$ for $0<\varepsilon<1$. The corresponding lower-tail argument gives
\begin{equation}
\label{eq:fv_lower_chain}
e^{-k\varepsilon^{2}/16}
\;\ge\;
\Pr\Big(Z\le-\tfrac{\norm{\lamvec}_2}{2}\,\varepsilon\Big)
\;\ge\;
\Pr\Big(Z\le-\tfrac{\varepsilon}{2}\Big)
\;\ge\;
\Pr\big(Z<-\varepsilon\big),
\end{equation}
since $-\varepsilon<-\tfrac{\varepsilon}{2}\le-\tfrac{\norm{\lamvec}_2}{2}\,\varepsilon$. Substituting \eqref{eq:fv_upper_chain} and \eqref{eq:fv_lower_chain} into \eqref{eq:fv_split} and undoing the normalization gives
\begin{equation*}
\Pr\Big(\big|\,\norm{\Stil\bm{y}}_2^{2}-\norm{\bm{y}}_2^{2}\,\big|>\varepsilon\,\norm{\bm{y}}_2^{2}\Big)
\;\le\;2\exp\!\big(-k\,\varepsilon^{2}/16\big),
\end{equation*}
which is \eqref{eq:fixed_vector_tail}.
\end{proof}

For any fixed unit vector, a dense Gaussian sketch with $k$ rows gives a squared output norm distributed as $\chi_k^2/k$. This is the distribution in \eqref{eq:weighted_chisq} for $\lamvec=(1,0,\dots,0)^\top$. This profile has $\norm{\lamvec}_2=1$ and $\max_j\lambda_j=1$. Every nonnegative normalized profile satisfies upper bounds of $1$ for both quantities. The repeated block-diagonal sketch, therefore, satisfies the same worst-case bound.

\begin{lemma}[Oblivious subspace embedding]
\label{lem:oblivious_se}
There is an absolute constant $C>0$ with the following property. Let $\Wsub\subseteq\R^{K_xK_t}$ be a fixed subspace of dimension $d_{\Wsub}\ge1$, chosen independently of $\Smat$. Let $\epsilon_0,\delta\in(0,1)$. If $k\;\ge\;C\,\epsilon_0^{-2}\big(d_{\Wsub}+\log(1/\delta)\big)$, then with probability at least $1-\delta$, simultaneously for all $\bm{y}\in\Wsub$,
\begin{equation}
\label{eq:se_statement}
(1-\epsilon_0)\,\norm{\bm{y}}_2^{2}\;\le\;\norm{\Stil\,\bm{y}}_2^{2}\;\le\;(1+\epsilon_0)\,\norm{\bm{y}}_2^{2}.
\end{equation}
Thus, $\Stil=\Imat_{K_t}\otimes\Smat$ is an $\epsilon_0$-subspace embedding for $\Wsub$ in the sense of \eqref{eq:subspace_embed}. This sufficient per-block dimension $k$ has the same dependence on $d_{\Wsub}$, $\epsilon_0$, and $\delta$ as the dense Gaussian bound~\cite{woodruff2014sketching}.
\end{lemma}

\begin{proof}
We use the net argument for the dense case in~\cite{woodruff2014sketching}. Lemma~\ref{lem:fixed_vector} supplies the fixed-vector concentration bound. A $\tfrac12$-net is a finite set of unit vectors in $\Wsub$ such that every unit vector in $\Wsub$ lies within Euclidean distance $1/2$ of one of its points. The standard volume argument guarantees that such a set $\net$ exists with $|\net|\le9^{d_{\Wsub}}$~\cite{woodruff2014sketching}. To control inner products between net points by polarization, we need norm bounds for both the points and their differences. Apply Lemma~\ref{lem:fixed_vector} at level $\varepsilon$ to the family $\mathcal{F}=\net\cup\{\bm{\nu}-\bm{\nu}':\bm{\nu},\bm{\nu}'\in\net\}$. The family satisfies $|\mathcal F|\le|\net|+|\net|^2\le9^{d_{\Wsub}}+9^{2d_{\Wsub}}\le2\cdot9^{2d_{\Wsub}}$. For each vector in $\mathcal F$, Lemma~\ref{lem:fixed_vector} bounds the failure probability by $2e^{-k\varepsilon^2/16}$. A union bound therefore bounds the probability of any failure by $2|\mathcal F|e^{-k\varepsilon^2/16}$. All norm bounds hold simultaneously with probability at least $1-2|\mathcal F|e^{-k\varepsilon^2/16}$. This is at least $1-\delta$ when $k\ge16\varepsilon^{-2}(2d_{\Wsub}\ln9+\ln(4/\delta))$.
On this event, polarization converts norm preservation into inner-product preservation. For unit vectors $\bm{\nu},\bm{\nu}'\in\net$, it gives
\begin{equation*}
\big|\langle\Stil\bm{\nu},\Stil\bm{\nu}'\rangle-\langle\bm{\nu},\bm{\nu}'\rangle\big|
=\tfrac12\Big|\big(\norm{\Stil\bm{\nu}}^2-\norm{\bm{\nu}}^2\big)
+\big(\norm{\Stil\bm{\nu}'}^2-\norm{\bm{\nu}'}^2\big)
-\big(\norm{\Stil(\bm{\nu}{-}\bm{\nu}')}^2-\norm{\bm{\nu}{-}\bm{\nu}'}^2\big)\Big|
\;\le\;\tfrac12(\varepsilon+\varepsilon+4\varepsilon)=3\varepsilon .
\end{equation*}
The factor $4$ comes from $\norm{\bm{\nu}-\bm{\nu}'}^2\le4$. We extend the estimate from the net to the unit sphere using the telescoping expansion in~\cite{woodruff2014sketching}. For a unit vector $\bm{y}\in\Wsub$, first choose $\bm{y}^{(0)}\in\net$ within distance $1/2$ of $\bm{y}$. At each subsequent step, approximate the normalized remainder by a net point and multiply that point by the norm of the remainder. The new remainder has at most half the norm of the previous one. If a remainder is zero, set all later terms to zero. This constructs $\bm{y}=\sum_{i\ge0}\bm{y}^{(i)}$, where each term is a scalar multiple of a net point and satisfies $\norm{\bm{y}^{(i)}}\le2^{-i}$. The series converges absolutely because $\sum_i\norm{\bm{y}^{(i)}}\le2$. Thus,
\begin{equation*}
\begin{aligned}
\big|\norm{\Stil\bm{y}}_2^2-\norm{\bm{y}}_2^2\big|
&\le \sum_{i,j\ge0}\big|\langle\Stil\bm{y}^{(i)},\Stil\bm{y}^{(j)}\rangle-\langle\bm{y}^{(i)},\bm{y}^{(j)}\rangle\big| \\
&\le 3\varepsilon\sum_{i,j\ge0}\norm{\bm{y}^{(i)}}_2\norm{\bm{y}^{(j)}}_2 \\
&\le 3\varepsilon\left(\sum_{i\ge0}2^{-i}\right)^2=12\varepsilon .
\end{aligned}
\end{equation*}
Taking $\varepsilon=\epsilon_0/12$ gives \eqref{eq:se_statement} for unit vectors. Homogeneity extends the result to every vector in $\Wsub$. Substituting this choice of $\varepsilon$ into the union bound above gives the explicit sufficient condition
\begin{equation}
\label{eq:se_rowcount_explicit}
k \ge \frac{2304}{\epsilon_0^2}
\left(2d_{\Wsub}\ln 9+\ln(4/\delta)\right).
\end{equation}
Since $d_{\Wsub}\ge1$, we can choose $C$ large enough to include the fixed numerical constants in the bound on $k$. The value of $C$ is independent of $d_{\Wsub}$, $\epsilon_0$, and $\delta$.
\end{proof}

\subsection{The Coefficient-Error Bound of Drineas et al.\ Applies to the Block-Diagonal Sketch}
\label{sec:appendix_framework}

Let $\G\in\R^{K_xK_t\times d}$ be the offline weak-form library in \eqref{eq:weakform_system}, with $d=\Nlib$. Assume that $\G$ has full column rank. Let $\UG\in\R^{K_xK_t\times d}$ contain the left singular vectors corresponding to the $d$ nonzero singular values of $\G$. Let $\bvec\in\R^{K_xK_t}$ be the target. Write $\wopt=\argmin_{\w}\norm{\G\w-\bvec}_2$ for the offline least squares solution. Define $\bvec^\perp=(\Imat-\UG\UG^\top)\bvec$ and $\Zres=\norm{\bvec^\perp}_2$. Here $\UG^\top\UG=\Imat_d$, and $\UG\UG^\top$ projects onto $\col(\G)$. Section~\ref{sec:appendix_kron} shows that the streaming least squares solution is $\wtil=\argmin_{\w}\norm{\Stil(\G\w-\bvec)}_2$.

Drineas~et~al.~\cite[Lemmas~1--2]{drineas2011faster} derive deterministic least squares bounds under two geometric conditions on the sketching matrix. Their framework imposes no distributional or structural assumption on that matrix and therefore applies to $\Stil$. For some $\epsilon\in(0,1)$, the conditions are
\begin{align}
\sigma_{\min}^{2}\big(\Stil\,\UG\big)\;&\ge\;\frac{1}{\sqrt{2}},
\label{eq:cond8}
\\[2pt]
\Big\lVert\,\UG^{\top}\Stil^{\top}\Stil\,\bvec^{\perp}\Big\rVert_2^{2}\;&\le\;\frac{\epsilon\,\Zres^{2}}{2}.
\label{eq:cond9}
\end{align}
If these conditions hold and $\norm{\UG\UG^{\top}\bvec}_2\ge\gamma\,\norm{\bvec}_2$ for some $\gamma\in(0,1]$, then
\begin{equation}
\label{eq:drineas_conclusion}
\big\lVert\wopt-\wtil\big\rVert_2
\;\le\;\sqrt{\epsilon}\;\kappa(\G)\,\sqrt{\gamma^{-2}-1}\;\big\lVert\wopt\big\rVert_2 .
\end{equation}
Condition~\eqref{eq:cond8} places a fixed lower bound on the smallest squared singular value of $\Stil\UG$. Condition~\eqref{eq:cond9} requires approximate orthogonality between the sketched offline residual and sketched library column space. Both concern a realized sketching matrix. Probability enters only when we show that a random $\Stil$ satisfies both \eqref{eq:cond8} and \eqref{eq:cond9}. Drineas~et~al.\ verify these conditions for randomized Hadamard mixing followed by subsampling or sparse projection.

Apply Lemma~\ref{lem:oblivious_se} to the augmented space
\begin{equation*}
\Wsub\;=\;\col\big([\,\G\;\;\bvec\,]\big)\subseteq\R^{K_xK_t},
\qquad
d_{\Wsub}=\dim\Wsub\le d+1 .
\end{equation*}
The augmented space contains both $\col(\G)$ and $\bvec$. Its dimension is $d$ when $\bvec\in\col(\G)$ and $d+1$ otherwise. It therefore contains $\bvec^\perp=\bvec-\UG\UG^\top\bvec$ and all linear combinations of this residual with the library vectors. On the event in \eqref{eq:se_statement}, the same norm bounds hold for all these vectors simultaneously. The following argument gives the restrictions on $\epsilon_0$ needed for this event to imply both \eqref{eq:cond8} and \eqref{eq:cond9}.

\paragraph{Condition \eqref{eq:cond8} from the Smallest Singular Value.}
Let $\bm{\beta}\in\R^d$ be a unit vector. Since $\UG^\top\UG=\Imat_d$, the vector $\UG\bm{\beta}$ is a unit vector in $\col(\G)\subseteq\Wsub$. Equation~\eqref{eq:se_statement} gives $\norm{\Stil\UG\bm{\beta}}_2^2\ge1-\epsilon_0$. The characterization of the smallest singular value gives
\begin{equation*}
\sigma_{\min}^{2}\big(\Stil\,\UG\big)
=\min_{\norm{\bm{\beta}}_2=1}\norm{\Stil\UG\bm{\beta}}_2^{2}
\;\ge\;1-\epsilon_0
\;\ge\;\frac{1}{\sqrt{2}}
\qquad\text{whenever}\quad
\epsilon_0\le1-2^{-1/2}\approx0.293 ,
\end{equation*}
which is condition \eqref{eq:cond8}. Only a fixed constant distortion is needed here.

\paragraph{Condition \eqref{eq:cond9} by Polarization.}
If $\Zres=0$, condition~\eqref{eq:cond9} holds trivially. Otherwise, define the normalized residual $\hat{\bvec}^\perp=\bvec^\perp/\Zres\in\Wsub$. For each unit $\bm{\beta}\in\R^d$, set $\bm{\eta}=\UG\bm{\beta}$. The vectors $\bm{\eta}$ and $\hat{\bvec}^\perp$ are orthonormal. Hence, $\norm{\bm{\eta}\pm\hat{\bvec}^\perp}_2^2=2$, and both sums lie in $\Wsub$. The polarization identity and \eqref{eq:se_statement} give
\begin{equation}
\label{eq:polarization_inner_bound}
\big\langle\Stil\bm{\eta},\,\Stil\hat{\bvec}^{\perp}\big\rangle
=\tfrac14\Big(\norm{\Stil(\bm{\eta}{+}\hat{\bvec}^{\perp})}_2^{2}-\norm{\Stil(\bm{\eta}{-}\hat{\bvec}^{\perp})}_2^{2}\Big)
\;\in\;\tfrac14\Big[\,2(1-\epsilon_0)-2(1+\epsilon_0),\;\;2(1+\epsilon_0)-2(1-\epsilon_0)\,\Big]
=[-\epsilon_0,\;\epsilon_0].
\end{equation}
The Euclidean norm of a vector equals the supremum of its inner products with unit vectors. Multiplying the bound in \eqref{eq:polarization_inner_bound} by $\Zres$ and taking this supremum gives
\begin{equation*}
\big\lVert\UG^{\top}\Stil^{\top}\Stil\,\bvec^{\perp}\big\rVert_2
=\sup_{\norm{\bm{\beta}}_2=1}\big\langle\bm{\beta},\;\UG^{\top}\Stil^{\top}\Stil\,\bvec^{\perp}\big\rangle
\;=\sup_{\norm{\bm{\beta}}_2=1}\big\langle\Stil\,\UG\bm{\beta},\;\Stil\,\bvec^{\perp}\big\rangle
\;\le\;\epsilon_0\,\Zres ,
\end{equation*}
so condition \eqref{eq:cond9} is ensured whenever
\begin{equation}
\label{eq:polarization_eps}
2\,\epsilon_0^{2}\;\le\;\epsilon.
\end{equation}
%

\subsection{The Sketch Dimension}
\label{sec:appendix_dimension}

The embedding event in Lemma~\ref{lem:oblivious_se} implies conditions \eqref{eq:cond8} and \eqref{eq:cond9} when $\epsilon_0$ satisfies both restrictions derived above. We therefore choose $\epsilon_0=\min(1-2^{-1/2},\sqrt{\epsilon/2})$. Since $d\ge1$, the augmented-space dimension satisfies $d_{\Wsub}\le d+1\le2d$. This factor of two can be absorbed into the absolute constant in the embedding bound. A sufficient number of Gaussian sketch rows per block is
\begin{equation}
\label{eq:k_in_eps}
k\;\gtrsim\;\frac{d+\log(1/\delta)}{\epsilon_0^{2}}
\;\asymp\;\frac{d+\log(1/\delta)}{\epsilon}.
\end{equation}
For $0<\epsilon<1$, we have $2/\epsilon\le\epsilon_0^{-2}\le(1-2^{-1/2})^{-2}/\epsilon$. Thus $\epsilon_0^{-2}$ is bounded above and below by constant multiples of $1/\epsilon$. The constants do not depend on $\epsilon$, which justifies $\asymp$ in \eqref{eq:k_in_eps}. With this choice, $\Stil=\Imat_{K_t}\otimes\Smat$ satisfies \eqref{eq:cond8} and \eqref{eq:cond9} with probability at least $1-\delta$.

\begin{theorem}[Sketch dimension for streaming OLS]
\label{thm:sketch_dim}
Let $(\G,\bvec)$ be the fixed rescaled offline system \eqref{eq:weakform_system}, with $\operatorname{rank}(\G)=d=\Nlib$. Assume $\UG\UG^\top\bvec\ne\bm{0}$. Define $\gamma=\norm{\UG\UG^\top\bvec}_2/\norm{\bvec}_2$, so that $0<\gamma\le1$. Let $\wtil$ be the streaming least squares solution in \eqref{eq:solved_system}. Draw the Gaussian block $\Smat\in\R^{k\times K_x}$ in \eqref{eq:sketch_def} independently of the fixed $(\G,\bvec)$. The assembled system is sketched by $\Stil=\Imat_{K_t}\otimes\Smat$. Let $\epsilon_w,\delta\in(0,1)$. There is an absolute constant $c'>0$ such that, if
\begin{equation*}
k\;>\;c'\;\big(d+\log(1/\delta)\big)\,
\left(1+\frac{\kappa^2(\G)(\gamma^{-2}-1)}{\epsilon_w^2}\right),
\end{equation*}
then, with probability at least $1-\delta$ over the draw of $\Smat$,
$\big\lVert\wopt-\wtil\big\rVert_2\le\epsilon_w\,\big\lVert\wopt\big\rVert_2$.
\end{theorem}

\begin{proof}
Equation~\eqref{eq:solved_system} identifies the streaming estimator with the OLS minimizer for $(\Stil\G,\Stil\bvec)$. The framework in Section~\ref{sec:appendix_framework} therefore applies to $\Stil$. By Sections~\ref{sec:appendix_se} and~\ref{sec:appendix_framework}, \eqref{eq:k_in_eps} ensures conditions \eqref{eq:cond8} and \eqref{eq:cond9} with probability at least $1-\delta$. Equation \eqref{eq:drineas_conclusion} then gives $\norm{\wopt-\wtil}_2\le\sqrt{\epsilon}\,\kappa(\G)\sqrt{\gamma^{-2}-1}\,\norm{\wopt}_2$. Choose $\epsilon=\big[2+2\kappa^2(\G)(\gamma^{-2}-1)/\epsilon_w^2\big]^{-1}$. The factor of two ensures $\epsilon\le1/2$ even when $\gamma=1$. Then $0<\epsilon<1$ and $\epsilon\,\kappa^2(\G)(\gamma^{-2}-1)\le\epsilon_w^2$. Substituting this choice into \eqref{eq:k_in_eps} gives \eqref{eq:sketch_bound} after absorbing absolute constants into $c'$.
\end{proof}

The bound in Theorem~\ref{thm:sketch_dim} has no explicit dependence on $N_t$, $K_t$, or spatial resolution. In Lemma~\ref{lem:fixed_vector}, the trace normalization $\sum_j\lambda_j=\norm{\bm{y}}_2^2$ gives a concentration bound independent of the block count. The final requirement depends on $d$, $\kappa(\G)$, and $\gamma$, together with the target tolerance and failure probability.

\begin{remark}[No low-rank assumption on the spatial data]
\label{rem:spatial_rank}
The analysis does not require the observed snapshots to lie in a common low-dimensional spatial subspace. Lemma~\ref{lem:oblivious_se} embeds the fixed augmented regression space $\Wsub=\col([\,\G\;\;\bvec\,])$, whose dimension is at most $d+1$. The embedding result allows linearly dependent library columns. Theorem~\ref{thm:sketch_dim} assumes full column rank to ensure a unique OLS coefficient vector. The identity $\UG^\top\bvec^\perp=\bm{0}$ follows from the definition of the offline least squares residual. The proof does not require each temporal block of $\bvec^\perp$ to be orthogonal to the columns of the corresponding block of $\G$.
\end{remark}

\clearpage
\section{Nomenclature}
\label{sec:appendix_nomenclature}

The notation is grouped by its role in the main text and appendices. Bold symbols denote vectors or matrices. When a symbol is reused locally, its meaning and context are stated separately.

\begingroup
\small
\setlength{\tabcolsep}{5pt}
\renewcommand{\arraystretch}{1.12}
\begin{longtable}{@{}>{\raggedright\arraybackslash}p{0.24\linewidth}>{\raggedright\arraybackslash}p{\dimexpr0.76\linewidth-2\tabcolsep\relax}@{}}
\toprule
\textbf{Symbol} & \textbf{Description} \\
\midrule
\endfirsthead
\multicolumn{2}{@{}l@{}}{\textit{Nomenclature (continued)}} \\
\toprule
\textbf{Symbol} & \textbf{Description} \\
\midrule
\endhead
\midrule
\multicolumn{2}{r@{}}{\textit{Continued on the next page}} \\
\endfoot
\bottomrule
\endlastfoot

\multicolumn{2}{@{}l@{}}{\textbf{Fields, samples, and indices}} \\*
$\Omega$ & Spatial domain in $\R^D$. \\
$D$ & Number of spatial dimensions in the identification problem. \\
$\x$, $x_d$ & Spatial coordinate vector and its component along axis $d$. \\
$d$ (spatial index) & Spatial coordinate index, $d=1,\dots,D$, in Section~\ref{sec:tb_wsindy}. \\
$t$, $T$ & Time and the endpoint of the observation interval $[0,T]$. \\
$\x_p$, $t_l$ & Spatial sample location and sampling time. The indices are $p=1,\dots,N_x$ and $l=1,\dots,N_t$. \\
$N_d$ & Number of sampled grid points along spatial axis $d$. \\
$N_x$ & Total number of spatial samples per state component, $N_x=\prod_{d=1}^{D}N_d$, in the main formulation. \\
$N_t$ & Number of sampling times in the observation interval, with one snapshot per sampling time. \\
$\Delta x$, $\Delta t$ & Common grid spacing along all spatial axes and sampling time interval, respectively. \\
$\nvar$ & Number of observed state components. \\
$m$ & State-component index, $m=1,\dots,\nvar$. \\
$m_\star$ & Index of the state component selected as the target for identification. \\
$\uvec(\x,t)$ & Continuous vector-valued state field in $\R^{\nvar}$. \\
$u^{(m)}$, $u$ & Component $m$ of the state field, and the fixed scalar target after its component index is suppressed. \\
$\fvec$ & Unknown vector-valued right-hand side of the governing PDE. \\
$\alpha_0$ & Temporal derivative order of the target equation. \\
$\U$, $\U^{(m)}$ & Sampled state array in $\R^{N_xN_t\times\nvar}$ and its $m$-th column. \\
$\U_t^{\alpha_0}$ & Numerical estimates of $\partial_t^{\alpha_0}\uvec$ at the data samples. The superscript denotes derivative order. \\

\addlinespace[1ex]
\multicolumn{2}{@{}l@{}}{\textbf{Candidate library and weak-form test functions}} \\*
$Q$, $g_q$ & Number of candidate state functions and the $q$-th scalar function $g_q:\R^{\nvar}\to\R$. \\
$S$, $\bm{\alpha}_s$ & Number of prescribed spatial-derivative multi-indices and the $s$-th multi-index. \\
$\alpha_{s,d}$, $|\bm{\alpha}_s|$ & Derivative order along axis $d$ and total derivative order $\sum_{d=1}^{D}\alpha_{s,d}$. \\
$\Nlib$ & Number of candidate terms in the library before sparse regression, equal to $SQ$ when all function--derivative pairs are included. \\
$c$ & Candidate-column index. \\
$s(c)$, $q(c)$ & Spatial-derivative and state-function indices assigned to library column $c$. \\
$\Theta_c(\uvec)$ & Candidate term $\partial_{\x}^{\bm{\alpha}_{s(c)}}g_{q(c)}(\uvec)$. \\
$\T(\U)$, $\T$ & Sampled strong-form library in $\R^{N_xN_t\times\Nlib}$ and its abbreviated notation. \\
$\tau_m$, $\tau_{c,m}$ & Exponent of state component $m$ in a generic monomial and in the monomial used by column $c$, respectively. \\
$\psi$, $\psi_{i,j}$ & Reference space--time test function and its translated copy at query point $(\Xvec_i,T_j)$. \\
$\phi(\x)$, $\phi(x_d)$ & Spatial reference factor and its one-dimensional factors, with $\phi(\x)=\prod_{d=1}^{D}\phi(x_d)$. \\
$\vartheta(t)$ & Temporal reference test function factor. \\
$\Xvec_i$, $T_j$ & Spatial and temporal query centers, indexed by $i=1,\dots,K_x$ and $j=1,\dots,K_t$. \\
$\mathcal{Q}$ & Set of space--time query points $(\Xvec_i,T_j)$. \\
$K_x$, $K_t$, $K$ & Numbers of spatial query points, temporal query points, and total weak equations, with $K=K_xK_t$. \\
$m_x$, $m_t$ & Spatial and temporal support half-widths in grid intervals. Their physical lengths are $m_x\Delta x$ and $m_t\Delta t$. \\
$p_x$, $p_t$ & Polynomial powers controlling test function smoothness at the support boundaries. \\
$r_x$ & Largest derivative order along any spatial axis in the candidate library, $r_x=\max_{c,d}\alpha_{s(c),d}$. \\
$s_x$, $s_t$ & Spatial and temporal query strides in grid intervals. \\
$m_t^*$ & Selected offline temporal support half-width. \\
$\hat{\tau}$, $\tau$ & Parameters of the automatic test function selection procedure used for initialization in Section~\ref{sec:results_parameters}. \\

\addlinespace[1ex]
\multicolumn{2}{@{}l@{}}{\textbf{Regression matrices and streaming storage}} \\*
$\G$, $\G_j$ & Offline weak-form library in $\R^{K_xK_t\times\Nlib}$ and its block of $K_x$ rows at temporal query $T_j$. \\
$\bvec$, $\bvec_j$ & Offline weak-form target in $\R^{K_xK_t}$ and its block at temporal query $T_j$. \\
$\w$, $\w^{(m)}$ & Coefficient vector for the fixed target and the explicitly indexed vector for component $m$. \\
$\check{\T}_l$ & Spatially integrated library block for snapshot $l$, of size $K_x\times\Nlib$, before sketching or temporal integration. \\
$\check{\uvec}_l$ & Spatially integrated scalar-target block for snapshot $l$, of length $K_x$. \\
$\check{\T}$, $\check{\uvec}$ & Uncompressed stacks of the spatially integrated library and target blocks, with $N_tK_x$ rows. \\
$\Smat\check{\T}_l$, $\Smat\check{\uvec}_l$ & Retained sketched blocks for snapshot $l$, of sizes $k\times\Nlib$ and $k$, respectively. \\
$\mathcal{H}_{\T}$, $\mathcal{H}_u$ & Stored histories formed by stacking the sketched blocks over snapshots, with $N_tk$ rows at finalization. \\
$\tilde{\G}$, $\tilde{\bvec}$ & Final compressed library and target after temporal integration, of sizes $kK_t\times\Nlib$ and $kK_t$. \\
$\tilde{\G}_j$, $\tilde{\bvec}_j$ & Compressed library and target blocks associated with temporal query $T_j$. \\
$\Phimat$, $\Psimat$ & Temporal quadrature matrices in $\R^{K_t\times N_t}$ for the library and target. \\
$\Phi_{j,l}$, $\Psi_{j,l}$ & Weights $\vartheta(t_l-T_j)\Delta t$ and $(-1)^{\alpha_0}\partial_t^{\alpha_0}\vartheta(t_l-T_j)\Delta t$. \\
$\G^{(t)}$, $\bvec^{(t)}$ & Weak-form library and target assembled from the current Online WSINDy window. \\
$\Kmem$ & Capacity of the Online WSINDy window, measured in snapshots. \\
$\kmodes$ & Number of spatial modes retained by a mode-projection streaming method. \\

\addlinespace[1ex]
\multicolumn{2}{@{}l@{}}{\textbf{Rescaling, sparse recovery, and coefficient estimates}} \\*
$\gamma_x$, $\gamma_t$ & Data-independent coordinate scales determined by the test functions and grid. \\
$\gamma_u^{(m)}$ & Data-dependent amplitude scale for state component $m$. \\
$\mu_c$ & Column-rescaling factor $\gamma_x^{-|\bm{\alpha}_{s(c)}|}\prod_m(\gamma_u^{(m)})^{-\tau_{c,m}}$. \\
$\mu_b$ & Target-rescaling factor $\gamma_t^{-\alpha_0}(\gamma_u^{(m_\star)})^{-1}$. \\
$\beta$ & Highest exponent of a single state component in the monomial library. \\
$P_2^{(m)}$, $P_{2\beta}^{(m)}$ & Running sums of the second and $2\beta$-th absolute powers of the samples of component $m$. \\
$\lambda$, $\Lgrid$ & Sparsity threshold and finite grid of candidate MSTLS thresholds. Online WSINDy updates its threshold in time. \\
$\wopt$ & Offline OLS minimizer of $\norm{\G\w-\bvec}_2$. \\
$\wtil$ & Sketched OLS minimizer in Section~\ref{sec:tb_sketching} and Appendix~\ref{sec:appendix_proof}. \\
$\widehat{\w}$ & Coefficient vector returned by the method evaluated in Section~\ref{sec:results_metrics}. \\
$\wtrue$ & Ground-truth coefficient vector in the prescribed candidate library. \\
$\w_{\mathrm{off}}^{(r)}$, $\w_S^{(r)}(k)$ & Unsketched and sketched MSTLS estimates for noise realization $r$ in Section~\ref{sec:results_offset_scaling}. \\

\addlinespace[1ex]
\multicolumn{2}{@{}l@{}}{\textbf{Randomized sketching and least squares guarantees}} \\*
$N$ & Ambient dimension in the JL discussion and row count of the generic least squares system. \\
$d$ (regression dimension) & Dimension of the embedded column space for a full-rank library; $d=\Nlib$ in the streaming bound. \\
$k$ (sketch dimension) & Number of retained sketch rows per spatial block. The final compressed regression has $kK_t$ rows. \\
$\Rmat$, $\Smat$ & Standard-normal matrix and normalized Gaussian sketch $\Smat=\Rmat/\sqrt{k}$. In streaming, $\Smat\in\R^{k\times K_x}$. \\
$\xi$, $\xi_h$ & Master random seed and derived seed used to regenerate row $h$ of the fixed sketch. \\
$\Imat_{N_t}\otimes\Smat$ & Repeated-block sketch acting on the stacked target or library blocks before temporal integration. \\
$\Stil$ & Repeated-block sketch of the assembled offline system, $\Stil=\Imat_{K_t}\otimes\Smat\in\R^{kK_t\times K_xK_t}$. \\
$\Smat_l$, $\Smat'_j$ & Hypothetical snapshot-dependent and temporal-block-dependent sketches in Remark~\ref{rem:shared-sketch}. \\
$\UG$ & Matrix with orthonormal columns spanning $\col(\G)$. \\
$\bvec^{\perp}$, $\Zres$ & Target component orthogonal to $\col(\G)$ and its norm, $\Zres=\norm{\bvec^{\perp}}_2$. \\
$\kappa(\G)$ & Spectral condition number of the rescaled weak-form library. \\
$\sigma_{\min}$ & Smallest singular value of the matrix in its argument. \\
$\gamma$ & Lower bound on the target projection ratio in Section~\ref{sec:tb_sketched_ls}; chosen as the exact ratio $\norm{\UG\UG^{\top}\bvec}_2/\norm{\bvec}_2$ in Section~\ref{sec:method_theory}. \\
$\epsilon_0$ & Relative distortion of squared norms in the subspace-embedding guarantee. \\
$\epsilon$ & Least squares accuracy parameter in the residual and coefficient-error guarantees. \\
$\epsilon_w$ & Target relative coefficient tolerance for OLS. \\
$\epsilon_{\mathrm{rel}}$ & Target value of the geometric-mean MSTLS difference $\mathrm{rel}(k)$. \\
$\delta$ & Allowed failure probability for a probabilistic guarantee. \\
$c'$ & Absolute constant in the sufficient sketch-dimension bound. \\

\addlinespace[1ex]
\multicolumn{2}{@{}l@{}}{\textbf{Noise model and recovery diagnostics}} \\*
$\U^{\star}$, $\epsvec$ & Clean sampled state and additive Gaussian measurement-noise array, with $\U=\U^{\star}+\epsvec$. \\
$\sigma^{(m)}$ & Noise standard deviation for component $m$. \\
$\mathrm{NR}$ & Noise standard deviation divided by the clean component's root-mean-square amplitude. \\
$\|\cdot\|_{\mathrm{RMS}}$ & Root-mean-square amplitude over the sampled space--time points. \\
$\mathcal{A}$ & Index set of the nonzero true coefficients, $\{c\mid(\wtrue)_c\ne0\}$. \\
$\mathrm{TP}$, $\mathrm{FP}$, $\mathrm{FN}$ & Counts of true terms estimated as nonzero, absent terms estimated as nonzero, and true terms estimated as zero, respectively. \\
$\mathrm{TPR}$ & True positivity ratio, $\mathrm{TP}/(\mathrm{TP}+\mathrm{FP}+\mathrm{FN})$. \\
$E_2$ & Relative Euclidean error of the full recovered coefficient vector with respect to $\wtrue$. \\
$r_c$ & Relative error in true coefficient $c\in\mathcal{A}$, reported as a percentage in the recovery tables. \\
$\etrue$ & $\ell_2$ norm of the relative errors over the nonzero true coefficients, including coefficients estimated as zero. \\
$\mathrm{rel}_r(k)$, $\mathrm{rel}(k)$ & Relative difference for realization $r$ and its geometric mean over the 200 realizations, defined in \eqref{eq:rel_k}. \\
$\Kgrid$, $\mathcal{K}$ & Tested sketch-dimension grid and its subset with finite positive geometric-mean errors. \\
$C$ (empirical offset) & Geometric mean of $\mathrm{rel}(k)\sqrt{k}$ over $k\in\mathcal{K}$, summarizing the $k^{-1/2}$ empirical scaling. \\
$k^*$ & Empirical sketch dimension estimated to reach the target tolerance, $k^*\approx(C/\epsilon_{\mathrm{rel}})^2$. \\
$p$ (scaling exponent) & Fitted exponent in $C\propto\mathrm{NR}^{p}$ or $C\propto N_x^{p}$ in Section~\ref{sec:results_offset_scaling}. \\

\addlinespace[1ex]
\multicolumn{2}{@{}l@{}}{\textbf{Physical variables and dataset-specific notation}} \\*
$\vvec=(u,v)$ & Two-dimensional fluid velocity; $u$ and $v$ are its Cartesian components in the Navier--Stokes example. \\
$\omega$ & Scalar vorticity, $\omega=\partial_xv-\partial_yu$. \\
$p$ (pressure) & Fluid pressure in Appendix~\ref{sec:appendix_ns_setup}. \\
$\rho$, $\mu$ & Mass density and fluid dynamic viscosity. In the beam model, $\rho$ denotes the beam-material density. \\
$D$ (cylinder diameter) & Characteristic length of the cylinder-flow example in Appendix~\ref{sec:appendix_ns_setup}. \\
$U$, $U_{\mathrm{in}}(t)$ & Characteristic free-stream speed and time-dependent inlet speed. \\
$\mathrm{Re}$ & Reynolds number, $\mathrm{Re}=\rho U D/\mu$, using the cylinder diameter in Appendix~\ref{sec:appendix_ns_setup}. \\
$\Tstart$ & Duration of the smooth inlet-speed ramp. \\
$\Delta y$ & Grid spacing along the second spatial coordinate in the fluid dataset, with $\Delta y=\Delta x$. \\
$L$, $L_x$ & Beam length in Appendix~\ref{sec:appendix_eb_setup}, also written as $L_x$ in Section~\ref{sec:results_offset_scaling}. \\
$\alpha$ & Beam parameter $EI/(\rho A)$ in $u_{tt}=-\alpha u_{xxxx}$. \\
$E$, $I$, $A$ & Young's modulus, second moment of cross-sectional area, and cross-sectional area of the beam. \\
$m_i$ & Mode number of the $i$-th term in the analytical beam solution. \\
$a_i$ & Amplitude of the $i$-th term in the analytical beam solution. \\
$\omega_i$ & Angular frequency of beam mode $i$, $\omega_i=\sqrt{\alpha}(m_i\pi/L)^2$. \\

\addlinespace[1ex]
\multicolumn{2}{@{}l@{}}{\textbf{Auxiliary notation in the embedding proof}} \\*
$\bm{y}$, $\bm{y}_j$ & Fixed vector in $\R^{K_xK_t}$ and its $j$-th temporal block in $\R^{K_x}$. \\
$\Ymat$ & Reshaped vector $[\bm{y}_1\ \cdots\ \bm{y}_{K_t}]\in\R^{K_x\times K_t}$. \\
$\Vmat$, $\Lammat$ & Orthogonal eigenvector matrix and diagonal eigenvalue matrix of $\Ymat^{\top}\Ymat$. \\
$\lambda_j$, $\lamvec$ & Nonnegative eigenvalues of $\Ymat^{\top}\Ymat$ and their vector. These are distinct from the sparsity threshold $\lambda$. \\
$\bm{g}_i$, $\bm{h}_i$ & Transpose of Gaussian row $i$ of $\Rmat$ and its image $\bm{h}_i=\Ymat^{\top}\bm{g}_i$. \\
$z_{ij}$ & Independent standard-normal scalar variables in the weighted-$\chi^2$ representation. \\
$a_{ij}$, $\bm{a}$ & Weights $a_{ij}=\lambda_j/k$ and their array after normalizing $\norm{\bm{y}}_2=1$. \\
$Z$ & Centered weighted-$\chi^2$ variable $\sum_{i,j}a_{ij}(z_{ij}^2-1)$. \\
$\theta$ & Positive tail parameter in the Laurent--Massart bound, chosen as $k\varepsilon^2/16$. \\
$\varepsilon$ & Relative squared-norm deviation in the fixed-vector concentration bound. \\
$\Wsub$, $d_{\Wsub}$ (subspace dimension) & Fixed embedded subspace and its dimension in Appendix~\ref{sec:appendix_se}. For the augmented regression space, $\Wsub=\col([\G\ \bvec])$ and $d_{\Wsub}\le d+1$. \\
$\net$, $\mathcal{F}$ & A $1/2$-net of the unit sphere of $\Wsub$, and the finite family containing its points and pairwise differences. \\
$\bm{\nu}$, $\bm{\nu}'$ & Points in the finite net $\net$. \\
$\bm{y}^{(i)}$ & Successive terms of the net expansion, each proportional to a net point and bounded in norm by $2^{-i}$. \\
$\bm{\beta}$, $\bm{\eta}$ & Unit coefficient-space vector and its image $\bm{\eta}=\UG\bm{\beta}$ in the embedded column space. \\
$\hat{\bvec}^{\perp}$ & Normalized residual direction $\bvec^{\perp}/\Zres$, defined when $\Zres>0$. \\
$C$ (absolute constant) & Universal constant in the subspace-embedding row bound of Lemma~\ref{lem:oblivious_se}; distinct from the fitted offset in Section~\ref{sec:results_offset_scaling}. \\

\addlinespace[1ex]
\multicolumn{2}{@{}l@{}}{\textbf{Operators and abbreviations}} \\*
$\Imat$, $\col(\cdot)$ & Identity matrix and matrix column space. \\
$\otimes$, $\mathrm{blkdiag}$ & Kronecker product and block-diagonal matrix construction. \\
$\norm{\cdot}_2$, $\norm{\cdot}_{\mathrm{F}}$ & Euclidean vector norm and Frobenius matrix norm. \\
$\E$, $\Pr$, $\mathcal{N}$ & Expectation, probability, and Gaussian distribution. \\
$\tr$, $\argmin$ & Matrix trace and the set or value of a minimizing argument, as used in the regression problems. \\
$[n]$ & Integer index set $\{1,\dots,n\}$. \\
SINDy, WSINDy & Sparse identification of nonlinear dynamics and its weak-form formulation. \\
OLS, MSTLS & Ordinary least squares and modified sequential-thresholded least squares. \\
FFT, POD & Fast Fourier transform and proper orthogonal decomposition. \\
EB, KS, PM, NS & Euler--Bernoulli, Kuramoto--Sivashinsky, porous medium, and Navier--Stokes test systems. \\
\end{longtable}
\endgroup

\end{document}